\documentclass{egpubl}
\JournalSubmission    
\makeatletter
\renewcommand\p@journalSubmissionText[1]{Preprint #1.}
\def\ps@titlepage{\let\@mkboth\@gobbletwo
 \def\@oddhead{\raisebox{\z@}[8pt][1pt]{\parbox{\textwidth}{\small\textit{Preprint}\hfill}}}%
 \def\@oddfoot{{\tiny\raisebox{\z@}[8pt][1pt]{\parbox[t]{18pc}{\sloppy\p@copyrightTextTitPag}}}\hfill}%
 \let\@evenhead=\@oddhead \let\@evenfoot=\@oddfoot
 \let\sectionmark=\EmptySectionmark \let\subsectionmark=\EmptySubsectionmark}
\makeatother

\usepackage[T1]{fontenc}
\usepackage{dfadobe}
\usepackage{cite}   
\newcommand{\citep}[1]{\cite{#1}}\newcommand{\citet}[1]{\cite{#1}}\newcommand{\citealp}[1]{\cite{#1}}
\BibtexOrBiblatex
\electronicVersion
\PrintedOrElectronic
\usepackage{graphicx}   
\usepackage{egweblnk}

\usepackage{amsmath,amsfonts,bm}

\def\eqref#1{equation~\ref{#1}}

\def\1{\bm{1}}

\DeclareMathAlphabet{\mathsfit}{\encodingdefault}{\sfdefault}{m}{sl}
\SetMathAlphabet{\mathsfit}{bold}{\encodingdefault}{\sfdefault}{bx}{n}

\usepackage{array}
\usepackage{url}
\usepackage{booktabs}
\usepackage{multirow}
\usepackage{amsmath}
\usepackage{xcolor}

\newcommand{\result}[1]{#1}
\newcommand{\codeloc}{the arXiv ancillary files}   
\expandafter\def\csname num@n-motions\endcsname{7,920}
\expandafter\def\csname num@n-prompts\endcsname{495}
\expandafter\def\csname num@n-generators\endcsname{four}
\expandafter\def\csname num@n-pairs\endcsname{twelve}
\expandafter\def\csname num@agree-pct\endcsname{92\%}
\expandafter\def\csname num@kappa-all\endcsname{0.82}
\expandafter\def\csname num@only-pm\endcsname{338}
\expandafter\def\csname num@only-gmt\endcsname{288}
\expandafter\def\csname num@kappa-cells\endcsname{0.68 to 0.89}
\expandafter\def\csname num@cell-tracker-diff-max\endcsname{6}
\expandafter\def\csname num@pairs-same-order\endcsname{eleven}
\expandafter\def\csname num@pairs-differ-count\endcsname{one}
\expandafter\def\csname num@pair-differ-pm\endcsname{$-2.7$}
\expandafter\def\csname num@pair-differ-gmt\endcsname{$+0.3$}
\expandafter\def\csname num@pair-differ-name\endcsname{MDM-1000 against MDM-50 on the first prompt set}
\expandafter\def\csname num@pair-differ-ci-zero\endcsname{neither interval excludes zero}
\expandafter\def\csname num@kappa-bands\endcsname{0.62 to 0.78}
\expandafter\def\csname num@kappa-band-ge04\endcsname{0.77}
\expandafter\def\csname num@kappa-band-lt02\endcsname{0.62}
\expandafter\def\csname num@flight-pooled-pm\endcsname{0.85}
\expandafter\def\csname num@flight-prompt-pm\endcsname{0.83}
\expandafter\def\csname num@footheight-pooled-pm\endcsname{0.87}
\expandafter\def\csname num@gen-lt02-pm\endcsname{91\%}
\expandafter\def\csname num@real-lt02-pm\endcsname{95\%}
\expandafter\def\csname num@real-lt02-ci-pm\endcsname{90 to 100\%}
\expandafter\def\csname num@gen-02to03-pm\endcsname{94\%}
\expandafter\def\csname num@real-02to03-pm\endcsname{99\%}
\expandafter\def\csname num@real-02to03-ci-pm\endcsname{95 to 100\%}
\expandafter\def\csname num@gen-03to04-pm\endcsname{73\%}
\expandafter\def\csname num@real-03to04-pm\endcsname{67\%}
\expandafter\def\csname num@real-03to04-ci-pm\endcsname{51 to 81\%}
\expandafter\def\csname num@gen-ge04-pm\endcsname{23\%}
\expandafter\def\csname num@real-ge04-pm\endcsname{5\%}
\expandafter\def\csname num@real-ge04-ci-pm\endcsname{0 to 14\%}
\expandafter\def\csname num@real-flight-auroc-pm\endcsname{0.91}
\expandafter\def\csname num@flight-pooled-gmt\endcsname{0.81}
\expandafter\def\csname num@flight-prompt-gmt\endcsname{0.80}
\expandafter\def\csname num@footheight-pooled-gmt\endcsname{0.84}
\expandafter\def\csname num@gen-lt02-gmt\endcsname{87\%}
\expandafter\def\csname num@real-lt02-gmt\endcsname{83\%}
\expandafter\def\csname num@real-lt02-ci-gmt\endcsname{73 to 91\%}
\expandafter\def\csname num@gen-02to03-gmt\endcsname{93\%}
\expandafter\def\csname num@real-02to03-gmt\endcsname{99\%}
\expandafter\def\csname num@real-02to03-ci-gmt\endcsname{95 to 100\%}
\expandafter\def\csname num@gen-03to04-gmt\endcsname{81\%}
\expandafter\def\csname num@real-03to04-gmt\endcsname{86\%}
\expandafter\def\csname num@real-03to04-ci-gmt\endcsname{74 to 95\%}
\expandafter\def\csname num@gen-ge04-gmt\endcsname{26\%}
\expandafter\def\csname num@real-ge04-gmt\endcsname{19\%}
\expandafter\def\csname num@real-ge04-ci-gmt\endcsname{5 to 38\%}
\expandafter\def\csname num@real-flight-auroc-gmt\endcsname{0.70}
\expandafter\def\csname num@flight-pooled-range\endcsname{0.81 to 0.85}
\expandafter\def\csname num@gen-lt02-range\endcsname{87 to 91\%}
\expandafter\def\csname num@real-lt02-range\endcsname{83 to 95\%}
\expandafter\def\csname num@gen-02to03-range\endcsname{93 to 94\%}
\expandafter\def\csname num@real-02to03-range\endcsname{99\%}
\expandafter\def\csname num@gen-03to04-range\endcsname{73 to 81\%}
\expandafter\def\csname num@real-03to04-range\endcsname{67 to 86\%}
\expandafter\def\csname num@gen-ge04-range\endcsname{23 to 26\%}
\expandafter\def\csname num@real-ge04-range\endcsname{5 to 19\%}
\expandafter\def\csname num@real-n\endcsname{194}
\expandafter\def\csname num@real-n-ge04\endcsname{21}
\expandafter\def\csname num@skate-band\endcsname{0.52 to 0.54}
\expandafter\def\csname num@skate-pooled\endcsname{0.60 to 0.61}
\expandafter\def\csname num@skate-prompt\endcsname{0.61 to 0.62}
\expandafter\def\csname num@pen-band\endcsname{0.51 to 0.52}
\expandafter\def\csname num@pen-pooled\endcsname{0.45 to 0.46}
\expandafter\def\csname num@pen-prompt\endcsname{0.46}
\expandafter\def\csname num@jerk-band\endcsname{0.59}
\expandafter\def\csname num@jerk-pooled\endcsname{0.72 to 0.74}
\expandafter\def\csname num@jerk-prompt\endcsname{0.71}
\expandafter\def\csname num@floating-band\endcsname{0.43 to 0.47}
\expandafter\def\csname num@floating-pooled\endcsname{0.59}
\expandafter\def\csname num@floating-prompt\endcsname{0.59}
\expandafter\def\csname num@xcom-band\endcsname{0.64 to 0.67}
\expandafter\def\csname num@xcom-pooled\endcsname{0.64 to 0.67}
\expandafter\def\csname num@xcom-prompt\endcsname{0.65 to 0.67}
\expandafter\def\csname num@lean-band\endcsname{0.66}
\expandafter\def\csname num@lean-pooled\endcsname{0.75 to 0.76}
\expandafter\def\csname num@lean-prompt\endcsname{0.73}
\expandafter\def\csname num@pelvis-band\endcsname{0.67 to 0.68}
\expandafter\def\csname num@pelvis-pooled\endcsname{0.76 to 0.77}
\expandafter\def\csname num@pelvis-prompt\endcsname{0.64 to 0.65}
\expandafter\def\csname num@pen-pooled-ci\endcsname{$[0.44, 0.47]$}
\expandafter\def\csname num@art-gain-max\endcsname{0.013}
\expandafter\def\csname num@xcom-gain-pm\endcsname{$+0.037$ $[+0.023, +0.054]$}
\expandafter\def\csname num@intensity-auc-pm\endcsname{0.893}
\expandafter\def\csname num@all-auc-pm\endcsname{0.954}
\expandafter\def\csname num@intensity-xcom-auc-pm\endcsname{0.929}
\expandafter\def\csname num@how-gain-pm\endcsname{$+0.061$ $[+0.044, +0.083]$}
\expandafter\def\csname num@how-gain-xcom-pm\endcsname{$+0.025$ $[+0.017, +0.033]$}
\expandafter\def\csname num@lean-mean-single-pm\endcsname{0.74}
\expandafter\def\csname num@landing-single-pm\endcsname{0.74}
\expandafter\def\csname num@xcom-gain-gmt\endcsname{$+0.061$ $[+0.042, +0.083]$}
\expandafter\def\csname num@intensity-auc-gmt\endcsname{0.854}
\expandafter\def\csname num@all-auc-gmt\endcsname{0.943}
\expandafter\def\csname num@intensity-xcom-auc-gmt\endcsname{0.915}
\expandafter\def\csname num@how-gain-gmt\endcsname{$+0.088$ $[+0.066, +0.115]$}
\expandafter\def\csname num@how-gain-xcom-gmt\endcsname{$+0.028$ $[+0.021, +0.035]$}
\expandafter\def\csname num@lean-mean-single-gmt\endcsname{0.78}
\expandafter\def\csname num@landing-single-gmt\endcsname{0.61}
\expandafter\def\csname num@how-single-range\endcsname{0.74}
\expandafter\def\csname num@xcom-gain-range\endcsname{$+0.037$ to $+0.061$}
\expandafter\def\csname num@how-gain-both\endcsname{0.061 and 0.088}
\expandafter\def\csname num@how-gain-xcom-both\endcsname{0.025 and 0.028}
\expandafter\def\csname num@posture-gain-max\endcsname{0.013}
\expandafter\def\csname num@m1000-raw-pm\endcsname{18.0}
\expandafter\def\csname num@m1000-raw-ci-pm\endcsname{$[-22.1, -13.9]$}
\expandafter\def\csname num@m1000-band-pm\endcsname{$-3.5$ $[-6.9, +0.0]$}
\expandafter\def\csname num@m1000-explained-pm\endcsname{80\%}
\expandafter\def\csname num@m1000-raw-gmt\endcsname{14.5}
\expandafter\def\csname num@m1000-raw-ci-gmt\endcsname{$[-19.1, -10.0]$}
\expandafter\def\csname num@m1000-band-gmt\endcsname{$+0.1$ $[-3.5, +3.8]$}
\expandafter\def\csname num@m1000-explained-gmt\endcsname{101\%}
\expandafter\def\csname num@m1000-raw-range\endcsname{14 to 18}
\expandafter\def\csname num@m1000-band-range\endcsname{-0.1 to 3.5}
\expandafter\def\csname num@m1000-long\endcsname{78\%}
\expandafter\def\csname num@m50-long\endcsname{65\%}
\expandafter\def\csname num@md-vs50-raw-pm\endcsname{30.2}
\expandafter\def\csname num@md-vs50-band-pm\endcsname{20.5}
\expandafter\def\csname num@md-vs50-band-ci-pm\endcsname{$[+15.8, +25.2]$}
\expandafter\def\csname num@md-vs50-raw-gmt\endcsname{35.3}
\expandafter\def\csname num@md-vs50-band-gmt\endcsname{27.7}
\expandafter\def\csname num@md-vs50-band-ci-gmt\endcsname{$[+23.0, +32.6]$}
\expandafter\def\csname num@md-vs1000-raw-pm\endcsname{48.2}
\expandafter\def\csname num@md-vs1000-band-pm\endcsname{24.1}
\expandafter\def\csname num@md-vs1000-band-ci-pm\endcsname{$[+19.3, +29.0]$}
\expandafter\def\csname num@md-vs1000-raw-gmt\endcsname{49.8}
\expandafter\def\csname num@md-vs1000-band-gmt\endcsname{27.7}
\expandafter\def\csname num@md-vs1000-band-ci-gmt\endcsname{$[+22.8, +32.5]$}
\expandafter\def\csname num@md-explained-range\endcsname{21 to 50\%}
\expandafter\def\csname num@md-long\endcsname{54\%}
\expandafter\def\csname num@mm-vs50-raw-pm\endcsname{5.1}
\expandafter\def\csname num@mm-vs50-raw-ci-pm\endcsname{$[-0.4, +10.2]$}
\expandafter\def\csname num@mm-vs50-band-pm\endcsname{12.2}
\expandafter\def\csname num@mm-vs50-band-ci-pm\endcsname{$[+8.5, +15.4]$}
\expandafter\def\csname num@mm-vs50-raw-gmt\endcsname{8.3}
\expandafter\def\csname num@mm-vs50-raw-ci-gmt\endcsname{$[+2.4, +13.8]$}
\expandafter\def\csname num@mm-vs50-band-gmt\endcsname{14.8}
\expandafter\def\csname num@mm-vs50-band-ci-gmt\endcsname{$[+10.6, +18.7]$}
\expandafter\def\csname num@mm-long\endcsname{71\%}
\expandafter\def\csname num@metric-order-range\endcsname{seven to twelve}
\expandafter\def\csname num@pen-order-range\endcsname{six or seven}
\expandafter\def\csname num@bon-random-pm\endcsname{66.9\%}
\expandafter\def\csname num@bon-pick-pm\endcsname{78.1\%}
\expandafter\def\csname num@bon-oracle-pm\endcsname{80.9\%}
\expandafter\def\csname num@bon-ipick-pm\endcsname{77.1\%}
\expandafter\def\csname num@bon-share-pm\endcsname{10.3 of 11.2}
\expandafter\def\csname num@bon-random-gmt\endcsname{66.2\%}
\expandafter\def\csname num@bon-pick-gmt\endcsname{77.2\%}
\expandafter\def\csname num@bon-oracle-gmt\endcsname{80.3\%}
\expandafter\def\csname num@bon-ipick-gmt\endcsname{76.1\%}
\expandafter\def\csname num@bon-share-gmt\endcsname{9.9 of 10.9}
\expandafter\def\csname num@bon-ishift\endcsname{0.13}
\expandafter\def\csname num@bon-ashift\endcsname{0.12}
\expandafter\def\csname num@bal05-kept\endcsname{6,925}
\expandafter\def\csname num@bal05-n\endcsname{7,920}
\expandafter\def\csname num@bal05-walk-flight05\endcsname{22\%}
\expandafter\def\csname num@bal05-dropped-range\endcsname{10 to 39\%}
\expandafter\def\csname num@bal05-dropped-MDM-1000\endcsname{27\%}
\expandafter\def\csname num@bal05-dropped-MDM-50\endcsname{18\%}
\expandafter\def\csname num@bal05-dropped-MoMask\endcsname{39\%}
\expandafter\def\csname num@bal05-dropped-MotionDiffuse\endcsname{10\%}
\expandafter\def\csname num@bal05-flight-pooled-pm\endcsname{0.87}
\expandafter\def\csname num@bal05-ge04-pm\endcsname{15\%}
\expandafter\def\csname num@bal05-flight-pooled-gmt\endcsname{0.81}
\expandafter\def\csname num@bal05-ge04-gmt\endcsname{21\%}
\expandafter\def\csname num@bal05-skate-band\endcsname{0.50 to 0.53}
\expandafter\def\csname num@bal05-pen-band\endcsname{0.50}
\expandafter\def\csname num@bal05-floating-band\endcsname{0.49 to 0.50}
\expandafter\def\csname num@bal05-jerk-band\endcsname{0.51 to 0.53}
\expandafter\def\csname num@bal05-footheight-band\endcsname{0.64 to 0.65}
\expandafter\def\csname num@bal05-xcom-band\endcsname{0.75}
\expandafter\def\csname num@bal05-art-gain-max\endcsname{0.019}
\expandafter\def\csname num@bal05-xcom-gain-range\endcsname{$+0.047$ to $+0.076$}
\expandafter\def\csname num@bal05-m1000-band-pm\endcsname{$-2.1$ $[-5.5, +1.4]$}
\expandafter\def\csname num@bal05-m1000-raw-pm\endcsname{16.1}
\expandafter\def\csname num@bal05-mm-vs50-raw-pm\endcsname{14.3}
\expandafter\def\csname num@bal05-mm-vs50-band-pm\endcsname{11.8}
\expandafter\def\csname num@bal05-m1000-band-gmt\endcsname{$+1.6$ $[-2.1, +5.7]$}
\expandafter\def\csname num@bal05-m1000-raw-gmt\endcsname{12.5}
\expandafter\def\csname num@bal05-mm-vs50-raw-gmt\endcsname{18.6}
\expandafter\def\csname num@bal05-mm-vs50-band-gmt\endcsname{16.3}
\expandafter\def\csname num@bal05-md-band-range\endcsname{6 to 27}
\expandafter\def\csname num@bal10-kept\endcsname{6,366}
\expandafter\def\csname num@bal10-n\endcsname{7,920}
\expandafter\def\csname num@bal10-walk-flight05\endcsname{22\%}
\expandafter\def\csname num@bal10-dropped-range\endcsname{24 to 57\%}
\expandafter\def\csname num@bal10-dropped-MDM-1000\endcsname{40\%}
\expandafter\def\csname num@bal10-dropped-MDM-50\endcsname{28\%}
\expandafter\def\csname num@bal10-dropped-MoMask\endcsname{57\%}
\expandafter\def\csname num@bal10-dropped-MotionDiffuse\endcsname{24\%}
\expandafter\def\csname num@bal10-flight-pooled-pm\endcsname{0.85}
\expandafter\def\csname num@bal10-ge04-pm\endcsname{10\%}
\expandafter\def\csname num@bal10-flight-pooled-gmt\endcsname{0.79}
\expandafter\def\csname num@bal10-ge04-gmt\endcsname{16\%}
\expandafter\def\csname num@bal10-skate-band\endcsname{0.50 to 0.52}
\expandafter\def\csname num@bal10-pen-band\endcsname{0.49 to 0.51}
\expandafter\def\csname num@bal10-floating-band\endcsname{0.50}
\expandafter\def\csname num@bal10-jerk-band\endcsname{0.49 to 0.51}
\expandafter\def\csname num@bal10-footheight-band\endcsname{0.61 to 0.62}
\expandafter\def\csname num@bal10-xcom-band\endcsname{0.77 to 0.80}
\expandafter\def\csname num@bal10-art-gain-max\endcsname{0.020}
\expandafter\def\csname num@bal10-xcom-gain-range\endcsname{$+0.059$ to $+0.087$}
\expandafter\def\csname num@bal10-m1000-band-pm\endcsname{$-0.6$ $[-4.4, +2.7]$}
\expandafter\def\csname num@bal10-m1000-raw-pm\endcsname{15.6}
\expandafter\def\csname num@bal10-mm-vs50-raw-pm\endcsname{18.0}
\expandafter\def\csname num@bal10-mm-vs50-band-pm\endcsname{10.2}
\expandafter\def\csname num@bal10-m1000-band-gmt\endcsname{$+3.3$ $[-1.0, +7.6]$}
\expandafter\def\csname num@bal10-m1000-raw-gmt\endcsname{11.8}
\expandafter\def\csname num@bal10-mm-vs50-raw-gmt\endcsname{19.1}
\expandafter\def\csname num@bal10-mm-vs50-band-gmt\endcsname{11.9}
\expandafter\def\csname num@bal10-md-band-range\endcsname{6 to 24}
\expandafter\def\csname num@ret-n\endcsname{424}
\expandafter\def\csname num@ret-prompts\endcsname{168}
\expandafter\def\csname num@ret-agree-pm\endcsname{88\%}
\expandafter\def\csname num@ret-kappa-pm\endcsname{0.73}
\expandafter\def\csname num@ret-pyroki-pm\endcsname{65\%}
\expandafter\def\csname num@ret-gmr-pm\endcsname{71\%}
\expandafter\def\csname num@ret-diff-pm\endcsname{$+5.9$ $[+2.3, +9.5]$}
\expandafter\def\csname num@ret-long-pyroki-pm\endcsname{21\%}
\expandafter\def\csname num@ret-long-gmr-pm\endcsname{35\%}
\expandafter\def\csname num@ret-same-pm\endcsname{5 of 6}
\expandafter\def\csname num@ret-agree-gmt\endcsname{90\%}
\expandafter\def\csname num@ret-kappa-gmt\endcsname{0.77}
\expandafter\def\csname num@ret-pyroki-gmt\endcsname{64\%}
\expandafter\def\csname num@ret-gmr-gmt\endcsname{67\%}
\expandafter\def\csname num@ret-diff-gmt\endcsname{$+2.8$ $[-0.5, +6.0]$}
\expandafter\def\csname num@ret-long-pyroki-gmt\endcsname{26\%}
\expandafter\def\csname num@ret-long-gmr-gmt\endcsname{33\%}
\expandafter\def\csname num@ret-same-gmt\endcsname{5 of 6}
\expandafter\def\csname num@ret-agree-range\endcsname{88 to 90\%}
\expandafter\def\csname num@ret-kappa-range\endcsname{0.73 to 0.77}
\expandafter\def\csname num@out-n\endcsname{7,920}
\expandafter\def\csname num@out-reproduces\endcsname{100.0\%}
\expandafter\def\csname num@out-contact-agree\endcsname{98.6\%}
\expandafter\def\csname num@out-fall-rate\endcsname{19.6\%}
\expandafter\def\csname num@out-fall-share\endcsname{58\%}
\expandafter\def\csname num@out-rule015-rate\endcsname{51.3\%}
\expandafter\def\csname num@out-rule040-rate\endcsname{21.4\%}
\expandafter\def\csname num@out-flight-fall\endcsname{0.70}
\expandafter\def\csname num@out-flight-rule\endcsname{0.81}
\expandafter\def\csname num@out-xcom-fall-band\endcsname{0.76 $[0.73, 0.79]$}
\expandafter\def\csname num@out-xcom-fall-gain\endcsname{$+0.142$ $[+0.102, +0.183]$}
\expandafter\def\csname num@out-others-fall-range\endcsname{0.48 to 0.66}
\expandafter\def\csname num@out-art-fall-gain-max\endcsname{0.034}
\expandafter\def\csname num@out-art-fall-gain-metric\endcsname{foot height}
\expandafter\def\csname num@out-xcom-gain-015\endcsname{$+0.021$}
\expandafter\def\csname num@out-xcom-gain-040\endcsname{$+0.132$}
\expandafter\def\csname num@art-n\endcsname{100}
\expandafter\def\csname num@art-slide-pct\endcsname{100}
\expandafter\def\csname num@art-slide-pcts\endcsname{81, 97 and 100}
\expandafter\def\csname num@art-slide-pm\endcsname{$-3$ $[-7, +0]$}
\expandafter\def\csname num@art-slide-gmt\endcsname{$-7$ $[-12, -3]$}
\expandafter\def\csname num@art-jitter-pct\endcsname{100}
\expandafter\def\csname num@art-jitter-pcts\endcsname{78, 91 and 100}
\expandafter\def\csname num@art-jitter-pm\endcsname{$-1$ $[-3, +0]$}
\expandafter\def\csname num@art-jitter-gmt\endcsname{$-1$ $[-3, +0]$}
\expandafter\def\csname num@art-float-pct\endcsname{96}
\expandafter\def\csname num@art-float-pcts\endcsname{79, 89 and 96}
\expandafter\def\csname num@art-float-pm\endcsname{$-24$ $[-32, -16]$}
\expandafter\def\csname num@art-float-gmt\endcsname{$-12$ $[-19, -6]$}
\expandafter\def\csname num@surv-slide-fit\endcsname{100 to 102\%}
\expandafter\def\csname num@surv-slide-keypoints\endcsname{77 to 98\%}
\expandafter\def\csname num@surv-slide-robot\endcsname{57 to 67\%}
\expandafter\def\csname num@surv-slide-robot-pcts\endcsname{82, 93 and 99}
\expandafter\def\csname num@surv-float-fit\endcsname{100\%}
\expandafter\def\csname num@surv-float-keypoints\endcsname{100\%}
\expandafter\def\csname num@surv-float-robot\endcsname{14 to 36\%}
\expandafter\def\csname num@surv-float-robot-pcts\endcsname{61, 73 and 79}
\expandafter\def\csname num@surv-jitter-fit\endcsname{48 to 55\%}
\expandafter\def\csname num@surv-jitter-keypoints\endcsname{94 to 98\%}
\expandafter\def\csname num@surv-jitter-robot\endcsname{10 to 13\%}
\expandafter\def\csname num@surv-jitter-robot-pcts\endcsname{69, 71 and 80}
\expandafter\def\csname num@surv-float-robot-cm\endcsname{0.3, 1.8 and 2.9}
\expandafter\def\csname num@fallart-slide-fall\endcsname{$+7$ $[+3, +12]$}
\expandafter\def\csname num@fallart-slide-rule\endcsname{$+7$ $[+3, +12]$}
\expandafter\def\csname num@fallart-float-fall\endcsname{$+2$ $[+0, +5]$}
\expandafter\def\csname num@fallart-float-rule\endcsname{$+12$ $[+6, +19]$}
\expandafter\def\csname num@fallart-jitter-fall\endcsname{$+0$ $[+0, +0]$}
\expandafter\def\csname num@fallart-jitter-rule\endcsname{$+1$ $[+0, +3]$}
\expandafter\def\csname num@fid-n\endcsname{206}
\expandafter\def\csname num@fid-int-r3-range\endcsname{$-0.003$ to $+0.008$}
\expandafter\def\csname num@fid-full-r3-range\endcsname{$-0.027$ to $+0.021$}
\expandafter\def\csname num@fid-inte-r3-50\endcsname{$-0.001$ $[-0.025, +0.025]$}
\expandafter\def\csname num@fid-inte-r1-50\endcsname{$+0.014$ $[-0.014, +0.041]$}
\expandafter\def\csname num@fid-full-r3-50\endcsname{$-0.027$ $[-0.054, -0.002]$}
\expandafter\def\csname num@fid-full-r1-50\endcsname{$-0.014$ $[-0.045, +0.015]$}
\expandafter\def\csname num@fid-inte-r3-1000\endcsname{$+0.008$ $[-0.019, +0.039]$}
\expandafter\def\csname num@fid-inte-r1-1000\endcsname{$+0.006$ $[-0.028, +0.038]$}
\expandafter\def\csname num@fid-full-r3-1000\endcsname{$+0.021$ $[-0.008, +0.051]$}
\expandafter\def\csname num@fid-full-r1-1000\endcsname{$+0.038$ $[+0.005, +0.069]$}
\expandafter\def\csname num@fid-inte-r3-mm\endcsname{$-0.003$ $[-0.020, +0.014]$}
\expandafter\def\csname num@fid-inte-r1-mm\endcsname{$-0.002$ $[-0.025, +0.022]$}
\expandafter\def\csname num@fid-full-r3-mm\endcsname{$-0.008$ $[-0.021, +0.007]$}
\expandafter\def\csname num@fid-full-r1-mm\endcsname{$-0.004$ $[-0.025, +0.016]$}
\expandafter\def\csname num@rob-art-boost-max\endcsname{0.009}
\expandafter\def\csname num@rob-xcom-boost\endcsname{$+0.021$ and $+0.031$}
\expandafter\def\csname num@rob-pelvis-boost\endcsname{$+0.012$ and $+0.021$}
\expandafter\def\csname num@rob-lean-boost\endcsname{$+0.008$ and $+0.011$}
\expandafter\def\csname num@rob-xcom-six\endcsname{0.73 to 0.74}
\expandafter\def\csname num@rob-jerk-six\endcsname{0.52 to 0.53}
\expandafter\def\csname num@rob-leanmean-all\endcsname{0.69 and 0.72}
\expandafter\def\csname num@rob-leanmean-bal-all\endcsname{0.70 and 0.73}
\expandafter\def\csname num@rob-landing-all\endcsname{0.65 and 0.62}
\expandafter\def\csname num@rob-landing-bal-all\endcsname{0.55 and 0.56}
\expandafter\def\csname num@rob-landing-bal-0204\endcsname{0.75}
\expandafter\def\csname num@bonfall-random\endcsname{80.4}
\expandafter\def\csname num@bonfall-oracle\endcsname{91.7}
\expandafter\def\csname num@bonfall-ipick\endcsname{85.4}
\expandafter\def\csname num@bonfall-igain\endcsname{$+4.9$ $[+4.0, +5.9]$}
\expandafter\def\csname num@bonfall-pick\endcsname{86.8}
\expandafter\def\csname num@bonfall-gain\endcsname{$+6.4$ $[+5.4, +7.3]$}
\expandafter\def\csname num@fjh-n\endcsname{236}
\expandafter\def\csname num@fjh-n-skip\endcsname{9}
\expandafter\def\csname num@fjh-n-all\endcsname{245}
\expandafter\def\csname num@fjh-rand-r1-50\endcsname{0.116 $[0.094, 0.140]$}
\expandafter\def\csname num@fjh-inte-r1-50\endcsname{$+0.009$ $[-0.011, +0.031]$}
\expandafter\def\csname num@fjh-full-r1-50\endcsname{$+0.011$ $[-0.011, +0.035]$}
\expandafter\def\csname num@fjh-rand-r3-50\endcsname{0.263 $[0.223, 0.301]$}
\expandafter\def\csname num@fjh-inte-r3-50\endcsname{$+0.029$ $[-0.002, +0.062]$}
\expandafter\def\csname num@fjh-full-r3-50\endcsname{$+0.024$ $[-0.007, +0.054]$}
\expandafter\def\csname num@fjh-rand-mm-50\endcsname{3.789 $[3.590, 3.993]$}
\expandafter\def\csname num@fjh-inte-mm-50\endcsname{$+0.093$ $[-0.042, +0.222]$}
\expandafter\def\csname num@fjh-full-mm-50\endcsname{$+0.153$ $[+0.020, +0.285]$}
\expandafter\def\csname num@fjh-rand-r1-1000\endcsname{0.124 $[0.101, 0.150]$}
\expandafter\def\csname num@fjh-inte-r1-1000\endcsname{$-0.004$ $[-0.028, +0.021]$}
\expandafter\def\csname num@fjh-full-r1-1000\endcsname{$-0.005$ $[-0.029, +0.018]$}
\expandafter\def\csname num@fjh-rand-r3-1000\endcsname{0.277 $[0.240, 0.316]$}
\expandafter\def\csname num@fjh-inte-r3-1000\endcsname{$-0.010$ $[-0.042, +0.025]$}
\expandafter\def\csname num@fjh-full-r3-1000\endcsname{$-0.025$ $[-0.061, +0.009]$}
\expandafter\def\csname num@fjh-rand-mm-1000\endcsname{3.441 $[3.281, 3.603]$}
\expandafter\def\csname num@fjh-inte-mm-1000\endcsname{$+0.096$ $[-0.026, +0.221]$}
\expandafter\def\csname num@fjh-full-mm-1000\endcsname{$+0.157$ $[+0.038, +0.277]$}
\expandafter\def\csname num@fjh-rand-r1-mm\endcsname{0.152 $[0.128, 0.177]$}
\expandafter\def\csname num@fjh-inte-r1-mm\endcsname{$-0.006$ $[-0.024, +0.013]$}
\expandafter\def\csname num@fjh-full-r1-mm\endcsname{$+0.009$ $[-0.012, +0.031]$}
\expandafter\def\csname num@fjh-rand-r3-mm\endcsname{0.370 $[0.330, 0.412]$}
\expandafter\def\csname num@fjh-inte-r3-mm\endcsname{$-0.016$ $[-0.045, +0.013]$}
\expandafter\def\csname num@fjh-full-r3-mm\endcsname{$+0.006$ $[-0.021, +0.036]$}
\expandafter\def\csname num@fjh-rand-mm-mm\endcsname{3.047 $[2.886, 3.202]$}
\expandafter\def\csname num@fjh-inte-mm-mm\endcsname{$+0.078$ $[+0.007, +0.152]$}
\expandafter\def\csname num@fjh-full-mm-mm\endcsname{$+0.032$ $[-0.045, +0.099]$}
\expandafter\def\csname num@fjh-int-r1-range\endcsname{$-0.006$ to $+0.009$}
\expandafter\def\csname num@fjh-int-r3-range\endcsname{$-0.016$ to $+0.029$}
\expandafter\def\csname num@fjh-int-mm-range\endcsname{$+0.078$ to $+0.096$}
\expandafter\def\csname num@fjh-full-r1-range\endcsname{$-0.005$ to $+0.011$}
\expandafter\def\csname num@fjh-full-r3-range\endcsname{$-0.025$ to $+0.024$}
\expandafter\def\csname num@fjh-full-mm-range\endcsname{$+0.032$ to $+0.157$}
\expandafter\def\csname num@fjh-flight-n\endcsname{245}
\expandafter\def\csname num@fjh-flight-rand-50\endcsname{72.2\%}
\expandafter\def\csname num@fjh-flight-any-50\endcsname{89.8\%}
\expandafter\def\csname num@fjh-flight-inte-50\endcsname{67.3\%}
\expandafter\def\csname num@fjh-flight-inte-diff-50\endcsname{$-4.9$ $[-8.8, -1.0]$}
\expandafter\def\csname num@fjh-flight-full-50\endcsname{66.1\%}
\expandafter\def\csname num@fjh-flight-full-diff-50\endcsname{$-6.1$ $[-10.1, -2.8]$}
\expandafter\def\csname num@fjh-flight-rand-1000\endcsname{70.9\%}
\expandafter\def\csname num@fjh-flight-any-1000\endcsname{93.1\%}
\expandafter\def\csname num@fjh-flight-inte-1000\endcsname{66.5\%}
\expandafter\def\csname num@fjh-flight-inte-diff-1000\endcsname{$-4.4$ $[-8.5, -0.2]$}
\expandafter\def\csname num@fjh-flight-full-1000\endcsname{66.1\%}
\expandafter\def\csname num@fjh-flight-full-diff-1000\endcsname{$-4.8$ $[-8.6, -0.9]$}
\expandafter\def\csname num@fjh-flight-rand-mm\endcsname{58.7\%}
\expandafter\def\csname num@fjh-flight-any-mm\endcsname{80.0\%}
\expandafter\def\csname num@fjh-flight-inte-mm\endcsname{63.7\%}
\expandafter\def\csname num@fjh-flight-inte-diff-mm\endcsname{$+5.0$ $[+0.8, +9.2]$}
\expandafter\def\csname num@fjh-flight-full-mm\endcsname{62.0\%}
\expandafter\def\csname num@fjh-flight-full-diff-mm\endcsname{$+3.4$ $[-0.6, +7.2]$}
\expandafter\def\csname num@fjh-flight-inte-diff-range\endcsname{$-4.9$ to $+5.0$}
\expandafter\def\csname num@fjh-flight-full-diff-range\endcsname{$-6.1$ to $+3.4$}
\expandafter\def\csname num@fjh-mix-inte-mm-50\endcsname{$-0.012$ $[-0.127, +0.096]$}
\expandafter\def\csname num@fjh-mix-full-mm-50\endcsname{$+0.144$ $[+0.031, +0.259]$}
\expandafter\def\csname num@fjh-mix-inte-mm-1000\endcsname{$-0.104$ $[-0.231, +0.013]$}
\expandafter\def\csname num@fjh-mix-full-mm-1000\endcsname{$-0.203$ $[-0.330, -0.077]$}
\expandafter\def\csname num@fjh-mix-inte-mm-mm\endcsname{$+0.060$ $[-0.026, +0.147]$}
\expandafter\def\csname num@fjh-mix-full-mm-mm\endcsname{$+0.056$ $[-0.012, +0.128]$}
\expandafter\def\csname num@fjh-mix-flight-n\endcsname{22}
\expandafter\def\csname num@fjh-mix-flight-rand-50\endcsname{72.7\%}
\expandafter\def\csname num@fjh-mix-flight-any-50\endcsname{90.9\%}
\expandafter\def\csname num@fjh-mix-flight-inte-50\endcsname{59.1\%}
\expandafter\def\csname num@fjh-mix-flight-inte-diff-50\endcsname{$-13.6$ $[-27.3, -4.5]$}
\expandafter\def\csname num@fjh-mix-flight-full-50\endcsname{59.1\%}
\expandafter\def\csname num@fjh-mix-flight-full-diff-50\endcsname{$-13.6$ $[-27.3, -4.5]$}
\expandafter\def\csname num@fjh-mix-flight-rand-1000\endcsname{65.9\%}
\expandafter\def\csname num@fjh-mix-flight-any-1000\endcsname{86.4\%}
\expandafter\def\csname num@fjh-mix-flight-inte-1000\endcsname{59.1\%}
\expandafter\def\csname num@fjh-mix-flight-inte-diff-1000\endcsname{$-6.8$ $[-21.6, +5.7]$}
\expandafter\def\csname num@fjh-mix-flight-full-1000\endcsname{59.1\%}
\expandafter\def\csname num@fjh-mix-flight-full-diff-1000\endcsname{$-6.8$ $[-21.6, +5.7]$}
\expandafter\def\csname num@fjh-mix-flight-rand-mm\endcsname{69.3\%}
\expandafter\def\csname num@fjh-mix-flight-any-mm\endcsname{95.5\%}
\expandafter\def\csname num@fjh-mix-flight-inte-mm\endcsname{72.7\%}
\expandafter\def\csname num@fjh-mix-flight-inte-diff-mm\endcsname{$+3.4$ $[-9.1, +15.9]$}
\expandafter\def\csname num@fjh-mix-flight-full-mm\endcsname{77.3\%}
\expandafter\def\csname num@fjh-mix-flight-full-diff-mm\endcsname{$+8.0$ $[-4.6, +20.5]$}
\expandafter\def\csname num@fjh-mix-flight-inte-diff-range\endcsname{$-13.6$ to $+3.4$}
\expandafter\def\csname num@fjh-mix-flight-full-diff-range\endcsname{$-13.6$ to $+8.0$}
\expandafter\def\csname num@dpo-raw-pm\endcsname{$+19.5$ $[+11.5, +28.5]$}
\expandafter\def\csname num@dpo-band-pm\endcsname{$-12.0$ $[-17.2, -5.8]$}
\expandafter\def\csname num@dpo-raw-gmt\endcsname{$+13.5$ $[+1.5, +26.0]$}
\expandafter\def\csname num@dpo-band-gmt\endcsname{$-9.8$ $[-18.8, +0.0]$}
\expandafter\def\csname num@dpo-long-base\endcsname{56\%}
\expandafter\def\csname num@dpo-long-tuned\endcsname{22\%}
\expandafter\def\csname num@dpo-mix\endcsname{33, 20, 36 and 111 of 200}
\expandafter\def\csname num@dpo-n-prompts\endcsname{50}
\expandafter\def\csname num@dpo-pairs\endcsname{502}
\expandafter\def\csname num@lift-n\endcsname{100}
\expandafter\def\csname num@lift-contact-clean\endcsname{62\%}
\expandafter\def\csname num@lift-contact-lifted\endcsname{55, 22 and 0}
\expandafter\def\csname num@lift-hover-cm\endcsname{0.1, 0.1 and 0.2}
\expandafter\def\csname num@lift-pm\endcsname{$-3$ $[-7, +0]$}
\expandafter\def\csname num@lift-pm-recovered\endcsname{$+21$ $[+13, +29]$}
\expandafter\def\csname num@lift-pm-doses\endcsname{$-1$, $-4$ and $-3$}
\expandafter\def\csname num@lift-gmt\endcsname{$-1$ $[-3, +0]$}
\expandafter\def\csname num@lift-gmt-recovered\endcsname{$+11$ $[+5, +18]$}
\expandafter\def\csname num@lift-gmt-doses\endcsname{$+0$, $-1$ and $-1$}
\expandafter\def\csname num@mesh-pen-pooled-pm\endcsname{0.44 $[0.42, 0.46]$}
\expandafter\def\csname num@mesh-pen-prompt-pm\endcsname{0.53 $[0.49, 0.57]$}
\expandafter\def\csname num@mesh-pen-band-pm\endcsname{0.68 $[0.65, 0.71]$}
\expandafter\def\csname num@mesh-pen-gain-pm\endcsname{$+0.007$ $[+0.004, +0.013]$}
\expandafter\def\csname num@mesh-float-pooled-pm\endcsname{0.87 $[0.84, 0.89]$}
\expandafter\def\csname num@mesh-float-prompt-pm\endcsname{0.86 $[0.82, 0.89]$}
\expandafter\def\csname num@mesh-float-band-pm\endcsname{0.60 $[0.56, 0.64]$}
\expandafter\def\csname num@mesh-float-gain-pm\endcsname{$+0.002$ $[-0.000, +0.005]$}
\expandafter\def\csname num@mesh-pen-pooled-gmt\endcsname{0.46 $[0.44, 0.48]$}
\expandafter\def\csname num@mesh-pen-prompt-gmt\endcsname{0.53 $[0.49, 0.57]$}
\expandafter\def\csname num@mesh-pen-band-gmt\endcsname{0.66 $[0.62, 0.69]$}
\expandafter\def\csname num@mesh-pen-gain-gmt\endcsname{$+0.021$ $[+0.013, +0.031]$}
\expandafter\def\csname num@mesh-float-pooled-gmt\endcsname{0.82 $[0.80, 0.85]$}
\expandafter\def\csname num@mesh-float-prompt-gmt\endcsname{0.83 $[0.79, 0.86]$}
\expandafter\def\csname num@mesh-float-band-gmt\endcsname{0.61 $[0.58, 0.65]$}
\expandafter\def\csname num@mesh-float-gain-gmt\endcsname{$-0.001$ $[-0.004, +0.001]$}
\expandafter\def\csname num@mesh-pen-foot-share\endcsname{98\%}
\expandafter\def\csname num@mesh-pen-median\endcsname{4.9}
\expandafter\def\csname num@mesh-pen-zero\endcsname{3\%}
\expandafter\def\csname num@mesh-float-median\endcsname{5.6}
\expandafter\def\csname num@mesh-float-zero\endcsname{24\%}
\expandafter\def\csname num@pose-n-back\endcsname{474}
\expandafter\def\csname num@pose-back-pct\endcsname{6.0\%}
\expandafter\def\csname num@pose-fit-med-mm\endcsname{9.9}
\expandafter\def\csname num@pose-back-upright-n\endcsname{419}
\expandafter\def\csname num@pose-back-low-fail-pm\endcsname{89\%}
\expandafter\def\csname num@pose-back-low-fail-gmt\endcsname{96\%}
\expandafter\def\csname num@pose-back-fail-pm\endcsname{84\%}
\expandafter\def\csname num@pose-other-fail-pm\endcsname{30\%}
\expandafter\def\csname num@pose-fit-band-pm\endcsname{0.74}
\expandafter\def\csname num@pose-foot-band-pm\endcsname{0.67}
\expandafter\def\csname num@pose-bone-band-pm\endcsname{0.70}
\expandafter\def\csname num@pose-xcom-band-pm\endcsname{0.64}
\expandafter\def\csname num@pose-meshpen-band-pm\endcsname{0.68}
\expandafter\def\csname num@pose-fit-gain-pm\endcsname{$+0.047$ $[+0.030, +0.065]$}
\expandafter\def\csname num@pose-foot-gain-pm\endcsname{$+0.047$ $[+0.030, +0.067]$}
\expandafter\def\csname num@pose-bone-gain-pm\endcsname{$+0.021$ $[+0.015, +0.027]$}
\expandafter\def\csname num@pose-xcom-gain-pm\endcsname{$+0.037$ $[+0.023, +0.054]$}
\expandafter\def\csname num@pose-xcom-over-fit-gain-pm\endcsname{$+0.004$ $[+0.002, +0.006]$}
\expandafter\def\csname num@pose-xcom-over-pose-gain-pm\endcsname{$+0.001$ $[+0.000, +0.002]$}
\expandafter\def\csname num@pose-foot-over-fit-gain-pm\endcsname{$+0.003$ $[+0.001, +0.005]$}
\expandafter\def\csname num@pose-fit-over-foot-gain-pm\endcsname{$+0.002$ $[+0.000, +0.004]$}
\expandafter\def\csname num@pose-bone-over-fit-gain-pm\endcsname{$+0.000$ $[-0.000, +0.000]$}
\expandafter\def\csname num@pose-how-gain-pm\endcsname{$+0.061$ $[+0.044, +0.083]$}
\expandafter\def\csname num@pose-how-over-pose-gain-pm\endcsname{$+0.016$ $[+0.009, +0.024]$}
\expandafter\def\csname num@pose-pose-over-how-gain-pm\endcsname{$+0.005$ $[+0.001, +0.008]$}
\expandafter\def\csname num@pose-meshpen-gain-pm\endcsname{$+0.007$ $[+0.004, +0.013]$}
\expandafter\def\csname num@pose-meshpen-over-fit-gain-pm\endcsname{$-0.001$ $[-0.003, +0.000]$}
\expandafter\def\csname num@pose-back-fail-gmt\endcsname{95\%}
\expandafter\def\csname num@pose-other-fail-gmt\endcsname{30\%}
\expandafter\def\csname num@pose-fit-band-gmt\endcsname{0.75}
\expandafter\def\csname num@pose-foot-band-gmt\endcsname{0.67}
\expandafter\def\csname num@pose-bone-band-gmt\endcsname{0.72}
\expandafter\def\csname num@pose-xcom-band-gmt\endcsname{0.67}
\expandafter\def\csname num@pose-meshpen-band-gmt\endcsname{0.66}
\expandafter\def\csname num@pose-fit-gain-gmt\endcsname{$+0.068$ $[+0.050, +0.090]$}
\expandafter\def\csname num@pose-foot-gain-gmt\endcsname{$+0.065$ $[+0.047, +0.088]$}
\expandafter\def\csname num@pose-bone-gain-gmt\endcsname{$+0.033$ $[+0.025, +0.043]$}
\expandafter\def\csname num@pose-xcom-gain-gmt\endcsname{$+0.061$ $[+0.042, +0.083]$}
\expandafter\def\csname num@pose-xcom-over-fit-gain-gmt\endcsname{$+0.008$ $[+0.002, +0.014]$}
\expandafter\def\csname num@pose-xcom-over-pose-gain-gmt\endcsname{$+0.005$ $[+0.002, +0.010]$}
\expandafter\def\csname num@pose-foot-over-fit-gain-gmt\endcsname{$+0.003$ $[+0.000, +0.005]$}
\expandafter\def\csname num@pose-fit-over-foot-gain-gmt\endcsname{$+0.006$ $[+0.002, +0.009]$}
\expandafter\def\csname num@pose-bone-over-fit-gain-gmt\endcsname{$+0.001$ $[+0.000, +0.001]$}
\expandafter\def\csname num@pose-how-gain-gmt\endcsname{$+0.088$ $[+0.066, +0.115]$}
\expandafter\def\csname num@pose-how-over-pose-gain-gmt\endcsname{$+0.024$ $[+0.014, +0.036]$}
\expandafter\def\csname num@pose-pose-over-how-gain-gmt\endcsname{$+0.007$ $[+0.004, +0.010]$}
\expandafter\def\csname num@pose-meshpen-gain-gmt\endcsname{$+0.021$ $[+0.013, +0.031]$}
\expandafter\def\csname num@pose-meshpen-over-fit-gain-gmt\endcsname{$+0.000$ $[+0.000, +0.001]$}
\expandafter\def\csname num@pose-fit-band-fall\endcsname{0.74}
\expandafter\def\csname num@pose-foot-band-fall\endcsname{0.70}
\expandafter\def\csname num@pose-bone-band-fall\endcsname{0.72}
\expandafter\def\csname num@pose-xcom-band-fall\endcsname{0.76}
\expandafter\def\csname num@pose-meshpen-band-fall\endcsname{0.55}
\expandafter\def\csname num@pose-fit-gain-fall\endcsname{$+0.155$ $[+0.120, +0.191]$}
\expandafter\def\csname num@pose-foot-gain-fall\endcsname{$+0.146$ $[+0.112, +0.182]$}
\expandafter\def\csname num@pose-bone-gain-fall\endcsname{$+0.100$ $[+0.078, +0.123]$}
\expandafter\def\csname num@pose-xcom-gain-fall\endcsname{$+0.142$ $[+0.102, +0.183]$}
\expandafter\def\csname num@pose-xcom-over-fit-gain-fall\endcsname{$+0.021$ $[+0.006, +0.037]$}
\expandafter\def\csname num@pose-xcom-over-pose-gain-fall\endcsname{$+0.017$ $[+0.005, +0.030]$}
\expandafter\def\csname num@pose-foot-over-fit-gain-fall\endcsname{$+0.004$ $[-0.001, +0.010]$}
\expandafter\def\csname num@pose-fit-over-foot-gain-fall\endcsname{$+0.013$ $[+0.006, +0.022]$}
\expandafter\def\csname num@pose-bone-over-fit-gain-fall\endcsname{$+0.006$ $[+0.003, +0.008]$}
\expandafter\def\csname num@pose-how-gain-fall\endcsname{$+0.204$ $[+0.167, +0.245]$}
\expandafter\def\csname num@pose-how-over-pose-gain-fall\endcsname{$+0.057$ $[+0.038, +0.077]$}
\expandafter\def\csname num@pose-pose-over-how-gain-fall\endcsname{$+0.012$ $[+0.006, +0.018]$}
\expandafter\def\csname num@pose-meshpen-gain-fall\endcsname{$+0.048$ $[+0.030, +0.069]$}
\expandafter\def\csname num@pose-meshpen-over-fit-gain-fall\endcsname{$+0.001$ $[-0.001, +0.003]$}
\expandafter\def\csname num@pp-wb-skate-drift-rho-all\endcsname{$+0.45$ $[+0.41, +0.49]$}
\expandafter\def\csname num@pp-boost-skate-drift-gain-all\endcsname{$+0.020$ $[+0.011, +0.029]$}
\expandafter\def\csname num@pp-wb-skate-drift-rho-exec\endcsname{$+0.53$ $[+0.49, +0.57]$}
\expandafter\def\csname num@pp-boost-skate-drift-gain-exec\endcsname{$+0.011$ $[+0.003, +0.020]$}
\expandafter\def\csname num@pp-boost-drift-intensity-all\endcsname{0.64}
\expandafter\def\csname num@pp-boost-jerk-joint-gain-exec\endcsname{$+0.032$ $[+0.016, +0.050]$}
\expandafter\def\csname num@pp-boost-foot-joint-gain-exec\endcsname{0.011}
\expandafter\def\csname num@pp-boost-skate-joint-gain-exec\endcsname{$-0.001$}
\expandafter\def\csname num@pp-boost-single-max\endcsname{0.03}
\expandafter\def\csname num@pp-ridge-allart-joint-gain-exec\endcsname{0.27}
\expandafter\def\csname num@pp-boost-allart-joint-gain-exec\endcsname{0.04}
\expandafter\def\csname num@pp-nopelvis-foot-pm\endcsname{0.055}
\expandafter\def\csname num@pp-nopelvis-foot-gmt\endcsname{0.060}
\expandafter\def\csname num@pp-nopelvis-other-max\endcsname{0.014}
\expandafter\def\csname num@pp-tau-range\endcsname{0.67 to 1.00}
\expandafter\def\csname num@pp-gmd-band-pm\endcsname{0.44}
\expandafter\def\csname num@pp-gmd-band-gmt\endcsname{0.43}
\expandafter\def\csname num@pp-gmd-gain-max\endcsname{0.011}
\expandafter\def\csname num@pp-back-cell-range\endcsname{4.6 to 9.7\%}
\expandafter\def\csname num@pp-back-share-ge90\endcsname{90\%}
\expandafter\def\csname num@pp-swp-n\endcsname{451}
\expandafter\def\csname num@pp-swp-orig-pm\endcsname{15\%}
\expandafter\def\csname num@pp-swp-rate-pm\endcsname{63\%}
\expandafter\def\csname num@pp-swp-rate-ci-pm\endcsname{$[56, 70]$}
\expandafter\def\csname num@pp-swp-others-pm\endcsname{58\%}
\expandafter\def\csname num@pp-swp-f2e-pm\endcsname{220}
\expandafter\def\csname num@pp-swp-e2f-pm\endcsname{6}
\expandafter\def\csname num@pp-swp-orig-gmt\endcsname{5\%}
\expandafter\def\csname num@pp-swp-rate-gmt\endcsname{65\%}
\expandafter\def\csname num@pp-swp-rate-ci-gmt\endcsname{$[60, 70]$}
\expandafter\def\csname num@pp-swp-others-gmt\endcsname{59\%}
\expandafter\def\csname num@pp-swp-f2e-gmt\endcsname{274}
\expandafter\def\csname num@pp-swp-e2f-gmt\endcsname{5}
\expandafter\def\csname num@rev-retest-n\endcsname{256}
\expandafter\def\csname num@rev-retest-flips\endcsname{0}
\expandafter\def\csname num@rev-retest-dz-mm\endcsname{1.2}
\expandafter\def\csname num@rev-retest-batches\endcsname{4}
\expandafter\def\csname num@rev-flight-pooled-pm\endcsname{0.85 $[0.83, 0.87]$}
\expandafter\def\csname num@rev-flight-band-pm\endcsname{0.49 $[0.46, 0.51]$}
\expandafter\def\csname num@rev-rise-pooled-pm\endcsname{0.88 $[0.86, 0.90]$}
\expandafter\def\csname num@rev-rise-band-pm\endcsname{0.75 $[0.70, 0.79]$}
\expandafter\def\csname num@rev-rootspeed-pooled-pm\endcsname{0.58 $[0.55, 0.62]$}
\expandafter\def\csname num@rev-rootspeed-band-pm\endcsname{0.40 $[0.36, 0.44]$}
\expandafter\def\csname num@rev-jointspeed-pooled-pm\endcsname{0.72 $[0.69, 0.74]$}
\expandafter\def\csname num@rev-jointspeed-band-pm\endcsname{0.52 $[0.48, 0.57]$}
\expandafter\def\csname num@rev-flight-pooled-gmt\endcsname{0.81 $[0.78, 0.83]$}
\expandafter\def\csname num@rev-flight-band-gmt\endcsname{0.51 $[0.49, 0.54]$}
\expandafter\def\csname num@rev-rise-pooled-gmt\endcsname{0.84 $[0.82, 0.87]$}
\expandafter\def\csname num@rev-rise-band-gmt\endcsname{0.72 $[0.68, 0.76]$}
\expandafter\def\csname num@rev-rootspeed-pooled-gmt\endcsname{0.57 $[0.54, 0.60]$}
\expandafter\def\csname num@rev-rootspeed-band-gmt\endcsname{0.42 $[0.38, 0.46]$}
\expandafter\def\csname num@rev-jointspeed-pooled-gmt\endcsname{0.69 $[0.66, 0.72]$}
\expandafter\def\csname num@rev-jointspeed-band-gmt\endcsname{0.53 $[0.48, 0.57]$}
\expandafter\def\csname num@rev-kappa-rise-range\endcsname{0.52 to 0.73}
\expandafter\def\csname num@rev-rise-ratio\endcsname{0.83}
\expandafter\def\csname num@rev-rise-n\endcsname{4,232}
\expandafter\def\csname num@rev-margin-flight\endcsname{0.50}
\expandafter\def\csname num@rev-rise-ratio-iqr\endcsname{$[0.80, 0.87]$}
\expandafter\def\csname num@rev-airstart-n\endcsname{413}
\expandafter\def\csname num@rev-airstart-early-gmt\endcsname{87}
\expandafter\def\csname num@rev-airstart-fail-gmt\endcsname{58\%}
\expandafter\def\csname num@rev-falls-n\endcsname{1,552}
\expandafter\def\csname num@rev-falls-contact-before-trip\endcsname{137}
\expandafter\def\csname num@rev-falls-contact-lag-med\endcsname{0.34}
\expandafter\def\csname num@rev-falls-nocontact\endcsname{3}
\expandafter\def\csname num@rev-falls-pre-n\endcsname{169}
\expandafter\def\csname num@rev-falls-pre-ref-med\endcsname{0.62}
\expandafter\def\csname num@rev-landing-rise-rho\endcsname{0.72}
\expandafter\def\csname num@rev-landing-n\endcsname{1,382}
\expandafter\def\csname num@rs-n-exec-gmt\endcsname{5,245}
\expandafter\def\csname num@rs-rise-exec-gmt-med\endcsname{0.8}
\expandafter\def\csname num@rs-rise-exec-gmt-p90\endcsname{4.1}
\expandafter\def\csname num@rs-rise-exec-gmt-p99\endcsname{9.7}
\expandafter\def\csname num@rs-rise-exec-gmt-max\endcsname{27.2}
\expandafter\def\csname num@rs-rise-exec-gmt-over15\endcsname{12}
\expandafter\def\csname num@rs-top-exec-gmt-p99\endcsname{0.90}
\expandafter\def\csname num@rs-top-exec-gmt-max\endcsname{0.94}
\expandafter\def\csname num@rs-quick-exec-gmt-med\endcsname{2.0}
\expandafter\def\csname num@rs-quick-exec-gmt-p99\endcsname{13.2}
\expandafter\def\csname num@rs-first10-exec-gmt-p99\endcsname{8.9}
\expandafter\def\csname num@rs-rise-exec-gmt-lt02\endcsname{0.5}
\expandafter\def\csname num@rs-rise-exec-gmt-lt02-p99\endcsname{7.2}
\expandafter\def\csname num@rs-refrise-exec-gmt-lt02\endcsname{1.5}
\expandafter\def\csname num@rs-n-exec-gmt-lt02\endcsname{3,339}
\expandafter\def\csname num@rs-top-exec-gmt-lt02\endcsname{0.83}
\expandafter\def\csname num@rs-reftop-exec-gmt-lt02\endcsname{0.86}
\expandafter\def\csname num@rs-rise-exec-gmt-02to03\endcsname{0.7}
\expandafter\def\csname num@rs-rise-exec-gmt-02to03-p99\endcsname{6.6}
\expandafter\def\csname num@rs-refrise-exec-gmt-02to03\endcsname{12.7}
\expandafter\def\csname num@rs-n-exec-gmt-02to03\endcsname{660}
\expandafter\def\csname num@rs-top-exec-gmt-02to03\endcsname{0.83}
\expandafter\def\csname num@rs-reftop-exec-gmt-02to03\endcsname{0.97}
\expandafter\def\csname num@rs-rise-exec-gmt-03to04\endcsname{1.9}
\expandafter\def\csname num@rs-rise-exec-gmt-03to04-p99\endcsname{9.1}
\expandafter\def\csname num@rs-refrise-exec-gmt-03to04\endcsname{18.4}
\expandafter\def\csname num@rs-n-exec-gmt-03to04\endcsname{540}
\expandafter\def\csname num@rs-top-exec-gmt-03to04\endcsname{0.84}
\expandafter\def\csname num@rs-reftop-exec-gmt-03to04\endcsname{1.04}
\expandafter\def\csname num@rs-rise-exec-gmt-ge04\endcsname{2.7}
\expandafter\def\csname num@rs-rise-exec-gmt-ge04-p99\endcsname{12.1}
\expandafter\def\csname num@rs-refrise-exec-gmt-ge04\endcsname{17.9}
\expandafter\def\csname num@rs-n-exec-gmt-ge04\endcsname{706}
\expandafter\def\csname num@rs-top-exec-gmt-ge04\endcsname{0.85}
\expandafter\def\csname num@rs-reftop-exec-gmt-ge04\endcsname{1.04}
\expandafter\def\csname num@rs-n-fail-gmt\endcsname{2,675}
\expandafter\def\csname num@rs-rise-fail-gmt-med\endcsname{6.0}
\expandafter\def\csname num@rs-rise-fail-gmt-p90\endcsname{13.2}
\expandafter\def\csname num@rs-rise-fail-gmt-p99\endcsname{19.4}
\expandafter\def\csname num@rs-rise-fail-gmt-max\endcsname{40.5}
\expandafter\def\csname num@rs-rise-fail-gmt-over15\endcsname{156}
\expandafter\def\csname num@rs-top-fail-gmt-p99\endcsname{0.95}
\expandafter\def\csname num@rs-top-fail-gmt-max\endcsname{0.98}
\expandafter\def\csname num@rs-quick-fail-gmt-med\endcsname{7.5}
\expandafter\def\csname num@rs-quick-fail-gmt-p99\endcsname{30.4}
\expandafter\def\csname num@rs-first10-fail-gmt-p99\endcsname{22.8}
\expandafter\def\csname num@rs-rise-fail-gmt-lt02\endcsname{-0.1}
\expandafter\def\csname num@rs-rise-fail-gmt-lt02-p99\endcsname{7.6}
\expandafter\def\csname num@rs-refrise-fail-gmt-lt02\endcsname{1.3}
\expandafter\def\csname num@rs-n-fail-gmt-lt02\endcsname{514}
\expandafter\def\csname num@rs-top-fail-gmt-lt02\endcsname{0.82}
\expandafter\def\csname num@rs-reftop-fail-gmt-lt02\endcsname{0.86}
\expandafter\def\csname num@rs-rise-fail-gmt-02to03\endcsname{-0.0}
\expandafter\def\csname num@rs-rise-fail-gmt-02to03-p99\endcsname{8.0}
\expandafter\def\csname num@rs-refrise-fail-gmt-02to03\endcsname{9.1}
\expandafter\def\csname num@rs-n-fail-gmt-02to03\endcsname{52}
\expandafter\def\csname num@rs-top-fail-gmt-02to03\endcsname{0.83}
\expandafter\def\csname num@rs-reftop-fail-gmt-02to03\endcsname{0.95}
\expandafter\def\csname num@rs-rise-fail-gmt-03to04\endcsname{3.7}
\expandafter\def\csname num@rs-rise-fail-gmt-03to04-p99\endcsname{14.1}
\expandafter\def\csname num@rs-refrise-fail-gmt-03to04\endcsname{25.7}
\expandafter\def\csname num@rs-n-fail-gmt-03to04\endcsname{130}
\expandafter\def\csname num@rs-top-fail-gmt-03to04\endcsname{0.85}
\expandafter\def\csname num@rs-reftop-fail-gmt-03to04\endcsname{1.11}
\expandafter\def\csname num@rs-rise-fail-gmt-ge04\endcsname{8.3}
\expandafter\def\csname num@rs-rise-fail-gmt-ge04-p99\endcsname{20.5}
\expandafter\def\csname num@rs-refrise-fail-gmt-ge04\endcsname{34.9}
\expandafter\def\csname num@rs-n-fail-gmt-ge04\endcsname{1,979}
\expandafter\def\csname num@rs-top-fail-gmt-ge04\endcsname{0.90}
\expandafter\def\csname num@rs-reftop-fail-gmt-ge04\endcsname{1.20}
\expandafter\def\csname num@rs-n-exec-pm\endcsname{5,295}
\expandafter\def\csname num@rs-rise-exec-pm-med\endcsname{0.6}
\expandafter\def\csname num@rs-rise-exec-pm-p90\endcsname{3.6}
\expandafter\def\csname num@rs-rise-exec-pm-p99\endcsname{11.2}
\expandafter\def\csname num@rs-rise-exec-pm-max\endcsname{48.3}
\expandafter\def\csname num@rs-rise-exec-pm-over15\endcsname{31}
\expandafter\def\csname num@rs-top-exec-pm-p99\endcsname{0.88}
\expandafter\def\csname num@rs-top-exec-pm-max\endcsname{0.95}
\expandafter\def\csname num@rs-quick-exec-pm-med\endcsname{6.1}
\expandafter\def\csname num@rs-quick-exec-pm-p99\endcsname{20.5}
\expandafter\def\csname num@rs-first10-exec-pm-p99\endcsname{8.8}
\expandafter\def\csname num@rs-rise-exec-pm-lt02\endcsname{0.5}
\expandafter\def\csname num@rs-rise-exec-pm-lt02-p99\endcsname{11.1}
\expandafter\def\csname num@rs-refrise-exec-pm-lt02\endcsname{1.4}
\expandafter\def\csname num@rs-n-exec-pm-lt02\endcsname{3,519}
\expandafter\def\csname num@rs-top-exec-pm-lt02\endcsname{0.84}
\expandafter\def\csname num@rs-reftop-exec-pm-lt02\endcsname{0.86}
\expandafter\def\csname num@rs-rise-exec-pm-02to03\endcsname{0.4}
\expandafter\def\csname num@rs-rise-exec-pm-02to03-p99\endcsname{10.6}
\expandafter\def\csname num@rs-refrise-exec-pm-02to03\endcsname{12.7}
\expandafter\def\csname num@rs-n-exec-pm-02to03\endcsname{671}
\expandafter\def\csname num@rs-top-exec-pm-02to03\endcsname{0.84}
\expandafter\def\csname num@rs-reftop-exec-pm-02to03\endcsname{0.97}
\expandafter\def\csname num@rs-rise-exec-pm-03to04\endcsname{0.5}
\expandafter\def\csname num@rs-rise-exec-pm-03to04-p99\endcsname{9.4}
\expandafter\def\csname num@rs-refrise-exec-pm-03to04\endcsname{17.6}
\expandafter\def\csname num@rs-n-exec-pm-03to04\endcsname{489}
\expandafter\def\csname num@rs-top-exec-pm-03to04\endcsname{0.84}
\expandafter\def\csname num@rs-reftop-exec-pm-03to04\endcsname{1.03}
\expandafter\def\csname num@rs-rise-exec-pm-ge04\endcsname{1.2}
\expandafter\def\csname num@rs-rise-exec-pm-ge04-p99\endcsname{13.8}
\expandafter\def\csname num@rs-refrise-exec-pm-ge04\endcsname{14.6}
\expandafter\def\csname num@rs-n-exec-pm-ge04\endcsname{616}
\expandafter\def\csname num@rs-top-exec-pm-ge04\endcsname{0.84}
\expandafter\def\csname num@rs-reftop-exec-pm-ge04\endcsname{1.01}
\expandafter\def\csname num@rs-start-gmt\endcsname{0.83}
\expandafter\def\csname num@rs-peak-over095-gmt\endcsname{213}
\expandafter\def\csname num@rs-top-over095-gmt\endcsname{41}
\expandafter\def\csname num@rs-trip-below-gmt\endcsname{2,673 of 2,675}
\expandafter\def\csname num@rs-trip-below-ge03-gmt\endcsname{2,109 of 2,109}
\expandafter\def\csname num@rs-trip-below-lt03-gmt\endcsname{564 of 566}
\expandafter\def\csname num@rs-end-below-pm\endcsname{2,625 of 2,625}
\expandafter\def\csname num@rs-falls-n\endcsname{1,552}
\expandafter\def\csname num@rs-falls-before\endcsname{169}
\expandafter\def\csname num@rs-falls-after\endcsname{1,383}
\expandafter\def\csname num@rs-falls-before-pct\endcsname{11\%}
\expandafter\def\csname num@rs-falls-after-pct\endcsname{89\%}
\expandafter\def\csname num@rs-falls-notrip\endcsname{0}
\expandafter\def\csname num@rs-falls-lag-med\endcsname{0.46}
\expandafter\def\csname num@rs-falls-after-grounded\endcsname{594}
\expandafter\def\csname num@rs-falls-after-over05\endcsname{659}
\expandafter\def\csname num@rs-thr015-gmt-rate\endcsname{49\%}
\expandafter\def\csname num@rs-thr015-gmt-events\endcsname{4,059}
\expandafter\def\csname num@rs-thr015-gmt-lt02\endcsname{85\%}
\expandafter\def\csname num@rs-thr015-gmt-02to03\endcsname{46\%}
\expandafter\def\csname num@rs-thr015-gmt-03to04\endcsname{9\%}
\expandafter\def\csname num@rs-thr015-gmt-ge04\endcsname{7\%}
\expandafter\def\csname num@rs-thr015-gmt-flight\endcsname{0.88}
\expandafter\def\csname num@rs-thr015-gmt-skate-band\endcsname{0.51 $[0.47, 0.55]$}
\expandafter\def\csname num@rs-thr015-gmt-skate-gain\endcsname{$-0.001$ $[-0.003, +0.000]$}
\expandafter\def\csname num@rs-thr015-gmt-footheight-band\endcsname{0.60 $[0.55, 0.64]$}
\expandafter\def\csname num@rs-thr015-gmt-footheight-gain\endcsname{$+0.004$ $[+0.000, +0.006]$}
\expandafter\def\csname num@rs-thr015-gmt-pen-band\endcsname{0.51 $[0.48, 0.53]$}
\expandafter\def\csname num@rs-thr015-gmt-pen-gain\endcsname{$+0.002$ $[-0.000, +0.004]$}
\expandafter\def\csname num@rs-thr015-gmt-floating-band\endcsname{0.44 $[0.42, 0.46]$}
\expandafter\def\csname num@rs-thr015-gmt-floating-gain\endcsname{$-0.000$ $[-0.001, +0.000]$}
\expandafter\def\csname num@rs-thr015-gmt-jerk-band\endcsname{0.54 $[0.50, 0.58]$}
\expandafter\def\csname num@rs-thr015-gmt-jerk-gain\endcsname{$+0.003$ $[+0.000, +0.006]$}
\expandafter\def\csname num@rs-thr015-gmt-xcom-band\endcsname{0.68 $[0.63, 0.72]$}
\expandafter\def\csname num@rs-thr015-gmt-xcom-gain\endcsname{$+0.021$ $[+0.012, +0.031]$}
\expandafter\def\csname num@rs-thr015-gmt-art-band-range\endcsname{0.44 to 0.60}
\expandafter\def\csname num@rs-thr015-gmt-art-gain-max\endcsname{0.004}
\expandafter\def\csname num@rs-thr015-gmt-art-gain-metric\endcsname{foot height}
\expandafter\def\csname num@rs-thr015-gmt-m1000-raw\endcsname{$-6.1$ $[-10.0, -2.4]$}
\expandafter\def\csname num@rs-thr015-gmt-m1000-band\endcsname{$+1.5$ $[-2.0, +4.8]$}
\expandafter\def\csname num@rs-thr015-gmt-pairs-same\endcsname{ten}
\expandafter\def\csname num@rs-thr020-gmt-rate\endcsname{58\%}
\expandafter\def\csname num@rs-thr020-gmt-events\endcsname{3,333}
\expandafter\def\csname num@rs-thr020-gmt-lt02\endcsname{86\%}
\expandafter\def\csname num@rs-thr020-gmt-02to03\endcsname{89\%}
\expandafter\def\csname num@rs-thr020-gmt-03to04\endcsname{40\%}
\expandafter\def\csname num@rs-thr020-gmt-ge04\endcsname{13\%}
\expandafter\def\csname num@rs-thr020-gmt-flight\endcsname{0.85}
\expandafter\def\csname num@rs-thr020-gmt-skate-band\endcsname{0.52 $[0.48, 0.56]$}
\expandafter\def\csname num@rs-thr020-gmt-skate-gain\endcsname{$-0.002$ $[-0.004, -0.001]$}
\expandafter\def\csname num@rs-thr020-gmt-footheight-band\endcsname{0.61 $[0.57, 0.65]$}
\expandafter\def\csname num@rs-thr020-gmt-footheight-gain\endcsname{$+0.009$ $[+0.005, +0.014]$}
\expandafter\def\csname num@rs-thr020-gmt-pen-band\endcsname{0.51 $[0.49, 0.54]$}
\expandafter\def\csname num@rs-thr020-gmt-pen-gain\endcsname{$+0.004$ $[+0.001, +0.007]$}
\expandafter\def\csname num@rs-thr020-gmt-floating-band\endcsname{0.44 $[0.41, 0.45]$}
\expandafter\def\csname num@rs-thr020-gmt-floating-gain\endcsname{$+0.000$ $[+0.000, +0.001]$}
\expandafter\def\csname num@rs-thr020-gmt-jerk-band\endcsname{0.57 $[0.53, 0.61]$}
\expandafter\def\csname num@rs-thr020-gmt-jerk-gain\endcsname{$+0.005$ $[+0.002, +0.008]$}
\expandafter\def\csname num@rs-thr020-gmt-xcom-band\endcsname{0.67 $[0.62, 0.71]$}
\expandafter\def\csname num@rs-thr020-gmt-xcom-gain\endcsname{$+0.039$ $[+0.026, +0.056]$}
\expandafter\def\csname num@rs-thr020-gmt-art-band-range\endcsname{0.44 to 0.61}
\expandafter\def\csname num@rs-thr020-gmt-art-gain-max\endcsname{0.009}
\expandafter\def\csname num@rs-thr020-gmt-art-gain-metric\endcsname{foot height}
\expandafter\def\csname num@rs-thr020-gmt-m1000-raw\endcsname{$-11.7$ $[-15.9, -7.5]$}
\expandafter\def\csname num@rs-thr020-gmt-m1000-band\endcsname{$-0.1$ $[-3.7, +3.3]$}
\expandafter\def\csname num@rs-thr020-gmt-pairs-same\endcsname{ten}
\expandafter\def\csname num@rs-thr025-gmt-rate\endcsname{66\%}
\expandafter\def\csname num@rs-thr025-gmt-events\endcsname{2,675}
\expandafter\def\csname num@rs-thr025-gmt-lt02\endcsname{87\%}
\expandafter\def\csname num@rs-thr025-gmt-02to03\endcsname{93\%}
\expandafter\def\csname num@rs-thr025-gmt-03to04\endcsname{81\%}
\expandafter\def\csname num@rs-thr025-gmt-ge04\endcsname{26\%}
\expandafter\def\csname num@rs-thr025-gmt-flight\endcsname{0.81}
\expandafter\def\csname num@rs-thr025-gmt-skate-band\endcsname{0.54 $[0.50, 0.58]$}
\expandafter\def\csname num@rs-thr025-gmt-skate-gain\endcsname{$-0.001$ $[-0.002, -0.001]$}
\expandafter\def\csname num@rs-thr025-gmt-footheight-band\endcsname{0.66 $[0.62, 0.69]$}
\expandafter\def\csname num@rs-thr025-gmt-footheight-gain\endcsname{$+0.013$ $[+0.008, +0.020]$}
\expandafter\def\csname num@rs-thr025-gmt-pen-band\endcsname{0.51 $[0.49, 0.53]$}
\expandafter\def\csname num@rs-thr025-gmt-pen-gain\endcsname{$+0.005$ $[+0.001, +0.010]$}
\expandafter\def\csname num@rs-thr025-gmt-floating-band\endcsname{0.47 $[0.45, 0.48]$}
\expandafter\def\csname num@rs-thr025-gmt-floating-gain\endcsname{$+0.002$ $[+0.001, +0.004]$}
\expandafter\def\csname num@rs-thr025-gmt-jerk-band\endcsname{0.59 $[0.55, 0.63]$}
\expandafter\def\csname num@rs-thr025-gmt-jerk-gain\endcsname{$+0.004$ $[+0.002, +0.007]$}
\expandafter\def\csname num@rs-thr025-gmt-xcom-band\endcsname{0.67 $[0.63, 0.71]$}
\expandafter\def\csname num@rs-thr025-gmt-xcom-gain\endcsname{$+0.061$ $[+0.042, +0.083]$}
\expandafter\def\csname num@rs-thr025-gmt-art-band-range\endcsname{0.47 to 0.66}
\expandafter\def\csname num@rs-thr025-gmt-art-gain-max\endcsname{0.013}
\expandafter\def\csname num@rs-thr025-gmt-art-gain-metric\endcsname{foot height}
\expandafter\def\csname num@rs-thr025-gmt-m1000-raw\endcsname{$-14.5$ $[-19.1, -10.0]$}
\expandafter\def\csname num@rs-thr025-gmt-m1000-band\endcsname{$+0.1$ $[-3.5, +3.8]$}
\expandafter\def\csname num@rs-thr025-gmt-pairs-same\endcsname{twelve}
\expandafter\def\csname num@rs-thr030-gmt-rate\endcsname{73\%}
\expandafter\def\csname num@rs-thr030-gmt-events\endcsname{2,137}
\expandafter\def\csname num@rs-thr030-gmt-lt02\endcsname{87\%}
\expandafter\def\csname num@rs-thr030-gmt-02to03\endcsname{93\%}
\expandafter\def\csname num@rs-thr030-gmt-03to04\endcsname{91\%}
\expandafter\def\csname num@rs-thr030-gmt-ge04\endcsname{43\%}
\expandafter\def\csname num@rs-thr030-gmt-flight\endcsname{0.77}
\expandafter\def\csname num@rs-thr030-gmt-skate-band\endcsname{0.56 $[0.52, 0.59]$}
\expandafter\def\csname num@rs-thr030-gmt-skate-gain\endcsname{$+0.002$ $[+0.001, +0.004]$}
\expandafter\def\csname num@rs-thr030-gmt-footheight-band\endcsname{0.68 $[0.65, 0.72]$}
\expandafter\def\csname num@rs-thr030-gmt-footheight-gain\endcsname{$+0.021$ $[+0.014, +0.029]$}
\expandafter\def\csname num@rs-thr030-gmt-pen-band\endcsname{0.49 $[0.47, 0.51]$}
\expandafter\def\csname num@rs-thr030-gmt-pen-gain\endcsname{$+0.008$ $[+0.002, +0.014]$}
\expandafter\def\csname num@rs-thr030-gmt-floating-band\endcsname{0.51 $[0.50, 0.53]$}
\expandafter\def\csname num@rs-thr030-gmt-floating-gain\endcsname{$+0.004$ $[+0.002, +0.007]$}
\expandafter\def\csname num@rs-thr030-gmt-jerk-band\endcsname{0.58 $[0.55, 0.62]$}
\expandafter\def\csname num@rs-thr030-gmt-jerk-gain\endcsname{$+0.007$ $[+0.002, +0.011]$}
\expandafter\def\csname num@rs-thr030-gmt-xcom-band\endcsname{0.71 $[0.67, 0.74]$}
\expandafter\def\csname num@rs-thr030-gmt-xcom-gain\endcsname{$+0.091$ $[+0.065, +0.121]$}
\expandafter\def\csname num@rs-thr030-gmt-art-band-range\endcsname{0.49 to 0.68}
\expandafter\def\csname num@rs-thr030-gmt-art-gain-max\endcsname{0.021}
\expandafter\def\csname num@rs-thr030-gmt-art-gain-metric\endcsname{foot height}
\expandafter\def\csname num@rs-thr030-gmt-m1000-raw\endcsname{$-9.4$ $[-14.7, -4.4]$}
\expandafter\def\csname num@rs-thr030-gmt-m1000-band\endcsname{$+3.0$ $[-1.3, +7.3]$}
\expandafter\def\csname num@rs-thr030-gmt-pairs-same\endcsname{twelve}
\expandafter\def\csname num@rs-thr040-gmt-rate\endcsname{79\%}
\expandafter\def\csname num@rs-thr040-gmt-events\endcsname{1,688}
\expandafter\def\csname num@rs-thr040-gmt-lt02\endcsname{88\%}
\expandafter\def\csname num@rs-thr040-gmt-02to03\endcsname{93\%}
\expandafter\def\csname num@rs-thr040-gmt-03to04\endcsname{92\%}
\expandafter\def\csname num@rs-thr040-gmt-ge04\endcsname{59\%}
\expandafter\def\csname num@rs-thr040-gmt-flight\endcsname{0.73}
\expandafter\def\csname num@rs-thr040-gmt-skate-band\endcsname{0.57 $[0.54, 0.61]$}
\expandafter\def\csname num@rs-thr040-gmt-skate-gain\endcsname{$+0.009$ $[+0.006, +0.014]$}
\expandafter\def\csname num@rs-thr040-gmt-footheight-band\endcsname{0.68 $[0.64, 0.71]$}
\expandafter\def\csname num@rs-thr040-gmt-footheight-gain\endcsname{$+0.029$ $[+0.021, +0.040]$}
\expandafter\def\csname num@rs-thr040-gmt-pen-band\endcsname{0.48 $[0.46, 0.50]$}
\expandafter\def\csname num@rs-thr040-gmt-pen-gain\endcsname{$+0.011$ $[+0.004, +0.020]$}
\expandafter\def\csname num@rs-thr040-gmt-floating-band\endcsname{0.56 $[0.54, 0.58]$}
\expandafter\def\csname num@rs-thr040-gmt-floating-gain\endcsname{$+0.006$ $[+0.003, +0.010]$}
\expandafter\def\csname num@rs-thr040-gmt-jerk-band\endcsname{0.57 $[0.53, 0.60]$}
\expandafter\def\csname num@rs-thr040-gmt-jerk-gain\endcsname{$+0.011$ $[+0.003, +0.021]$}
\expandafter\def\csname num@rs-thr040-gmt-xcom-band\endcsname{0.76 $[0.73, 0.78]$}
\expandafter\def\csname num@rs-thr040-gmt-xcom-gain\endcsname{$+0.132$ $[+0.097, +0.172]$}
\expandafter\def\csname num@rs-thr040-gmt-art-band-range\endcsname{0.48 to 0.68}
\expandafter\def\csname num@rs-thr040-gmt-art-gain-max\endcsname{0.029}
\expandafter\def\csname num@rs-thr040-gmt-art-gain-metric\endcsname{foot height}
\expandafter\def\csname num@rs-thr040-gmt-m1000-raw\endcsname{$+0.6$ $[-4.4, +5.6]$}
\expandafter\def\csname num@rs-thr040-gmt-m1000-band\endcsname{$+7.9$ $[+3.3, +12.4]$}
\expandafter\def\csname num@rs-thr040-gmt-pairs-same\endcsname{twelve}
\expandafter\def\csname num@rs-thr015-pm-rate\endcsname{50\%}
\expandafter\def\csname num@rs-thr015-pm-events\endcsname{3,954}
\expandafter\def\csname num@rs-thr015-pm-lt02\endcsname{86\%}
\expandafter\def\csname num@rs-thr015-pm-02to03\endcsname{52\%}
\expandafter\def\csname num@rs-thr015-pm-03to04\endcsname{10\%}
\expandafter\def\csname num@rs-thr015-pm-ge04\endcsname{8\%}
\expandafter\def\csname num@rs-thr015-pm-flight\endcsname{0.88}
\expandafter\def\csname num@rs-thr015-pm-skate-band\endcsname{0.51 $[0.46, 0.55]$}
\expandafter\def\csname num@rs-thr015-pm-skate-gain\endcsname{$-0.002$ $[-0.004, -0.000]$}
\expandafter\def\csname num@rs-thr015-pm-footheight-band\endcsname{0.60 $[0.56, 0.64]$}
\expandafter\def\csname num@rs-thr015-pm-footheight-gain\endcsname{$+0.005$ $[+0.001, +0.008]$}
\expandafter\def\csname num@rs-thr015-pm-pen-band\endcsname{0.51 $[0.49, 0.53]$}
\expandafter\def\csname num@rs-thr015-pm-pen-gain\endcsname{$+0.001$ $[-0.001, +0.003]$}
\expandafter\def\csname num@rs-thr015-pm-floating-band\endcsname{0.43 $[0.41, 0.45]$}
\expandafter\def\csname num@rs-thr015-pm-floating-gain\endcsname{$-0.001$ $[-0.001, +0.000]$}
\expandafter\def\csname num@rs-thr015-pm-jerk-band\endcsname{0.55 $[0.51, 0.59]$}
\expandafter\def\csname num@rs-thr015-pm-jerk-gain\endcsname{$+0.002$ $[-0.000, +0.004]$}
\expandafter\def\csname num@rs-thr015-pm-xcom-band\endcsname{0.66 $[0.60, 0.70]$}
\expandafter\def\csname num@rs-thr015-pm-xcom-gain\endcsname{$+0.018$ $[+0.010, +0.026]$}
\expandafter\def\csname num@rs-thr015-pm-art-band-range\endcsname{0.43 to 0.60}
\expandafter\def\csname num@rs-thr015-pm-art-gain-max\endcsname{0.005}
\expandafter\def\csname num@rs-thr015-pm-art-gain-metric\endcsname{foot height}
\expandafter\def\csname num@rs-thr015-pm-m1000-raw\endcsname{$-7.8$ $[-11.5, -3.9]$}
\expandafter\def\csname num@rs-thr015-pm-m1000-band\endcsname{$-0.3$ $[-3.8, +3.2]$}
\expandafter\def\csname num@rs-thr015-pm-pairs-same\endcsname{ten}
\expandafter\def\csname num@rs-thr020-pm-rate\endcsname{59\%}
\expandafter\def\csname num@rs-thr020-pm-events\endcsname{3,210}
\expandafter\def\csname num@rs-thr020-pm-lt02\endcsname{90\%}
\expandafter\def\csname num@rs-thr020-pm-02to03\endcsname{91\%}
\expandafter\def\csname num@rs-thr020-pm-03to04\endcsname{38\%}
\expandafter\def\csname num@rs-thr020-pm-ge04\endcsname{13\%}
\expandafter\def\csname num@rs-thr020-pm-flight\endcsname{0.87}
\expandafter\def\csname num@rs-thr020-pm-skate-band\endcsname{0.51 $[0.47, 0.55]$}
\expandafter\def\csname num@rs-thr020-pm-skate-gain\endcsname{$-0.003$ $[-0.006, -0.002]$}
\expandafter\def\csname num@rs-thr020-pm-footheight-band\endcsname{0.60 $[0.56, 0.64]$}
\expandafter\def\csname num@rs-thr020-pm-footheight-gain\endcsname{$+0.009$ $[+0.005, +0.013]$}
\expandafter\def\csname num@rs-thr020-pm-pen-band\endcsname{0.52 $[0.49, 0.54]$}
\expandafter\def\csname num@rs-thr020-pm-pen-gain\endcsname{$+0.002$ $[-0.000, +0.005]$}
\expandafter\def\csname num@rs-thr020-pm-floating-band\endcsname{0.41 $[0.39, 0.43]$}
\expandafter\def\csname num@rs-thr020-pm-floating-gain\endcsname{$-0.001$ $[-0.001, -0.000]$}
\expandafter\def\csname num@rs-thr020-pm-jerk-band\endcsname{0.58 $[0.54, 0.62]$}
\expandafter\def\csname num@rs-thr020-pm-jerk-gain\endcsname{$+0.003$ $[+0.001, +0.006]$}
\expandafter\def\csname num@rs-thr020-pm-xcom-band\endcsname{0.64 $[0.59, 0.69]$}
\expandafter\def\csname num@rs-thr020-pm-xcom-gain\endcsname{$+0.026$ $[+0.016, +0.038]$}
\expandafter\def\csname num@rs-thr020-pm-art-band-range\endcsname{0.41 to 0.60}
\expandafter\def\csname num@rs-thr020-pm-art-gain-max\endcsname{0.009}
\expandafter\def\csname num@rs-thr020-pm-art-gain-metric\endcsname{foot height}
\expandafter\def\csname num@rs-thr020-pm-m1000-raw\endcsname{$-14.3$ $[-18.3, -10.6]$}
\expandafter\def\csname num@rs-thr020-pm-m1000-band\endcsname{$-2.9$ $[-5.9, +0.4]$}
\expandafter\def\csname num@rs-thr020-pm-pairs-same\endcsname{eleven}
\expandafter\def\csname num@rs-thr025-pm-rate\endcsname{67\%}
\expandafter\def\csname num@rs-thr025-pm-events\endcsname{2,625}
\expandafter\def\csname num@rs-thr025-pm-lt02\endcsname{91\%}
\expandafter\def\csname num@rs-thr025-pm-02to03\endcsname{94\%}
\expandafter\def\csname num@rs-thr025-pm-03to04\endcsname{73\%}
\expandafter\def\csname num@rs-thr025-pm-ge04\endcsname{23\%}
\expandafter\def\csname num@rs-thr025-pm-flight\endcsname{0.85}
\expandafter\def\csname num@rs-thr025-pm-skate-band\endcsname{0.52 $[0.48, 0.55]$}
\expandafter\def\csname num@rs-thr025-pm-skate-gain\endcsname{$-0.003$ $[-0.005, -0.001]$}
\expandafter\def\csname num@rs-thr025-pm-footheight-band\endcsname{0.64 $[0.60, 0.68]$}
\expandafter\def\csname num@rs-thr025-pm-footheight-gain\endcsname{$+0.012$ $[+0.007, +0.018]$}
\expandafter\def\csname num@rs-thr025-pm-pen-band\endcsname{0.52 $[0.49, 0.53]$}
\expandafter\def\csname num@rs-thr025-pm-pen-gain\endcsname{$+0.003$ $[-0.000, +0.007]$}
\expandafter\def\csname num@rs-thr025-pm-floating-band\endcsname{0.43 $[0.41, 0.45]$}
\expandafter\def\csname num@rs-thr025-pm-floating-gain\endcsname{$+0.000$ $[-0.000, +0.000]$}
\expandafter\def\csname num@rs-thr025-pm-jerk-band\endcsname{0.59 $[0.55, 0.63]$}
\expandafter\def\csname num@rs-thr025-pm-jerk-gain\endcsname{$+0.003$ $[+0.001, +0.005]$}
\expandafter\def\csname num@rs-thr025-pm-xcom-band\endcsname{0.64 $[0.59, 0.68]$}
\expandafter\def\csname num@rs-thr025-pm-xcom-gain\endcsname{$+0.037$ $[+0.023, +0.054]$}
\expandafter\def\csname num@rs-thr025-pm-art-band-range\endcsname{0.43 to 0.64}
\expandafter\def\csname num@rs-thr025-pm-art-gain-max\endcsname{0.012}
\expandafter\def\csname num@rs-thr025-pm-art-gain-metric\endcsname{foot height}
\expandafter\def\csname num@rs-thr025-pm-m1000-raw\endcsname{$-18.0$ $[-22.1, -13.9]$}
\expandafter\def\csname num@rs-thr025-pm-m1000-band\endcsname{$-3.5$ $[-6.9, +0.0]$}
\expandafter\def\csname num@rs-thr025-pm-pairs-same\endcsname{twelve}
\expandafter\def\csname num@rs-fall-gmt-rate\endcsname{80\%}
\expandafter\def\csname num@rs-fall-gmt-events\endcsname{1,552}
\expandafter\def\csname num@rs-fall-gmt-lt02\endcsname{88\%}
\expandafter\def\csname num@rs-fall-gmt-02to03\endcsname{93\%}
\expandafter\def\csname num@rs-fall-gmt-03to04\endcsname{92\%}
\expandafter\def\csname num@rs-fall-gmt-ge04\endcsname{64\%}
\expandafter\def\csname num@rs-fall-gmt-flight\endcsname{0.70}
\expandafter\def\csname num@rs-fall-gmt-skate-band\endcsname{0.58 $[0.54, 0.61]$}
\expandafter\def\csname num@rs-fall-gmt-skate-gain\endcsname{$+0.011$ $[+0.006, +0.018]$}
\expandafter\def\csname num@rs-fall-gmt-footheight-band\endcsname{0.66 $[0.63, 0.70]$}
\expandafter\def\csname num@rs-fall-gmt-footheight-gain\endcsname{$+0.034$ $[+0.025, +0.044]$}
\expandafter\def\csname num@rs-fall-gmt-pen-band\endcsname{0.48 $[0.46, 0.50]$}
\expandafter\def\csname num@rs-fall-gmt-pen-gain\endcsname{$+0.010$ $[+0.003, +0.018]$}
\expandafter\def\csname num@rs-fall-gmt-floating-band\endcsname{0.57 $[0.55, 0.59]$}
\expandafter\def\csname num@rs-fall-gmt-floating-gain\endcsname{$+0.007$ $[+0.003, +0.011]$}
\expandafter\def\csname num@rs-fall-gmt-jerk-band\endcsname{0.56 $[0.52, 0.59]$}
\expandafter\def\csname num@rs-fall-gmt-jerk-gain\endcsname{$+0.012$ $[+0.001, +0.024]$}
\expandafter\def\csname num@rs-fall-gmt-xcom-band\endcsname{0.76 $[0.73, 0.79]$}
\expandafter\def\csname num@rs-fall-gmt-xcom-gain\endcsname{$+0.142$ $[+0.102, +0.183]$}
\expandafter\def\csname num@rs-fall-gmt-art-band-range\endcsname{0.48 to 0.66}
\expandafter\def\csname num@rs-fall-gmt-art-gain-max\endcsname{0.034}
\expandafter\def\csname num@rs-fall-gmt-art-gain-metric\endcsname{foot height}
\expandafter\def\csname num@rs-fall-gmt-m1000-raw\endcsname{$+3.5$ $[-1.3, +8.2]$}
\expandafter\def\csname num@rs-fall-gmt-m1000-band\endcsname{$+9.0$ $[+4.5, +13.4]$}
\expandafter\def\csname num@rs-fall-gmt-pairs-same\endcsname{eleven}
\expandafter\def\csname num@rs-fallpre-gmt-rate\endcsname{98\%}
\expandafter\def\csname num@rs-fallpre-gmt-events\endcsname{169}
\expandafter\def\csname num@rs-fallpre-gmt-lt02\endcsname{96\%}
\expandafter\def\csname num@rs-fallpre-gmt-02to03\endcsname{99\%}
\expandafter\def\csname num@rs-fallpre-gmt-03to04\endcsname{100\%}
\expandafter\def\csname num@rs-fallpre-gmt-ge04\endcsname{99\%}
\expandafter\def\csname num@rs-fallpre-gmt-flight\endcsname{0.32}
\expandafter\def\csname num@rs-fallpre-gmt-skate-band\endcsname{0.37 $[0.28, 0.48]$}
\expandafter\def\csname num@rs-fallpre-gmt-skate-gain\endcsname{$+0.015$ $[+0.005, +0.029]$}
\expandafter\def\csname num@rs-fallpre-gmt-footheight-band\endcsname{0.46 $[0.36, 0.58]$}
\expandafter\def\csname num@rs-fallpre-gmt-footheight-gain\endcsname{$+0.025$ $[+0.004, +0.058]$}
\expandafter\def\csname num@rs-fallpre-gmt-pen-band\endcsname{0.51 $[0.44, 0.57]$}
\expandafter\def\csname num@rs-fallpre-gmt-pen-gain\endcsname{$+0.003$ $[-0.007, +0.011]$}
\expandafter\def\csname num@rs-fallpre-gmt-floating-band\endcsname{0.52 $[0.51, 0.54]$}
\expandafter\def\csname num@rs-fallpre-gmt-floating-gain\endcsname{$+0.006$ $[-0.001, +0.017]$}
\expandafter\def\csname num@rs-fallpre-gmt-jerk-band\endcsname{0.33 $[0.24, 0.41]$}
\expandafter\def\csname num@rs-fallpre-gmt-jerk-gain\endcsname{$-0.010$ $[-0.021, -0.001]$}
\expandafter\def\csname num@rs-fallpre-gmt-xcom-band\endcsname{0.91 $[0.86, 0.94]$}
\expandafter\def\csname num@rs-fallpre-gmt-xcom-gain\endcsname{$+0.145$ $[+0.101, +0.193]$}
\expandafter\def\csname num@rs-fallpre-gmt-art-band-range\endcsname{0.33 to 0.52}
\expandafter\def\csname num@rs-fallpre-gmt-art-gain-max\endcsname{0.025}
\expandafter\def\csname num@rs-fallpre-gmt-art-gain-metric\endcsname{foot height}
\expandafter\def\csname num@rs-fallpre-gmt-m1000-raw\endcsname{$+0.1$ $[-1.0, +1.0]$}
\expandafter\def\csname num@rs-fallpre-gmt-m1000-band\endcsname{$+0.1$ $[-1.3, +1.1]$}
\expandafter\def\csname num@rs-fallpre-gmt-pairs-same\endcsname{twelve}
\expandafter\def\csname num@rs-interp-flips\endcsname{64}
\expandafter\def\csname num@rs-interp-to-failed\endcsname{0}
\expandafter\def\csname num@rs-interp-to-executed\endcsname{64}
\expandafter\def\csname num@rs-interp-rate\endcsname{67.0\%}
\expandafter\def\csname num@rs-interp-lead-flips\endcsname{16}
\expandafter\def\csname num@rs-interp-lead-to-failed\endcsname{8}
\expandafter\def\csname num@rs-interp-lead-to-executed\endcsname{8}
\expandafter\def\csname num@rs-interp-lead-rate\endcsname{66.2\%}
\expandafter\def\csname num@rs-interp-n\endcsname{7,920}
\expandafter\def\csname num@rs-nearest-rate\endcsname{66.2\%}
\expandafter\def\csname num@st-pairshare-lt02-pm\endcsname{46\%}
\expandafter\def\csname num@st-failshare-lt02-pm\endcsname{13\%}
\expandafter\def\csname num@st-fail-lt02-pm\endcsname{334}
\expandafter\def\csname num@st-pairshare-02to03-pm\endcsname{1\%}
\expandafter\def\csname num@st-failshare-02to03-pm\endcsname{2\%}
\expandafter\def\csname num@st-fail-02to03-pm\endcsname{41}
\expandafter\def\csname num@st-pairshare-03to04-pm\endcsname{3\%}
\expandafter\def\csname num@st-failshare-03to04-pm\endcsname{7\%}
\expandafter\def\csname num@st-fail-03to04-pm\endcsname{181}
\expandafter\def\csname num@st-pairshare-ge04-pm\endcsname{50\%}
\expandafter\def\csname num@st-failshare-ge04-pm\endcsname{79\%}
\expandafter\def\csname num@st-fail-ge04-pm\endcsname{2,069}
\expandafter\def\csname num@st-pairshare-mid-pm\endcsname{5\%}
\expandafter\def\csname num@st-failshare-lt04-pm\endcsname{21\%}
\expandafter\def\csname num@st-failshare-lt03-pm\endcsname{14\%}
\expandafter\def\csname num@st-skate-lt02-pm\endcsname{$0.48$ $[0.42, 0.55]$}
\expandafter\def\csname num@st-skate-02to03-pm\endcsname{$0.65$ $[0.57, 0.73]$}
\expandafter\def\csname num@st-skate-03to04-pm\endcsname{$0.52$ $[0.47, 0.57]$}
\expandafter\def\csname num@st-skate-ge04-pm\endcsname{$0.55$ $[0.51, 0.58]$}
\expandafter\def\csname num@st-skate-bandmean-pm\endcsname{$0.55$ $[0.52, 0.58]$}
\expandafter\def\csname num@st-pen-lt02-pm\endcsname{$0.50$ $[0.46, 0.54]$}
\expandafter\def\csname num@st-pen-02to03-pm\endcsname{$0.48$ $[0.41, 0.56]$}
\expandafter\def\csname num@st-pen-03to04-pm\endcsname{$0.52$ $[0.48, 0.57]$}
\expandafter\def\csname num@st-pen-ge04-pm\endcsname{$0.53$ $[0.51, 0.55]$}
\expandafter\def\csname num@st-pen-bandmean-pm\endcsname{$0.51$ $[0.49, 0.53]$}
\expandafter\def\csname num@st-footheight-lt02-pm\endcsname{$0.58$ $[0.51, 0.65]$}
\expandafter\def\csname num@st-footheight-02to03-pm\endcsname{$0.74$ $[0.66, 0.81]$}
\expandafter\def\csname num@st-footheight-03to04-pm\endcsname{$0.67$ $[0.62, 0.72]$}
\expandafter\def\csname num@st-footheight-ge04-pm\endcsname{$0.69$ $[0.65, 0.72]$}
\expandafter\def\csname num@st-footheight-bandmean-pm\endcsname{$0.67$ $[0.64, 0.70]$}
\expandafter\def\csname num@st-floating-lt02-pm\endcsname{$0.50$ $[0.50, 0.50]$}
\expandafter\def\csname num@st-floating-02to03-pm\endcsname{$0.61$ $[0.54, 0.68]$}
\expandafter\def\csname num@st-floating-03to04-pm\endcsname{$0.52$ $[0.49, 0.54]$}
\expandafter\def\csname num@st-floating-ge04-pm\endcsname{$0.35$ $[0.32, 0.39]$}
\expandafter\def\csname num@st-floating-bandmean-pm\endcsname{$0.49$ $[0.48, 0.51]$}
\expandafter\def\csname num@st-jerk-lt02-pm\endcsname{$0.46$ $[0.40, 0.51]$}
\expandafter\def\csname num@st-jerk-02to03-pm\endcsname{$0.59$ $[0.49, 0.68]$}
\expandafter\def\csname num@st-jerk-03to04-pm\endcsname{$0.60$ $[0.55, 0.65]$}
\expandafter\def\csname num@st-jerk-ge04-pm\endcsname{$0.71$ $[0.67, 0.74]$}
\expandafter\def\csname num@st-jerk-bandmean-pm\endcsname{$0.59$ $[0.55, 0.62]$}
\expandafter\def\csname num@st-xcom-lt02-pm\endcsname{$0.85$ $[0.80, 0.88]$}
\expandafter\def\csname num@st-xcom-02to03-pm\endcsname{$0.89$ $[0.82, 0.95]$}
\expandafter\def\csname num@st-xcom-03to04-pm\endcsname{$0.49$ $[0.43, 0.55]$}
\expandafter\def\csname num@st-xcom-ge04-pm\endcsname{$0.45$ $[0.41, 0.49]$}
\expandafter\def\csname num@st-xcom-bandmean-pm\endcsname{$0.67$ $[0.64, 0.70]$}
\expandafter\def\csname num@st-lean-lt02-pm\endcsname{$0.63$ $[0.57, 0.70]$}
\expandafter\def\csname num@st-lean-02to03-pm\endcsname{$0.78$ $[0.71, 0.85]$}
\expandafter\def\csname num@st-lean-03to04-pm\endcsname{$0.65$ $[0.60, 0.70]$}
\expandafter\def\csname num@st-lean-ge04-pm\endcsname{$0.68$ $[0.64, 0.72]$}
\expandafter\def\csname num@st-lean-bandmean-pm\endcsname{$0.69$ $[0.66, 0.72]$}
\expandafter\def\csname num@st-pelvis-lt02-pm\endcsname{$0.62$ $[0.52, 0.71]$}
\expandafter\def\csname num@st-pelvis-02to03-pm\endcsname{$0.56$ $[0.43, 0.69]$}
\expandafter\def\csname num@st-pelvis-03to04-pm\endcsname{$0.67$ $[0.62, 0.72]$}
\expandafter\def\csname num@st-pelvis-ge04-pm\endcsname{$0.74$ $[0.70, 0.77]$}
\expandafter\def\csname num@st-pelvis-bandmean-pm\endcsname{$0.65$ $[0.60, 0.69]$}
\expandafter\def\csname num@st-flight-lt02-pm\endcsname{$0.47$ $[0.45, 0.49]$}
\expandafter\def\csname num@st-flight-02to03-pm\endcsname{$0.58$ $[0.49, 0.65]$}
\expandafter\def\csname num@st-flight-03to04-pm\endcsname{$0.67$ $[0.63, 0.71]$}
\expandafter\def\csname num@st-flight-ge04-pm\endcsname{$0.49$ $[0.44, 0.53]$}
\expandafter\def\csname num@st-flight-bandmean-pm\endcsname{$0.55$ $[0.53, 0.58]$}
\expandafter\def\csname num@st-airborne-lt02-pm\endcsname{$0.47$ $[0.45, 0.49]$}
\expandafter\def\csname num@st-airborne-02to03-pm\endcsname{$0.49$ $[0.39, 0.59]$}
\expandafter\def\csname num@st-airborne-03to04-pm\endcsname{$0.60$ $[0.55, 0.66]$}
\expandafter\def\csname num@st-airborne-ge04-pm\endcsname{$0.51$ $[0.47, 0.55]$}
\expandafter\def\csname num@st-airborne-bandmean-pm\endcsname{$0.52$ $[0.49, 0.55]$}
\expandafter\def\csname num@st-pairshare-lt02-gmt\endcsname{53\%}
\expandafter\def\csname num@st-failshare-lt02-gmt\endcsname{19\%}
\expandafter\def\csname num@st-fail-lt02-gmt\endcsname{514}
\expandafter\def\csname num@st-pairshare-02to03-gmt\endcsname{1\%}
\expandafter\def\csname num@st-failshare-02to03-gmt\endcsname{2\%}
\expandafter\def\csname num@st-fail-02to03-gmt\endcsname{52}
\expandafter\def\csname num@st-pairshare-03to04-gmt\endcsname{2\%}
\expandafter\def\csname num@st-failshare-03to04-gmt\endcsname{5\%}
\expandafter\def\csname num@st-fail-03to04-gmt\endcsname{130}
\expandafter\def\csname num@st-pairshare-ge04-gmt\endcsname{43\%}
\expandafter\def\csname num@st-failshare-ge04-gmt\endcsname{74\%}
\expandafter\def\csname num@st-fail-ge04-gmt\endcsname{1,979}
\expandafter\def\csname num@st-pairshare-mid-gmt\endcsname{3\%}
\expandafter\def\csname num@st-failshare-lt04-gmt\endcsname{26\%}
\expandafter\def\csname num@st-failshare-lt03-gmt\endcsname{21\%}
\expandafter\def\csname num@st-skate-lt02-gmt\endcsname{$0.50$ $[0.45, 0.56]$}
\expandafter\def\csname num@st-skate-02to03-gmt\endcsname{$0.65$ $[0.58, 0.73]$}
\expandafter\def\csname num@st-skate-03to04-gmt\endcsname{$0.59$ $[0.53, 0.65]$}
\expandafter\def\csname num@st-skate-ge04-gmt\endcsname{$0.58$ $[0.55, 0.62]$}
\expandafter\def\csname num@st-skate-bandmean-gmt\endcsname{$0.58$ $[0.55, 0.61]$}
\expandafter\def\csname num@st-pen-lt02-gmt\endcsname{$0.49$ $[0.45, 0.52]$}
\expandafter\def\csname num@st-pen-02to03-gmt\endcsname{$0.45$ $[0.40, 0.52]$}
\expandafter\def\csname num@st-pen-03to04-gmt\endcsname{$0.54$ $[0.50, 0.59]$}
\expandafter\def\csname num@st-pen-ge04-gmt\endcsname{$0.53$ $[0.51, 0.54]$}
\expandafter\def\csname num@st-pen-bandmean-gmt\endcsname{$0.50$ $[0.48, 0.52]$}
\expandafter\def\csname num@st-footheight-lt02-gmt\endcsname{$0.59$ $[0.53, 0.65]$}
\expandafter\def\csname num@st-footheight-02to03-gmt\endcsname{$0.72$ $[0.64, 0.80]$}
\expandafter\def\csname num@st-footheight-03to04-gmt\endcsname{$0.72$ $[0.66, 0.77]$}
\expandafter\def\csname num@st-footheight-ge04-gmt\endcsname{$0.73$ $[0.69, 0.76]$}
\expandafter\def\csname num@st-footheight-bandmean-gmt\endcsname{$0.69$ $[0.66, 0.72]$}
\expandafter\def\csname num@st-floating-lt02-gmt\endcsname{$0.50$ $[0.50, 0.50]$}
\expandafter\def\csname num@st-floating-02to03-gmt\endcsname{$0.60$ $[0.54, 0.66]$}
\expandafter\def\csname num@st-floating-03to04-gmt\endcsname{$0.54$ $[0.51, 0.57]$}
\expandafter\def\csname num@st-floating-ge04-gmt\endcsname{$0.42$ $[0.38, 0.45]$}
\expandafter\def\csname num@st-floating-bandmean-gmt\endcsname{$0.51$ $[0.50, 0.53]$}
\expandafter\def\csname num@st-jerk-lt02-gmt\endcsname{$0.48$ $[0.44, 0.53]$}
\expandafter\def\csname num@st-jerk-02to03-gmt\endcsname{$0.56$ $[0.47, 0.65]$}
\expandafter\def\csname num@st-jerk-03to04-gmt\endcsname{$0.65$ $[0.59, 0.71]$}
\expandafter\def\csname num@st-jerk-ge04-gmt\endcsname{$0.72$ $[0.69, 0.75]$}
\expandafter\def\csname num@st-jerk-bandmean-gmt\endcsname{$0.60$ $[0.57, 0.63]$}
\expandafter\def\csname num@st-xcom-lt02-gmt\endcsname{$0.80$ $[0.76, 0.84]$}
\expandafter\def\csname num@st-xcom-02to03-gmt\endcsname{$0.91$ $[0.85, 0.95]$}
\expandafter\def\csname num@st-xcom-03to04-gmt\endcsname{$0.58$ $[0.51, 0.65]$}
\expandafter\def\csname num@st-xcom-ge04-gmt\endcsname{$0.51$ $[0.48, 0.55]$}
\expandafter\def\csname num@st-xcom-bandmean-gmt\endcsname{$0.70$ $[0.67, 0.73]$}
\expandafter\def\csname num@st-lean-lt02-gmt\endcsname{$0.66$ $[0.60, 0.71]$}
\expandafter\def\csname num@st-lean-02to03-gmt\endcsname{$0.81$ $[0.74, 0.86]$}
\expandafter\def\csname num@st-lean-03to04-gmt\endcsname{$0.65$ $[0.59, 0.71]$}
\expandafter\def\csname num@st-lean-ge04-gmt\endcsname{$0.67$ $[0.63, 0.71]$}
\expandafter\def\csname num@st-lean-bandmean-gmt\endcsname{$0.70$ $[0.66, 0.73]$}
\expandafter\def\csname num@st-pelvis-lt02-gmt\endcsname{$0.64$ $[0.56, 0.72]$}
\expandafter\def\csname num@st-pelvis-02to03-gmt\endcsname{$0.55$ $[0.43, 0.67]$}
\expandafter\def\csname num@st-pelvis-03to04-gmt\endcsname{$0.65$ $[0.59, 0.71]$}
\expandafter\def\csname num@st-pelvis-ge04-gmt\endcsname{$0.72$ $[0.68, 0.75]$}
\expandafter\def\csname num@st-pelvis-bandmean-gmt\endcsname{$0.64$ $[0.60, 0.69]$}
\expandafter\def\csname num@st-flight-lt02-gmt\endcsname{$0.48$ $[0.46, 0.50]$}
\expandafter\def\csname num@st-flight-02to03-gmt\endcsname{$0.55$ $[0.48, 0.62]$}
\expandafter\def\csname num@st-flight-03to04-gmt\endcsname{$0.62$ $[0.57, 0.66]$}
\expandafter\def\csname num@st-flight-ge04-gmt\endcsname{$0.55$ $[0.50, 0.59]$}
\expandafter\def\csname num@st-flight-bandmean-gmt\endcsname{$0.55$ $[0.52, 0.57]$}
\expandafter\def\csname num@st-airborne-lt02-gmt\endcsname{$0.48$ $[0.46, 0.50]$}
\expandafter\def\csname num@st-airborne-02to03-gmt\endcsname{$0.43$ $[0.34, 0.52]$}
\expandafter\def\csname num@st-airborne-03to04-gmt\endcsname{$0.64$ $[0.57, 0.69]$}
\expandafter\def\csname num@st-airborne-ge04-gmt\endcsname{$0.57$ $[0.53, 0.62]$}
\expandafter\def\csname num@st-airborne-bandmean-gmt\endcsname{$0.53$ $[0.50, 0.56]$}
\expandafter\def\csname num@st-pairshare-lt02-fall\endcsname{48\%}
\expandafter\def\csname num@st-failshare-lt02-fall\endcsname{30\%}
\expandafter\def\csname num@st-fail-lt02-fall\endcsname{472}
\expandafter\def\csname num@st-pairshare-02to03-fall\endcsname{1\%}
\expandafter\def\csname num@st-failshare-02to03-fall\endcsname{3\%}
\expandafter\def\csname num@st-fail-02to03-fall\endcsname{52}
\expandafter\def\csname num@st-pairshare-03to04-fall\endcsname{1\%}
\expandafter\def\csname num@st-failshare-03to04-fall\endcsname{4\%}
\expandafter\def\csname num@st-fail-03to04-fall\endcsname{55}
\expandafter\def\csname num@st-pairshare-ge04-fall\endcsname{50\%}
\expandafter\def\csname num@st-failshare-ge04-fall\endcsname{63\%}
\expandafter\def\csname num@st-fail-ge04-fall\endcsname{973}
\expandafter\def\csname num@st-pairshare-mid-fall\endcsname{2\%}
\expandafter\def\csname num@st-failshare-lt04-fall\endcsname{37\%}
\expandafter\def\csname num@st-failshare-lt03-fall\endcsname{34\%}
\expandafter\def\csname num@st-skate-lt02-fall\endcsname{$0.50$ $[0.45, 0.56]$}
\expandafter\def\csname num@st-skate-02to03-fall\endcsname{$0.65$ $[0.58, 0.73]$}
\expandafter\def\csname num@st-skate-03to04-fall\endcsname{$0.75$ $[0.67, 0.81]$}
\expandafter\def\csname num@st-skate-ge04-fall\endcsname{$0.64$ $[0.60, 0.68]$}
\expandafter\def\csname num@st-skate-bandmean-fall\endcsname{$0.64$ $[0.60, 0.67]$}
\expandafter\def\csname num@st-pen-lt02-fall\endcsname{$0.49$ $[0.45, 0.52]$}
\expandafter\def\csname num@st-pen-02to03-fall\endcsname{$0.45$ $[0.40, 0.52]$}
\expandafter\def\csname num@st-pen-03to04-fall\endcsname{$0.49$ $[0.42, 0.57]$}
\expandafter\def\csname num@st-pen-ge04-fall\endcsname{$0.47$ $[0.45, 0.48]$}
\expandafter\def\csname num@st-pen-bandmean-fall\endcsname{$0.47$ $[0.45, 0.50]$}
\expandafter\def\csname num@st-footheight-lt02-fall\endcsname{$0.58$ $[0.53, 0.64]$}
\expandafter\def\csname num@st-footheight-02to03-fall\endcsname{$0.72$ $[0.64, 0.80]$}
\expandafter\def\csname num@st-footheight-03to04-fall\endcsname{$0.72$ $[0.64, 0.80]$}
\expandafter\def\csname num@st-footheight-ge04-fall\endcsname{$0.74$ $[0.71, 0.77]$}
\expandafter\def\csname num@st-footheight-bandmean-fall\endcsname{$0.69$ $[0.66, 0.72]$}
\expandafter\def\csname num@st-floating-lt02-fall\endcsname{$0.50$ $[0.50, 0.50]$}
\expandafter\def\csname num@st-floating-02to03-fall\endcsname{$0.60$ $[0.54, 0.66]$}
\expandafter\def\csname num@st-floating-03to04-fall\endcsname{$0.61$ $[0.54, 0.68]$}
\expandafter\def\csname num@st-floating-ge04-fall\endcsname{$0.63$ $[0.60, 0.67]$}
\expandafter\def\csname num@st-floating-bandmean-fall\endcsname{$0.59$ $[0.56, 0.61]$}
\expandafter\def\csname num@st-jerk-lt02-fall\endcsname{$0.50$ $[0.45, 0.55]$}
\expandafter\def\csname num@st-jerk-02to03-fall\endcsname{$0.56$ $[0.47, 0.65]$}
\expandafter\def\csname num@st-jerk-03to04-fall\endcsname{$0.66$ $[0.57, 0.75]$}
\expandafter\def\csname num@st-jerk-ge04-fall\endcsname{$0.61$ $[0.57, 0.66]$}
\expandafter\def\csname num@st-jerk-bandmean-fall\endcsname{$0.58$ $[0.54, 0.62]$}
\expandafter\def\csname num@st-xcom-lt02-fall\endcsname{$0.80$ $[0.75, 0.84]$}
\expandafter\def\csname num@st-xcom-02to03-fall\endcsname{$0.91$ $[0.85, 0.95]$}
\expandafter\def\csname num@st-xcom-03to04-fall\endcsname{$0.87$ $[0.81, 0.92]$}
\expandafter\def\csname num@st-xcom-ge04-fall\endcsname{$0.72$ $[0.69, 0.75]$}
\expandafter\def\csname num@st-xcom-bandmean-fall\endcsname{$0.82$ $[0.80, 0.85]$}
\expandafter\def\csname num@st-lean-lt02-fall\endcsname{$0.63$ $[0.58, 0.69]$}
\expandafter\def\csname num@st-lean-02to03-fall\endcsname{$0.81$ $[0.74, 0.86]$}
\expandafter\def\csname num@st-lean-03to04-fall\endcsname{$0.67$ $[0.56, 0.76]$}
\expandafter\def\csname num@st-lean-ge04-fall\endcsname{$0.58$ $[0.54, 0.62]$}
\expandafter\def\csname num@st-lean-bandmean-fall\endcsname{$0.67$ $[0.63, 0.71]$}
\expandafter\def\csname num@st-pelvis-lt02-fall\endcsname{$0.61$ $[0.52, 0.69]$}
\expandafter\def\csname num@st-pelvis-02to03-fall\endcsname{$0.55$ $[0.43, 0.67]$}
\expandafter\def\csname num@st-pelvis-03to04-fall\endcsname{$0.52$ $[0.40, 0.64]$}
\expandafter\def\csname num@st-pelvis-ge04-fall\endcsname{$0.52$ $[0.48, 0.57]$}
\expandafter\def\csname num@st-pelvis-bandmean-fall\endcsname{$0.55$ $[0.49, 0.61]$}
\expandafter\def\csname num@st-flight-lt02-fall\endcsname{$0.48$ $[0.46, 0.51]$}
\expandafter\def\csname num@st-flight-02to03-fall\endcsname{$0.55$ $[0.48, 0.62]$}
\expandafter\def\csname num@st-flight-03to04-fall\endcsname{$0.49$ $[0.42, 0.56]$}
\expandafter\def\csname num@st-flight-ge04-fall\endcsname{$0.72$ $[0.69, 0.75]$}
\expandafter\def\csname num@st-flight-bandmean-fall\endcsname{$0.56$ $[0.53, 0.59]$}
\expandafter\def\csname num@st-airborne-lt02-fall\endcsname{$0.48$ $[0.46, 0.51]$}
\expandafter\def\csname num@st-airborne-02to03-fall\endcsname{$0.43$ $[0.34, 0.52]$}
\expandafter\def\csname num@st-airborne-03to04-fall\endcsname{$0.56$ $[0.47, 0.66]$}
\expandafter\def\csname num@st-airborne-ge04-fall\endcsname{$0.67$ $[0.64, 0.70]$}
\expandafter\def\csname num@st-airborne-bandmean-fall\endcsname{$0.53$ $[0.50, 0.57]$}
\expandafter\def\csname num@st-skate-lt02-range\endcsname{0.48 to 0.50}
\expandafter\def\csname num@st-skate-02to03-range\endcsname{0.65}
\expandafter\def\csname num@st-skate-03to04-range\endcsname{0.52 to 0.59}
\expandafter\def\csname num@st-skate-ge04-range\endcsname{0.55 to 0.58}
\expandafter\def\csname num@st-skate-bandmean-range\endcsname{0.55 to 0.58}
\expandafter\def\csname num@st-pen-lt02-range\endcsname{0.49 to 0.50}
\expandafter\def\csname num@st-pen-02to03-range\endcsname{0.45 to 0.48}
\expandafter\def\csname num@st-pen-03to04-range\endcsname{0.52 to 0.54}
\expandafter\def\csname num@st-pen-ge04-range\endcsname{0.53}
\expandafter\def\csname num@st-pen-bandmean-range\endcsname{0.50 to 0.51}
\expandafter\def\csname num@st-footheight-lt02-range\endcsname{0.58 to 0.59}
\expandafter\def\csname num@st-footheight-02to03-range\endcsname{0.72 to 0.74}
\expandafter\def\csname num@st-footheight-03to04-range\endcsname{0.67 to 0.72}
\expandafter\def\csname num@st-footheight-ge04-range\endcsname{0.69 to 0.73}
\expandafter\def\csname num@st-footheight-bandmean-range\endcsname{0.67 to 0.69}
\expandafter\def\csname num@st-floating-lt02-range\endcsname{0.50}
\expandafter\def\csname num@st-floating-02to03-range\endcsname{0.60 to 0.61}
\expandafter\def\csname num@st-floating-03to04-range\endcsname{0.52 to 0.54}
\expandafter\def\csname num@st-floating-ge04-range\endcsname{0.35 to 0.42}
\expandafter\def\csname num@st-floating-bandmean-range\endcsname{0.49 to 0.51}
\expandafter\def\csname num@st-jerk-lt02-range\endcsname{0.46 to 0.48}
\expandafter\def\csname num@st-jerk-02to03-range\endcsname{0.56 to 0.59}
\expandafter\def\csname num@st-jerk-03to04-range\endcsname{0.60 to 0.65}
\expandafter\def\csname num@st-jerk-ge04-range\endcsname{0.71 to 0.72}
\expandafter\def\csname num@st-jerk-bandmean-range\endcsname{0.59 to 0.60}
\expandafter\def\csname num@st-xcom-lt02-range\endcsname{0.80 to 0.85}
\expandafter\def\csname num@st-xcom-02to03-range\endcsname{0.89 to 0.91}
\expandafter\def\csname num@st-xcom-03to04-range\endcsname{0.49 to 0.58}
\expandafter\def\csname num@st-xcom-ge04-range\endcsname{0.45 to 0.51}
\expandafter\def\csname num@st-xcom-bandmean-range\endcsname{0.67 to 0.70}
\expandafter\def\csname num@st-lean-lt02-range\endcsname{0.63 to 0.66}
\expandafter\def\csname num@st-lean-02to03-range\endcsname{0.78 to 0.81}
\expandafter\def\csname num@st-lean-03to04-range\endcsname{0.65}
\expandafter\def\csname num@st-lean-ge04-range\endcsname{0.67 to 0.68}
\expandafter\def\csname num@st-lean-bandmean-range\endcsname{0.69 to 0.70}
\expandafter\def\csname num@st-pelvis-lt02-range\endcsname{0.62 to 0.64}
\expandafter\def\csname num@st-pelvis-02to03-range\endcsname{0.55 to 0.56}
\expandafter\def\csname num@st-pelvis-03to04-range\endcsname{0.65 to 0.67}
\expandafter\def\csname num@st-pelvis-ge04-range\endcsname{0.72 to 0.74}
\expandafter\def\csname num@st-pelvis-bandmean-range\endcsname{0.64 to 0.65}
\expandafter\def\csname num@st-flight-lt02-range\endcsname{0.47 to 0.48}
\expandafter\def\csname num@st-flight-02to03-range\endcsname{0.55 to 0.58}
\expandafter\def\csname num@st-flight-03to04-range\endcsname{0.62 to 0.67}
\expandafter\def\csname num@st-flight-ge04-range\endcsname{0.49 to 0.55}
\expandafter\def\csname num@st-flight-bandmean-range\endcsname{0.55}
\expandafter\def\csname num@st-airborne-lt02-range\endcsname{0.47 to 0.48}
\expandafter\def\csname num@st-airborne-02to03-range\endcsname{0.43 to 0.49}
\expandafter\def\csname num@st-airborne-03to04-range\endcsname{0.60 to 0.64}
\expandafter\def\csname num@st-airborne-ge04-range\endcsname{0.51 to 0.57}
\expandafter\def\csname num@st-airborne-bandmean-range\endcsname{0.52 to 0.53}
\expandafter\def\csname num@st-int-auc-logit-pm\endcsname{0.893}
\expandafter\def\csname num@st-how-gain-logit-pm\endcsname{$+0.061$ $[+0.044, +0.083]$}
\expandafter\def\csname num@st-xcom-gain-logit-pm\endcsname{$+0.037$ $[+0.023, +0.054]$}
\expandafter\def\csname num@st-how-xcom-gain-logit-pm\endcsname{$+0.025$ $[+0.017, +0.033]$}
\expandafter\def\csname num@st-int-auc-boost-pm\endcsname{0.948}
\expandafter\def\csname num@st-how-gain-boost-pm\endcsname{$+0.032$ $[+0.025, +0.039]$}
\expandafter\def\csname num@st-xcom-gain-boost-pm\endcsname{$+0.021$ $[+0.014, +0.027]$}
\expandafter\def\csname num@st-how-xcom-gain-boost-pm\endcsname{$+0.011$ $[+0.008, +0.015]$}
\expandafter\def\csname num@st-int-auc-logit-gmt\endcsname{0.854}
\expandafter\def\csname num@st-how-gain-logit-gmt\endcsname{$+0.088$ $[+0.066, +0.115]$}
\expandafter\def\csname num@st-xcom-gain-logit-gmt\endcsname{$+0.061$ $[+0.042, +0.083]$}
\expandafter\def\csname num@st-how-xcom-gain-logit-gmt\endcsname{$+0.028$ $[+0.021, +0.035]$}
\expandafter\def\csname num@st-int-auc-boost-gmt\endcsname{0.925}
\expandafter\def\csname num@st-how-gain-boost-gmt\endcsname{$+0.047$ $[+0.038, +0.057]$}
\expandafter\def\csname num@st-xcom-gain-boost-gmt\endcsname{$+0.031$ $[+0.023, +0.039]$}
\expandafter\def\csname num@st-how-xcom-gain-boost-gmt\endcsname{$+0.017$ $[+0.011, +0.021]$}
\expandafter\def\csname num@st-int-auc-logit-fall\endcsname{0.700}
\expandafter\def\csname num@st-how-gain-logit-fall\endcsname{$+0.204$ $[+0.167, +0.245]$}
\expandafter\def\csname num@st-xcom-gain-logit-fall\endcsname{$+0.142$ $[+0.102, +0.183]$}
\expandafter\def\csname num@st-how-xcom-gain-logit-fall\endcsname{$+0.062$ $[+0.051, +0.076]$}
\expandafter\def\csname num@st-int-auc-boost-fall\endcsname{0.832}
\expandafter\def\csname num@st-how-gain-boost-fall\endcsname{$+0.103$ $[+0.086, +0.118]$}
\expandafter\def\csname num@st-xcom-gain-boost-fall\endcsname{$+0.067$ $[+0.051, +0.082]$}
\expandafter\def\csname num@st-how-xcom-gain-boost-fall\endcsname{$+0.036$ $[+0.027, +0.045]$}
\expandafter\def\csname num@st-how-gain-logit-both\endcsname{0.061 and 0.088}
\expandafter\def\csname num@st-xcom-gain-logit-both\endcsname{0.037 and 0.061}
\expandafter\def\csname num@st-how-xcom-gain-logit-both\endcsname{0.025 and 0.028}
\expandafter\def\csname num@st-art-gain-max-logit\endcsname{0.013}
\expandafter\def\csname num@st-how-gain-logit-range\endcsname{$+0.061$ to $+0.088$}
\expandafter\def\csname num@st-xcom-gain-logit-range\endcsname{$+0.037$ to $+0.061$}
\expandafter\def\csname num@st-how-xcom-gain-logit-range\endcsname{$+0.025$ to $+0.028$}
\expandafter\def\csname num@st-how-gain-boost-both\endcsname{0.032 and 0.047}
\expandafter\def\csname num@st-xcom-gain-boost-both\endcsname{0.021 and 0.031}
\expandafter\def\csname num@st-how-xcom-gain-boost-both\endcsname{0.011 and 0.017}
\expandafter\def\csname num@st-art-gain-max-boost\endcsname{0.009}
\expandafter\def\csname num@st-how-gain-boost-range\endcsname{$+0.032$ to $+0.047$}
\expandafter\def\csname num@st-xcom-gain-boost-range\endcsname{$+0.021$ to $+0.031$}
\expandafter\def\csname num@st-how-xcom-gain-boost-range\endcsname{$+0.011$ to $+0.017$}
\expandafter\def\csname num@st-skate-band-pm\endcsname{$0.52$ $[0.48, 0.55]$}
\expandafter\def\csname num@st-skate-speed-pm\endcsname{$0.60$ $[0.57, 0.63]$}
\expandafter\def\csname num@st-skate-risk-pm\endcsname{$0.53$ $[0.49, 0.56]$}
\expandafter\def\csname num@st-skate-riskb-pm\endcsname{$0.56$ $[0.52, 0.59]$}
\expandafter\def\csname num@st-pen-band-pm\endcsname{$0.52$ $[0.49, 0.53]$}
\expandafter\def\csname num@st-pen-speed-pm\endcsname{$0.51$ $[0.49, 0.53]$}
\expandafter\def\csname num@st-pen-risk-pm\endcsname{$0.48$ $[0.46, 0.50]$}
\expandafter\def\csname num@st-pen-riskb-pm\endcsname{$0.51$ $[0.48, 0.53]$}
\expandafter\def\csname num@st-footheight-band-pm\endcsname{$0.64$ $[0.60, 0.68]$}
\expandafter\def\csname num@st-footheight-speed-pm\endcsname{$0.68$ $[0.64, 0.71]$}
\expandafter\def\csname num@st-footheight-risk-pm\endcsname{$0.63$ $[0.59, 0.67]$}
\expandafter\def\csname num@st-footheight-riskb-pm\endcsname{$0.58$ $[0.53, 0.62]$}
\expandafter\def\csname num@st-floating-band-pm\endcsname{$0.43$ $[0.41, 0.45]$}
\expandafter\def\csname num@st-floating-speed-pm\endcsname{$0.43$ $[0.41, 0.45]$}
\expandafter\def\csname num@st-floating-risk-pm\endcsname{$0.53$ $[0.51, 0.55]$}
\expandafter\def\csname num@st-floating-riskb-pm\endcsname{$0.51$ $[0.48, 0.53]$}
\expandafter\def\csname num@st-jerk-band-pm\endcsname{$0.59$ $[0.55, 0.63]$}
\expandafter\def\csname num@st-jerk-speed-pm\endcsname{$0.64$ $[0.60, 0.67]$}
\expandafter\def\csname num@st-jerk-risk-pm\endcsname{$0.53$ $[0.49, 0.57]$}
\expandafter\def\csname num@st-jerk-riskb-pm\endcsname{$0.53$ $[0.49, 0.57]$}
\expandafter\def\csname num@st-xcom-band-pm\endcsname{$0.64$ $[0.59, 0.68]$}
\expandafter\def\csname num@st-xcom-speed-pm\endcsname{$0.68$ $[0.63, 0.72]$}
\expandafter\def\csname num@st-xcom-risk-pm\endcsname{$0.68$ $[0.63, 0.72]$}
\expandafter\def\csname num@st-xcom-riskb-pm\endcsname{$0.73$ $[0.69, 0.76]$}
\expandafter\def\csname num@st-lean-band-pm\endcsname{$0.66$ $[0.62, 0.70]$}
\expandafter\def\csname num@st-lean-speed-pm\endcsname{$0.67$ $[0.63, 0.71]$}
\expandafter\def\csname num@st-lean-risk-pm\endcsname{$0.61$ $[0.57, 0.65]$}
\expandafter\def\csname num@st-lean-riskb-pm\endcsname{$0.59$ $[0.54, 0.63]$}
\expandafter\def\csname num@st-pelvis-band-pm\endcsname{$0.68$ $[0.63, 0.73]$}
\expandafter\def\csname num@st-pelvis-speed-pm\endcsname{$0.68$ $[0.63, 0.72]$}
\expandafter\def\csname num@st-pelvis-risk-pm\endcsname{$0.50$ $[0.45, 0.56]$}
\expandafter\def\csname num@st-pelvis-riskb-pm\endcsname{$0.56$ $[0.51, 0.61]$}
\expandafter\def\csname num@st-flight-band-pm\endcsname{$0.49$ $[0.46, 0.51]$}
\expandafter\def\csname num@st-flight-speed-pm\endcsname{$0.50$ $[0.48, 0.53]$}
\expandafter\def\csname num@st-flight-risk-pm\endcsname{$0.60$ $[0.57, 0.64]$}
\expandafter\def\csname num@st-flight-riskb-pm\endcsname{$0.50$ $[0.46, 0.53]$}
\expandafter\def\csname num@st-airborne-band-pm\endcsname{$0.49$ $[0.47, 0.52]$}
\expandafter\def\csname num@st-airborne-speed-pm\endcsname{$0.51$ $[0.48, 0.53]$}
\expandafter\def\csname num@st-airborne-risk-pm\endcsname{$0.52$ $[0.49, 0.56]$}
\expandafter\def\csname num@st-airborne-riskb-pm\endcsname{$0.49$ $[0.46, 0.53]$}
\expandafter\def\csname num@st-skate-band-gmt\endcsname{$0.54$ $[0.50, 0.58]$}
\expandafter\def\csname num@st-skate-speed-gmt\endcsname{$0.63$ $[0.60, 0.66]$}
\expandafter\def\csname num@st-skate-risk-gmt\endcsname{$0.56$ $[0.53, 0.59]$}
\expandafter\def\csname num@st-skate-riskb-gmt\endcsname{$0.56$ $[0.53, 0.60]$}
\expandafter\def\csname num@st-pen-band-gmt\endcsname{$0.51$ $[0.49, 0.53]$}
\expandafter\def\csname num@st-pen-speed-gmt\endcsname{$0.50$ $[0.48, 0.52]$}
\expandafter\def\csname num@st-pen-risk-gmt\endcsname{$0.49$ $[0.46, 0.51]$}
\expandafter\def\csname num@st-pen-riskb-gmt\endcsname{$0.50$ $[0.48, 0.53]$}
\expandafter\def\csname num@st-footheight-band-gmt\endcsname{$0.66$ $[0.62, 0.69]$}
\expandafter\def\csname num@st-footheight-speed-gmt\endcsname{$0.69$ $[0.66, 0.73]$}
\expandafter\def\csname num@st-footheight-risk-gmt\endcsname{$0.64$ $[0.60, 0.67]$}
\expandafter\def\csname num@st-footheight-riskb-gmt\endcsname{$0.58$ $[0.55, 0.62]$}
\expandafter\def\csname num@st-floating-band-gmt\endcsname{$0.47$ $[0.45, 0.48]$}
\expandafter\def\csname num@st-floating-speed-gmt\endcsname{$0.47$ $[0.45, 0.48]$}
\expandafter\def\csname num@st-floating-risk-gmt\endcsname{$0.55$ $[0.52, 0.56]$}
\expandafter\def\csname num@st-floating-riskb-gmt\endcsname{$0.52$ $[0.50, 0.54]$}
\expandafter\def\csname num@st-jerk-band-gmt\endcsname{$0.59$ $[0.55, 0.63]$}
\expandafter\def\csname num@st-jerk-speed-gmt\endcsname{$0.64$ $[0.60, 0.67]$}
\expandafter\def\csname num@st-jerk-risk-gmt\endcsname{$0.55$ $[0.51, 0.59]$}
\expandafter\def\csname num@st-jerk-riskb-gmt\endcsname{$0.54$ $[0.51, 0.58]$}
\expandafter\def\csname num@st-xcom-band-gmt\endcsname{$0.67$ $[0.63, 0.71]$}
\expandafter\def\csname num@st-xcom-speed-gmt\endcsname{$0.72$ $[0.68, 0.76]$}
\expandafter\def\csname num@st-xcom-risk-gmt\endcsname{$0.72$ $[0.68, 0.76]$}
\expandafter\def\csname num@st-xcom-riskb-gmt\endcsname{$0.73$ $[0.70, 0.76]$}
\expandafter\def\csname num@st-lean-band-gmt\endcsname{$0.66$ $[0.63, 0.70]$}
\expandafter\def\csname num@st-lean-speed-gmt\endcsname{$0.68$ $[0.64, 0.71]$}
\expandafter\def\csname num@st-lean-risk-gmt\endcsname{$0.63$ $[0.60, 0.66]$}
\expandafter\def\csname num@st-lean-riskb-gmt\endcsname{$0.59$ $[0.55, 0.63]$}
\expandafter\def\csname num@st-pelvis-band-gmt\endcsname{$0.67$ $[0.63, 0.72]$}
\expandafter\def\csname num@st-pelvis-speed-gmt\endcsname{$0.68$ $[0.63, 0.72]$}
\expandafter\def\csname num@st-pelvis-risk-gmt\endcsname{$0.53$ $[0.48, 0.58]$}
\expandafter\def\csname num@st-pelvis-riskb-gmt\endcsname{$0.56$ $[0.51, 0.61]$}
\expandafter\def\csname num@st-flight-band-gmt\endcsname{$0.51$ $[0.49, 0.54]$}
\expandafter\def\csname num@st-flight-speed-gmt\endcsname{$0.52$ $[0.50, 0.54]$}
\expandafter\def\csname num@st-flight-risk-gmt\endcsname{$0.57$ $[0.54, 0.60]$}
\expandafter\def\csname num@st-flight-riskb-gmt\endcsname{$0.50$ $[0.47, 0.54]$}
\expandafter\def\csname num@st-airborne-band-gmt\endcsname{$0.52$ $[0.50, 0.55]$}
\expandafter\def\csname num@st-airborne-speed-gmt\endcsname{$0.53$ $[0.51, 0.56]$}
\expandafter\def\csname num@st-airborne-risk-gmt\endcsname{$0.54$ $[0.51, 0.56]$}
\expandafter\def\csname num@st-airborne-riskb-gmt\endcsname{$0.51$ $[0.47, 0.54]$}
\expandafter\def\csname num@st-skate-band-fall\endcsname{$0.58$ $[0.54, 0.61]$}
\expandafter\def\csname num@st-skate-speed-fall\endcsname{$0.62$ $[0.59, 0.65]$}
\expandafter\def\csname num@st-skate-risk-fall\endcsname{$0.61$ $[0.58, 0.64]$}
\expandafter\def\csname num@st-skate-riskb-fall\endcsname{$0.56$ $[0.52, 0.59]$}
\expandafter\def\csname num@st-pen-band-fall\endcsname{$0.48$ $[0.46, 0.50]$}
\expandafter\def\csname num@st-pen-speed-fall\endcsname{$0.48$ $[0.46, 0.49]$}
\expandafter\def\csname num@st-pen-risk-fall\endcsname{$0.48$ $[0.46, 0.49]$}
\expandafter\def\csname num@st-pen-riskb-fall\endcsname{$0.49$ $[0.47, 0.51]$}
\expandafter\def\csname num@st-footheight-band-fall\endcsname{$0.66$ $[0.63, 0.70]$}
\expandafter\def\csname num@st-footheight-speed-fall\endcsname{$0.68$ $[0.64, 0.71]$}
\expandafter\def\csname num@st-footheight-risk-fall\endcsname{$0.65$ $[0.62, 0.67]$}
\expandafter\def\csname num@st-footheight-riskb-fall\endcsname{$0.56$ $[0.53, 0.60]$}
\expandafter\def\csname num@st-floating-band-fall\endcsname{$0.57$ $[0.55, 0.59]$}
\expandafter\def\csname num@st-floating-speed-fall\endcsname{$0.56$ $[0.53, 0.58]$}
\expandafter\def\csname num@st-floating-risk-fall\endcsname{$0.55$ $[0.53, 0.57]$}
\expandafter\def\csname num@st-floating-riskb-fall\endcsname{$0.52$ $[0.50, 0.54]$}
\expandafter\def\csname num@st-jerk-band-fall\endcsname{$0.56$ $[0.52, 0.59]$}
\expandafter\def\csname num@st-jerk-speed-fall\endcsname{$0.59$ $[0.55, 0.62]$}
\expandafter\def\csname num@st-jerk-risk-fall\endcsname{$0.56$ $[0.52, 0.59]$}
\expandafter\def\csname num@st-jerk-riskb-fall\endcsname{$0.53$ $[0.50, 0.57]$}
\expandafter\def\csname num@st-xcom-band-fall\endcsname{$0.76$ $[0.73, 0.79]$}
\expandafter\def\csname num@st-xcom-speed-fall\endcsname{$0.76$ $[0.72, 0.79]$}
\expandafter\def\csname num@st-xcom-risk-fall\endcsname{$0.73$ $[0.69, 0.76]$}
\expandafter\def\csname num@st-xcom-riskb-fall\endcsname{$0.72$ $[0.69, 0.75]$}
\expandafter\def\csname num@st-lean-band-fall\endcsname{$0.61$ $[0.57, 0.64]$}
\expandafter\def\csname num@st-lean-speed-fall\endcsname{$0.60$ $[0.57, 0.64]$}
\expandafter\def\csname num@st-lean-risk-fall\endcsname{$0.63$ $[0.60, 0.66]$}
\expandafter\def\csname num@st-lean-riskb-fall\endcsname{$0.58$ $[0.55, 0.62]$}
\expandafter\def\csname num@st-pelvis-band-fall\endcsname{$0.56$ $[0.52, 0.61]$}
\expandafter\def\csname num@st-pelvis-speed-fall\endcsname{$0.58$ $[0.53, 0.63]$}
\expandafter\def\csname num@st-pelvis-risk-fall\endcsname{$0.55$ $[0.51, 0.60]$}
\expandafter\def\csname num@st-pelvis-riskb-fall\endcsname{$0.56$ $[0.52, 0.60]$}
\expandafter\def\csname num@st-flight-band-fall\endcsname{$0.60$ $[0.57, 0.63]$}
\expandafter\def\csname num@st-flight-speed-fall\endcsname{$0.59$ $[0.56, 0.62]$}
\expandafter\def\csname num@st-flight-risk-fall\endcsname{$0.56$ $[0.53, 0.58]$}
\expandafter\def\csname num@st-flight-riskb-fall\endcsname{$0.50$ $[0.47, 0.53]$}
\expandafter\def\csname num@st-airborne-band-fall\endcsname{$0.58$ $[0.55, 0.61]$}
\expandafter\def\csname num@st-airborne-speed-fall\endcsname{$0.57$ $[0.54, 0.60]$}
\expandafter\def\csname num@st-airborne-risk-fall\endcsname{$0.51$ $[0.48, 0.54]$}
\expandafter\def\csname num@st-airborne-riskb-fall\endcsname{$0.50$ $[0.46, 0.53]$}
\expandafter\def\csname num@st-skate-band-range\endcsname{0.52 to 0.54}
\expandafter\def\csname num@st-skate-speed-range\endcsname{0.60 to 0.63}
\expandafter\def\csname num@st-skate-risk-range\endcsname{0.53 to 0.56}
\expandafter\def\csname num@st-skate-riskb-range\endcsname{0.56}
\expandafter\def\csname num@st-skate-allstrata-range\endcsname{0.52 to 0.63}
\expandafter\def\csname num@st-pen-band-range\endcsname{0.51 to 0.52}
\expandafter\def\csname num@st-pen-speed-range\endcsname{0.50 to 0.51}
\expandafter\def\csname num@st-pen-risk-range\endcsname{0.48 to 0.49}
\expandafter\def\csname num@st-pen-riskb-range\endcsname{0.50 to 0.51}
\expandafter\def\csname num@st-pen-allstrata-range\endcsname{0.48 to 0.52}
\expandafter\def\csname num@st-footheight-band-range\endcsname{0.64 to 0.66}
\expandafter\def\csname num@st-footheight-speed-range\endcsname{0.68 to 0.69}
\expandafter\def\csname num@st-footheight-risk-range\endcsname{0.63 to 0.64}
\expandafter\def\csname num@st-footheight-riskb-range\endcsname{0.58}
\expandafter\def\csname num@st-footheight-allstrata-range\endcsname{0.58 to 0.69}
\expandafter\def\csname num@st-floating-band-range\endcsname{0.43 to 0.47}
\expandafter\def\csname num@st-floating-speed-range\endcsname{0.43 to 0.47}
\expandafter\def\csname num@st-floating-risk-range\endcsname{0.53 to 0.55}
\expandafter\def\csname num@st-floating-riskb-range\endcsname{0.51 to 0.52}
\expandafter\def\csname num@st-floating-allstrata-range\endcsname{0.43 to 0.55}
\expandafter\def\csname num@st-jerk-band-range\endcsname{0.59}
\expandafter\def\csname num@st-jerk-speed-range\endcsname{0.64}
\expandafter\def\csname num@st-jerk-risk-range\endcsname{0.53 to 0.55}
\expandafter\def\csname num@st-jerk-riskb-range\endcsname{0.53 to 0.54}
\expandafter\def\csname num@st-jerk-allstrata-range\endcsname{0.53 to 0.64}
\expandafter\def\csname num@st-xcom-band-range\endcsname{0.64 to 0.67}
\expandafter\def\csname num@st-xcom-speed-range\endcsname{0.68 to 0.72}
\expandafter\def\csname num@st-xcom-risk-range\endcsname{0.68 to 0.72}
\expandafter\def\csname num@st-xcom-riskb-range\endcsname{0.73}
\expandafter\def\csname num@st-xcom-allstrata-range\endcsname{0.64 to 0.73}
\expandafter\def\csname num@st-lean-band-range\endcsname{0.66}
\expandafter\def\csname num@st-lean-speed-range\endcsname{0.67 to 0.68}
\expandafter\def\csname num@st-lean-risk-range\endcsname{0.61 to 0.63}
\expandafter\def\csname num@st-lean-riskb-range\endcsname{0.59}
\expandafter\def\csname num@st-lean-allstrata-range\endcsname{0.59 to 0.68}
\expandafter\def\csname num@st-pelvis-band-range\endcsname{0.67 to 0.68}
\expandafter\def\csname num@st-pelvis-speed-range\endcsname{0.68}
\expandafter\def\csname num@st-pelvis-risk-range\endcsname{0.50 to 0.53}
\expandafter\def\csname num@st-pelvis-riskb-range\endcsname{0.56}
\expandafter\def\csname num@st-pelvis-allstrata-range\endcsname{0.50 to 0.68}
\expandafter\def\csname num@st-flight-band-range\endcsname{0.49 to 0.51}
\expandafter\def\csname num@st-flight-speed-range\endcsname{0.50 to 0.52}
\expandafter\def\csname num@st-flight-risk-range\endcsname{0.57 to 0.60}
\expandafter\def\csname num@st-flight-riskb-range\endcsname{0.50}
\expandafter\def\csname num@st-flight-allstrata-range\endcsname{0.49 to 0.60}
\expandafter\def\csname num@st-airborne-band-range\endcsname{0.49 to 0.52}
\expandafter\def\csname num@st-airborne-speed-range\endcsname{0.51 to 0.53}
\expandafter\def\csname num@st-airborne-risk-range\endcsname{0.52 to 0.54}
\expandafter\def\csname num@st-airborne-riskb-range\endcsname{0.49 to 0.51}
\expandafter\def\csname num@st-airborne-allstrata-range\endcsname{0.49 to 0.54}
\expandafter\def\csname num@st-m1000-raw-pm\endcsname{$-18.0$ $[-22.1, -13.9]$}
\expandafter\def\csname num@st-m1000-band-pm\endcsname{$-3.5$ $[-6.9, +0.0]$}
\expandafter\def\csname num@st-m1000-speed-pm\endcsname{$-2.4$ $[-6.4, +1.6]$}
\expandafter\def\csname num@st-m1000-risk-pm\endcsname{$+2.7$ $[-1.1, +6.5]$}
\expandafter\def\csname num@st-m1000-riskb-pm\endcsname{$+2.1$ $[-1.0, +5.2]$}
\expandafter\def\csname num@st-m1000-explained-band-pm\endcsname{80\% $[66, 100]$}
\expandafter\def\csname num@st-m1000-explained-speed-pm\endcsname{86\% $[67, 110]$}
\expandafter\def\csname num@st-m1000-explained-risk-pm\endcsname{115\% $[94, 142]$}
\expandafter\def\csname num@st-m1000-explained-riskb-pm\endcsname{112\% $[95, 135]$}
\expandafter\def\csname num@st-m1000-raw-gmt\endcsname{$-14.5$ $[-19.1, -10.0]$}
\expandafter\def\csname num@st-m1000-band-gmt\endcsname{$+0.1$ $[-3.5, +3.8]$}
\expandafter\def\csname num@st-m1000-speed-gmt\endcsname{$+0.7$ $[-3.4, +4.9]$}
\expandafter\def\csname num@st-m1000-risk-gmt\endcsname{$+7.6$ $[+3.1, +11.9]$}
\expandafter\def\csname num@st-m1000-riskb-gmt\endcsname{$+6.4$ $[+3.3, +9.7]$}
\expandafter\def\csname num@st-m1000-explained-band-gmt\endcsname{101\% $[79, 134]$}
\expandafter\def\csname num@st-m1000-explained-speed-gmt\endcsname{105\% $[80, 142]$}
\expandafter\def\csname num@st-m1000-explained-risk-gmt\endcsname{153\% $[117, 212]$}
\expandafter\def\csname num@st-m1000-explained-riskb-gmt\endcsname{144\% $[119, 192]$}
\expandafter\def\csname num@st-md-vs50-raw-pm\endcsname{$+30.2$ $[+24.8, +35.2]$}
\expandafter\def\csname num@st-md-vs50-band-pm\endcsname{$+20.5$ $[+15.8, +25.2]$}
\expandafter\def\csname num@st-md-vs50-speed-pm\endcsname{$+22.1$ $[+17.3, +26.8]$}
\expandafter\def\csname num@st-md-vs50-risk-pm\endcsname{$+5.4$ $[+2.2, +8.4]$}
\expandafter\def\csname num@st-md-vs50-riskb-pm\endcsname{$+6.7$ $[+3.9, +9.3]$}
\expandafter\def\csname num@st-md-vs50-explained-band-pm\endcsname{32\% $[20, 43]$}
\expandafter\def\csname num@st-md-vs50-explained-speed-pm\endcsname{27\% $[14, 39]$}
\expandafter\def\csname num@st-md-vs50-explained-risk-pm\endcsname{82\% $[73, 92]$}
\expandafter\def\csname num@st-md-vs50-explained-riskb-pm\endcsname{78\% $[71, 86]$}
\expandafter\def\csname num@st-md-vs50-raw-gmt\endcsname{$+35.3$ $[+30.2, +40.6]$}
\expandafter\def\csname num@st-md-vs50-band-gmt\endcsname{$+27.7$ $[+23.0, +32.6]$}
\expandafter\def\csname num@st-md-vs50-speed-gmt\endcsname{$+29.7$ $[+25.1, +34.3]$}
\expandafter\def\csname num@st-md-vs50-risk-gmt\endcsname{$+12.1$ $[+8.3, +16.0]$}
\expandafter\def\csname num@st-md-vs50-riskb-gmt\endcsname{$+10.5$ $[+7.4, +13.6]$}
\expandafter\def\csname num@st-md-vs50-explained-band-gmt\endcsname{21\% $[12, 30]$}
\expandafter\def\csname num@st-md-vs50-explained-speed-gmt\endcsname{16\% $[6, 25]$}
\expandafter\def\csname num@st-md-vs50-explained-risk-gmt\endcsname{66\% $[58, 74]$}
\expandafter\def\csname num@st-md-vs50-explained-riskb-gmt\endcsname{70\% $[64, 77]$}
\expandafter\def\csname num@st-md-vs1000-raw-pm\endcsname{$+48.2$ $[+43.0, +53.2]$}
\expandafter\def\csname num@st-md-vs1000-band-pm\endcsname{$+24.1$ $[+19.3, +29.0]$}
\expandafter\def\csname num@st-md-vs1000-speed-pm\endcsname{$+24.5$ $[+19.7, +29.6]$}
\expandafter\def\csname num@st-md-vs1000-risk-pm\endcsname{$+2.7$ $[-0.4, +6.1]$}
\expandafter\def\csname num@st-md-vs1000-riskb-pm\endcsname{$+4.6$ $[+1.5, +7.8]$}
\expandafter\def\csname num@st-md-vs1000-explained-band-pm\endcsname{50\% $[43, 57]$}
\expandafter\def\csname num@st-md-vs1000-explained-speed-pm\endcsname{49\% $[41, 57]$}
\expandafter\def\csname num@st-md-vs1000-explained-risk-pm\endcsname{94\% $[88, 101]$}
\expandafter\def\csname num@st-md-vs1000-explained-riskb-pm\endcsname{91\% $[85, 97]$}
\expandafter\def\csname num@st-md-vs1000-raw-gmt\endcsname{$+49.8$ $[+44.5, +55.1]$}
\expandafter\def\csname num@st-md-vs1000-band-gmt\endcsname{$+27.7$ $[+22.8, +32.5]$}
\expandafter\def\csname num@st-md-vs1000-speed-gmt\endcsname{$+29.0$ $[+24.2, +34.1]$}
\expandafter\def\csname num@st-md-vs1000-risk-gmt\endcsname{$+4.5$ $[+0.9, +7.7]$}
\expandafter\def\csname num@st-md-vs1000-riskb-gmt\endcsname{$+4.0$ $[+0.8, +7.3]$}
\expandafter\def\csname num@st-md-vs1000-explained-band-gmt\endcsname{44\% $[37, 52]$}
\expandafter\def\csname num@st-md-vs1000-explained-speed-gmt\endcsname{42\% $[34, 49]$}
\expandafter\def\csname num@st-md-vs1000-explained-risk-gmt\endcsname{91\% $[85, 98]$}
\expandafter\def\csname num@st-md-vs1000-explained-riskb-gmt\endcsname{92\% $[86, 98]$}
\expandafter\def\csname num@st-mm-vs50-raw-pm\endcsname{$+5.1$ $[-0.4, +10.2]$}
\expandafter\def\csname num@st-mm-vs50-band-pm\endcsname{$+12.2$ $[+8.5, +15.4]$}
\expandafter\def\csname num@st-mm-vs50-speed-pm\endcsname{$+12.8$ $[+9.2, +16.3]$}
\expandafter\def\csname num@st-mm-vs50-risk-pm\endcsname{$-0.5$ $[-3.6, +2.7]$}
\expandafter\def\csname num@st-mm-vs50-riskb-pm\endcsname{$+3.4$ $[+1.0, +5.8]$}
\expandafter\def\csname num@st-mm-vs50-explained-band-pm\endcsname{-139\% $[-1189, 939]$}
\expandafter\def\csname num@st-mm-vs50-explained-speed-pm\endcsname{-151\% $[-1230, 967]$}
\expandafter\def\csname num@st-mm-vs50-explained-risk-pm\endcsname{109\% $[-98, 349]$}
\expandafter\def\csname num@st-mm-vs50-explained-riskb-pm\endcsname{33\% $[-254, 256]$}
\expandafter\def\csname num@st-mm-vs50-raw-gmt\endcsname{$+8.3$ $[+2.4, +13.8]$}
\expandafter\def\csname num@st-mm-vs50-band-gmt\endcsname{$+14.8$ $[+10.6, +18.7]$}
\expandafter\def\csname num@st-mm-vs50-speed-gmt\endcsname{$+15.4$ $[+11.2, +19.2]$}
\expandafter\def\csname num@st-mm-vs50-risk-gmt\endcsname{$+4.0$ $[-0.4, +7.8]$}
\expandafter\def\csname num@st-mm-vs50-riskb-gmt\endcsname{$+6.1$ $[+2.8, +9.2]$}
\expandafter\def\csname num@st-mm-vs50-explained-band-gmt\endcsname{-79\% $[-373, -21]$}
\expandafter\def\csname num@st-mm-vs50-explained-speed-gmt\endcsname{-86\% $[-401, -24]$}
\expandafter\def\csname num@st-mm-vs50-explained-risk-gmt\endcsname{52\% $[-9, 108]$}
\expandafter\def\csname num@st-mm-vs50-explained-riskb-gmt\endcsname{27\% $[-83, 61]$}
\expandafter\def\csname num@st-md-explained-band-range\endcsname{21 to 50\%}
\expandafter\def\csname num@st-md-lead-band-range\endcsname{20.5 to 27.7}
\expandafter\def\csname num@st-md-explained-speed-range\endcsname{16 to 49\%}
\expandafter\def\csname num@st-md-lead-speed-range\endcsname{22.1 to 29.7}
\expandafter\def\csname num@st-md-explained-risk-range\endcsname{66 to 94\%}
\expandafter\def\csname num@st-md-lead-risk-range\endcsname{2.7 to 12.1}
\expandafter\def\csname num@st-md-explained-riskb-range\endcsname{70 to 92\%}
\expandafter\def\csname num@st-md-lead-riskb-range\endcsname{4.0 to 10.5}
\expandafter\def\csname num@st-speed-shift-max\endcsname{1.9}
\expandafter\def\csname num@wb-real-n\endcsname{194}
\expandafter\def\csname num@wb-real-drift\endcsname{0.10 $[0.04, 0.23]$}
\expandafter\def\csname num@wb-real-joint\endcsname{4.2 $[3.6, 4.9]$}
\expandafter\def\csname num@wb-n-exec-all\endcsname{5,245}
\expandafter\def\csname num@wb-drift-exec-all\endcsname{0.24 $[0.09, 0.47]$}
\expandafter\def\csname num@wb-joint-exec-all\endcsname{4.3 $[3.6, 5.1]$}
\expandafter\def\csname num@wb-n-fail-all\endcsname{2,675}
\expandafter\def\csname num@wb-drift-fail-all\endcsname{0.82 $[0.42, 1.50]$}
\expandafter\def\csname num@wb-joint-fail-all\endcsname{9.6 $[5.3, 18.4]$}
\expandafter\def\csname num@wb-n-exec-lt02\endcsname{3,339}
\expandafter\def\csname num@wb-drift-exec-lt02\endcsname{0.22 $[0.06, 0.45]$}
\expandafter\def\csname num@wb-joint-exec-lt02\endcsname{4.3 $[3.7, 5.3]$}
\expandafter\def\csname num@wb-n-fail-lt02\endcsname{514}
\expandafter\def\csname num@wb-drift-fail-lt02\endcsname{1.35 $[0.80, 1.99]$}
\expandafter\def\csname num@wb-joint-fail-lt02\endcsname{20.3 $[15.0, 24.2]$}
\expandafter\def\csname num@wb-n-exec-02to03\endcsname{660}
\expandafter\def\csname num@wb-drift-exec-02to03\endcsname{0.23 $[0.13, 0.39]$}
\expandafter\def\csname num@wb-joint-exec-02to03\endcsname{4.2 $[3.4, 4.9]$}
\expandafter\def\csname num@wb-n-fail-02to03\endcsname{52}
\expandafter\def\csname num@wb-drift-fail-02to03\endcsname{1.47 $[0.98, 2.08]$}
\expandafter\def\csname num@wb-joint-fail-02to03\endcsname{18.5 $[13.4, 22.0]$}
\expandafter\def\csname num@wb-n-exec-03to04\endcsname{540}
\expandafter\def\csname num@wb-drift-exec-03to04\endcsname{0.22 $[0.12, 0.39]$}
\expandafter\def\csname num@wb-joint-exec-03to04\endcsname{3.7 $[3.1, 4.6]$}
\expandafter\def\csname num@wb-n-fail-03to04\endcsname{130}
\expandafter\def\csname num@wb-drift-fail-03to04\endcsname{0.46 $[0.24, 1.31]$}
\expandafter\def\csname num@wb-joint-fail-03to04\endcsname{5.0 $[3.9, 17.9]$}
\expandafter\def\csname num@wb-n-exec-ge04\endcsname{706}
\expandafter\def\csname num@wb-drift-exec-ge04\endcsname{0.40 $[0.22, 0.69]$}
\expandafter\def\csname num@wb-joint-exec-ge04\endcsname{4.4 $[3.6, 5.2]$}
\expandafter\def\csname num@wb-n-fail-ge04\endcsname{1,979}
\expandafter\def\csname num@wb-drift-fail-ge04\endcsname{0.72 $[0.36, 1.28]$}
\expandafter\def\csname num@wb-joint-fail-ge04\endcsname{7.1 $[5.0, 14.0]$}

\makeatletter
\newcommand{\nb}[1]{\ifcsname num@#1\endcsname\csname num@#1\endcsname\else\textbf{??#1}\PackageWarning{numbers}{Undefined number #1}\fi}
\makeatother
\newif\ifcgf\cgftrue
\newcommand{\Appendix}{Section}
\newenvironment{widefigure}[1][t]{\begin{figure*}[#1]}{\end{figure*}}

\title[Plausible Is Not Executable]%
      {Plausible Is Not Executable:\\What Text-to-Motion Metrics Miss on a Simulated Humanoid Robot}
\author[S. Ghorbani]{\parbox{\textwidth}{\centering Saeed Ghorbani\\[2pt]{\small\texttt{theghorbani@gmail.com}}}}

\begin{document}
\teaser{  \centering
  \includegraphics[width=\ifcgf0.86\linewidth\else\linewidth\fi]{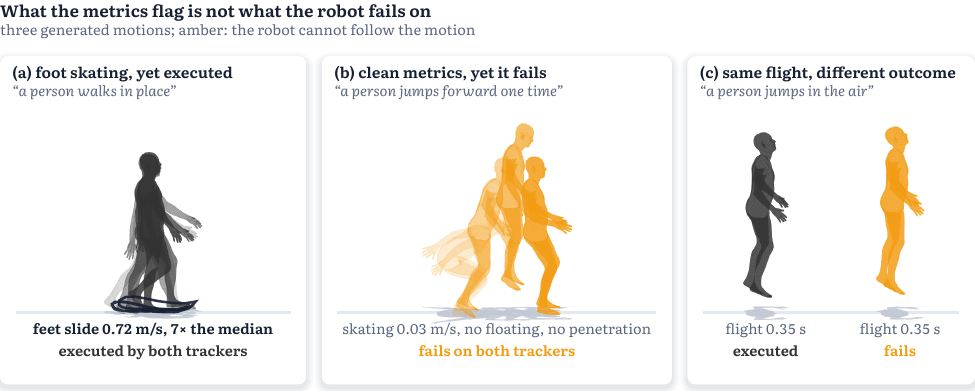}   
  \caption{What the metrics flag is not what the robot fails on. Three generated motions (amber: neither tracker
  can follow the motion). (a)~A walk in place whose feet slide at 0.72\,m/s while planted (seen from the side, along the direction the feet slide; black: the feet's paths),
  seven times the median skating, is executed by both trackers. (b)~A jump with almost no skating and no floating or
  penetration fails on both. (c)~Two samples of one prompt, both with a flight of 0.35\,s: one is executed by both
  trackers, the other fails on both (each at its highest point, seen from the side).}
  \label{fig:gallery}
}
\maketitle
\begin{abstract}
Text-to-motion generators are judged by kinematic metrics such as foot skating, ground penetration and floating, and
their output now drives humanoid robots. We test whether these metrics predict which generated motions a simulated
Unitree G1 can execute. We send \result{\nb{n-motions}} motions from four generators through one retargeting pipeline
to two independently trained tracking controllers, which agree on most verdicts (Cohen's kappa
\result{\nb{kappa-all}} overall, \result{\nb{kappa-bands}} within bands of flight length). Under these controllers and their height-based rule, execution depends mostly on how intense a motion is, above
all how high it rises: the success rate falls from \result{\nb{gen-lt02-range}} for flights under 0.2\,s to
\result{\nb{gen-ge04-range}} for flights of 0.4\,s or more. Neither controller leaves the ground on long, high flights,
so this part describes the controllers rather than the robot. Once intensity is held fixed, the metrics add
little: computed on joints, none raises the AUROC of four intensity descriptors by more than
\result{\nb{art-gain-max}}. Judged instead by how closely the robot follows the motions it executes, skating and jerk
add a little (at most \result{\nb{pp-boost-single-max}} in rank correlation). Most of what remains is pose validity. Motions whose feet point backwards relative to the
trunk fail \result{\nb{pose-back-fail-pm}} and \result{\nb{pose-back-fail-gmt}} of the time, against
\result{\nb{pose-other-fail-pm}} for the others. Nearly all are skeletons with left and right swapped; with the labels put
back, they execute as often as comparable motions (\result{\nb{pp-swp-rate-pm}} and \result{\nb{pp-swp-rate-gmt}}). A
balance metric adds little beyond such a check. Because failure
follows intensity, best-of-$N$ selection mostly keeps the sample that asks least of the robot, and part of the
differences between generators comes from how much their motions ask. We recommend reporting success per intensity band. The findings hold for the simulated robot,
controllers, pipeline and criterion studied here.

\ccsdesc[500]{Computing methodologies~Animation}
\ccsdesc[300]{Computing methodologies~Physical simulation}
\ccsdesc[300]{Computer systems organization~Robotics}
\printccsdesc
\end{abstract}

\section{Introduction}
\label{sec:intro}

Text-to-motion generators \citep{tevet2023mdm,zhang2022motiondiffuse,guo2024momask} turn a sentence into a sequence
of human poses. Whether those poses are physically plausible is judged with a small set of kinematic metrics: how much
the feet slide while in contact, how deep they sink into the floor, how high the body floats above it, and often how
jerky the motion is. Methods that aim at physical plausibility, such as PhysDiff~\citep{yuan2023physdiff}, report these
numbers and are tuned to improve them
\citep{han2025reindiffuse,li2025morph,jia2026skeleton2stage,chen2026dight,stolzle2026physiblemdm}.

\ifcgf\else\begin{figure}[t]
  \centering
  \includegraphics[width=\linewidth]{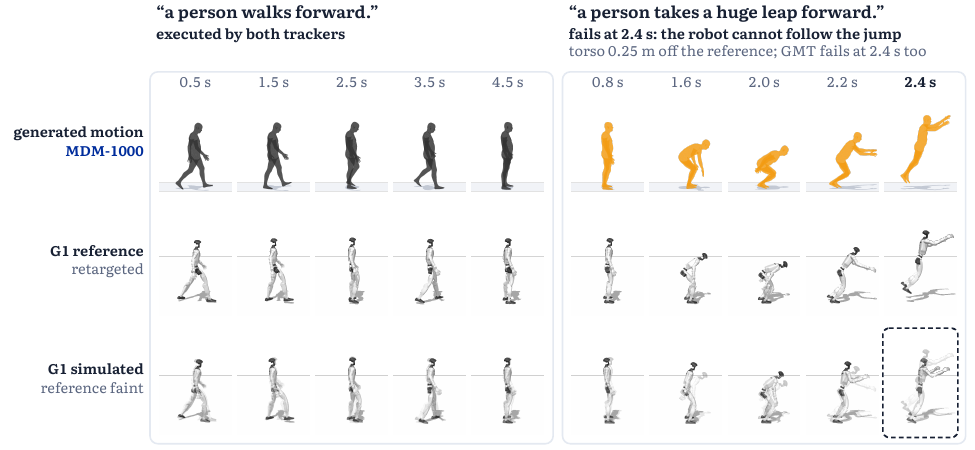}
  \caption{A generated motion can look plausible and still be one the robot cannot follow. Two motions of MDM-1000 (MDM with
  1000 sampling steps) on the Unitree G1; rows: the generated motion, its G1 reference after retargeting, and the G1 simulated by the
  ProtoMotions tracker with the reference drawn faintly. The walk is executed by both trackers; the leap, drawn in amber,
  is not. It is a single jump of real height (a flight of 0.75\,s, with the pelvis rising nearly as much as a ballistic
  flight of that length would). At take-off the simulated robot stays on the ground while the reference rises (dashed
  frame), and the episode ends at 2.4\,s: the robot cannot follow the motion.}
  \label{fig:teaser}
\end{figure}
\fi

Generated motion is now also a command for robots. Recent systems retarget it to a humanoid and hand it to a tracking
controller \citep{memmesheimer2026s3}, select among generated robot motions with a feasibility verifier learned from
tracking rollouts \citep{cao2026texedo}, or fine-tune the generator with feedback from such a controller
\citep{ling2026gentrack,zhang2026physmodpo}. For these uses, plausibility has a concrete meaning: can the robot execute
the motion (\ifcgf Figure~\ref{fig:gallery}\else Figure~\ref{fig:teaser}\fi)? If the standard metrics measured that, a generator that scores better would also be easier to execute.

Whether they do is largely unmeasured. Learned critics and physics-based scores show that the heuristic metrics agree
poorly with human judgement and with a simulated character's corrections \citep{wang2024motioncritic,zhao2025ppmotion},
S$^3$ shows that a verifier built on kinematic features such as trunk lean and pelvis height can predict falls under
one tracking controller \citep{memmesheimer2026s3}, and SafeFlow tests a kinematic stability score as a fall predictor
under three trackers \citep{cho2026safeflow}. To our knowledge, none of these tests the metrics that text-to-motion
papers report against execution on a robot, separates them from how intense a motion is, and repeats the test under a
second controller. Several papers that train generators with physical feedback note that the
feedback rewards slow, low-amplitude or frozen motion \citep{ling2026gentrack,zhang2026physmodpo,jia2026skeleton2stage,yue2026rlpf},
so a metric can look predictive of execution only because it tracks how much a motion does.

We test the metrics directly. We generate about 8,000 motions with four generators for two prompt sets, one of them
built around jumps, send every motion through one pipeline to a Unitree G1 and two independently trained tracking
controllers, or trackers \citep{protomotions,chen2025gmt}, and read both verdicts with the same rule
(Figure~\ref{fig:pipeline}). We then ask how well each metric predicts failure overall, among motions with the same
prompt, and among motions of matched intensity, and we check the pipeline with real motion capture and with
artefacts injected at known doses.

Four findings follow. First, under both controllers and the height rule, failure follows intensity, and mostly its vertical part (Section~\ref{sec:intensity}).
Pelvis rise predicts failure even among motions of matched flight, failures among short flights, which the height
criterion cannot blame on flight, are breakdowns of the whole motion, and both controllers stay on the ground through
long, high flights, so for long flights the finding describes these controllers more than the G1. Real motion capture fails the same way, which is consistent with a limit of the retargeting and
control pipeline rather than a defect of generated motion. Second, once intensity is fixed the standard metrics add
little (Section~\ref{sec:metrics}). Computed on joints, skating and penetration are near chance within flight bands
and floating points the wrong way; computed on the body mesh, penetration gains only through how well an SMPL body fits
the joints. Scored by GMT's whole-body tracking instead of the verdict, skating adds a little for horizontal drift and
jerk for joint error, both small next to intensity. Third, most of what remains is pose validity. Generated motions whose feet point backwards relative to the
trunk, or that no human body fits well, fail far more often. Most of these are skeletons with left and right swapped,
and with the labels put back they execute as often as comparable motions. Balance, the strongest metric on its own,
adds little beyond such a check for the verdict and somewhat more for falls. Fourth, because failure follows intensity, best-of-$N$
selection and, in a small experiment, preference fine-tuning on the verdict reward motion that asks less of the robot,
and part of the differences between generators comes from how long their motions fly (Section~\ref{sec:taming}). Intensity here plays the part that response length plays in
evaluating language models \citep{dubois2024lengthcontrolled,park2024rdpo}: it confounds both the validation of a
metric and the selection the metric drives.

\paragraph{Contributions.}
\begin{itemize}
  \item A pipeline from generated motion to two pretrained G1 tracking controllers in simulation, with one verdict rule
        for both, checked against ProtoMotions' own evaluator on every batch; the code and a per-motion table of every
        verdict, fall, metric and descriptor are in \codeloc.
  \item A test of the metrics that text-to-motion papers report, on joints and on the body mesh, against humanoid
        execution at matched intensity, with a second controller, real motion capture, injected artefacts, falls and a
        whole-body measure as controls.
  \item Pose validity as the main kinematic signal beyond intensity, evidence that rankings, best-of-$N$ selection and
        fine-tuning on the verdict follow intensity, and a recommendation to report success per intensity band.
\end{itemize}

\section{Related work}
\label{sec:related}

\paragraph{Plausibility metrics for generated motion.}
Physical plausibility of generated motion is usually scored with kinematic metrics, ground penetration, floating and
foot skating, popularised by PhysDiff~\citep{yuan2023physdiff} and often reported with jerk, and recent methods target
them directly \citep{stolzle2026physiblemdm,li2025morph}. Two lines of work question these heuristics without a robot:
PP-Motion~\citep{zhao2025ppmotion} finds that penetration and skating correlate weakly with the corrections a simulated
character's controller applies, and MotionCritic~\citep{wang2024motioncritic} that standard quality metrics agree with
human preference far less often than a learned critic. T2MBench~\citep{yang2026t2mbench} selects generated motions with
a physical-quality score and finds that the PHC+ tracker follows the selected set more often than a random one, a
comparison across motions without intensity held fixed.

\paragraph{Generated motion on humanoids.}
Generators, retargeters and trackers are increasingly released as one chain
\citep{rempe2026kimodo,nvidia2026soma,protomotions}. Closest to our work, S$^3$~\citep{memmesheimer2026s3} retargets
samples of MoMask~\citep{guo2024momask} to a Unitree G1, simulates each with the SONIC tracking
controller~\citep{luo2026sonic} and keeps the best. It judges success by falls and finds that a kinematic verifier
predicts them across motions, with trunk lean the strongest feature (area under the ROC curve, AUROC, 0.92) and the
flight fraction weak (0.60), but that among one prompt's own samples it recovers only about a quarter of the possible
best-of-$N$ gain. Its features are not the metrics that text-to-motion papers report, it uses one controller, and it
does not test its predictors within intensity bands. TEXEDO~\citep{cao2026texedo} selects candidates with a verifier
distilled from tracking rollouts, SafeFlow~\citep{cho2026safeflow} gates generations by a kinematic stability score
that it tests under three trackers, and MotionBricks~\citep{wang2026motionbricks} and PartiGen~\citep{huang2026partigen}
generate G1 motion directly. RobotMDM~\citep{serifi2024robotmdm} fine-tunes a text-conditioned diffusion model with a
reward learned from a tracking controller so that a robotic character can execute its output, and
PhyGile~\citep{bao2026phygile} generates in the robot's own joint space to avoid retargeting artefacts. Others train the generator with execution feedback
\citep{ling2026gentrack,zhang2026physmodpo,yue2026rlpf,chen2026dight}, and several note that the feedback alone favours
slow, conservative or standing motion \citep{ling2026gentrack,zhang2026physmodpo,jia2026skeleton2stage,yue2026rlpf}. We
look for the same preference for tame motion in generator rankings, in best-of-$N$ selection and, in a small
experiment, in preference fine-tuning.

\paragraph{Tracking and retargeting.}
Physics-based tracking of reference motion~\citep{peng2018deepmimic} now covers whole motion
libraries~\citep{tessler2024maskedmimic,tevet2025closd}, and humanoid trackers filter their training motions for
feasibility: H2O and OmniH2O~\citep{he2024h2o,he2024omnih2o} drop retargeted AMASS~\citep{mahmood2019amass} motions
that a privileged imitator~\citep{luo2023phc} cannot follow, and KungfuBot~\citep{xie2025kungfubot} rejects motions whose
centre of mass strays from the centre of pressure. ExBody2~\citep{ji2024exbody2} filters infeasible motions with a
teacher policy, and PHUMA~\citep{lee2025phuma} removes floating, penetration and skating from training data with
physics-aware curation and retargeting, which raises tracking success. We study test-time references instead, through a
retargeter that passes on part of the skating (\result{\nb{surv-slide-robot}} of injected sliding reaches the G1
reference). We use the ProtoMotions G1 tracker~\citep{protomotions}, trained on
BONES-SEED~\citep{bones2026seed}, and GMT~\citep{chen2025gmt}, trained on AMASS and LAFAN1~\citep{harvey2020lafan1}.
Retargeting shapes what a tracker receives: GMR~\citep{araujo2025gmr} shows with the BeyondMimic
tracker~\citep{liao2025beyondmimic} that artefacts in retargeted motion capture reduce tracking robustness, and we use it
as a second retargeter next to PyRoki~\citep{kim2025pyroki}; Human2Humanoid~\citep{huang2026human2humanoid} and
RoboForge~\citep{yuan2026roboforge} show that some reference defects matter to a fixed tracker.
HumanTracker~\citep{liu2026humantracker} argues that per-frame pose errors miss artefacts people notice. We judge
execution by the simulated torso's height against the reference, the termination rule of ProtoMotions' evaluator, and
also score falls and a whole-body measure.

\paragraph{Position of this work.}
PP-Motion already shows that the heuristics agree poorly with simulated physics; what we add is the test at matched
intensity, under two trackers, and its consequence for rankings and selection. We test the metrics that text-to-motion papers report, on thousands of generated motions, against execution on a robot
with two trackers, with intensity controlled and with real motion capture, a second retargeter and injected artefacts
as controls, and we measure how much of the gains of selection, and of the differences between generators, comes from
intensity.

\section{Setup}
\label{sec:setup}


To test a metric against execution, every generated motion needs the metric and a verdict on whether a robot can
follow it, computed on the same frames. We send each motion through one fixed pipeline to a Unitree G1 humanoid and two
independently trained tracking controllers (Figure~\ref{fig:pipeline}) and read both verdicts with the same rule; the
metrics come from the generated joints, as in a text-to-motion evaluation.

\subsection{Generators and prompts}
\label{sec:generators}
We use four text-to-motion generators trained on HumanML3D~\citep{guo2022humanml3d}: MDM~\citep{tevet2023mdm} with
its 50-step and its original 1000-step checkpoints (MDM-50 and MDM-1000), MotionDiffuse~\citep{zhang2022motiondiffuse},
and MoMask~\citep{guo2024momask}, the generator S$^3$ uses~\citep{memmesheimer2026s3}. MDM and MotionDiffuse follow the
sampling protocol of \citet{ghorbani2026probing}, MoMask its released checkpoints and default sampling
(\Appendix~\ref{app:pipeline}). Every motion is 6\,s long (120 frames at 20\,fps). The prompts come in two sets: a mixed
set of 250 prompts, 64 written to cover locomotion, jumps, balance and everyday actions and 186 HumanML3D test captions
(\result{\nb{fid-n}} of the 250 are test captions), and a jump-heavy set of 245 prompts, 14 written jump prompts and one
caption from every HumanML3D test motion whose captions mention a jump, hop, leap or skip, which covers the
high-intensity end that test captions rarely reach. Each generator draws four samples per prompt, 7,920 motions in all
from one sampling seed per generator, so motions that answer the same prompt can be compared.

\subsection{From generated motion to the robot}
\label{sec:pipeline}
\begin{widefigure}[t]
  \centering
  \includegraphics[width=\linewidth]{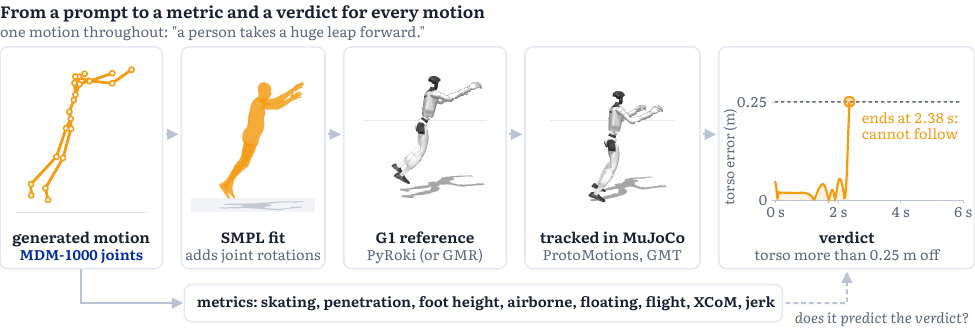}
  \caption{Every motion gets its metrics and its verdict from the same frames. The leap of
  Figure~\ref{fig:teaser} from prompt to verdict: the generated joints, the SMPL fit that adds joint rotations, the G1
  reference, the motion tracked in MuJoCo, and the torso height error against the 0.25\,m rule. The metrics come from
  the generated joints, before any robot step.}
  \label{fig:pipeline}
\end{widefigure}

The generators output joint positions, while a tracker needs a root pose and joint angles for every frame. We bridge
the two in four steps: an SMPL body~\citep{loper2015smpl} is fitted to the 22 joints of every frame with MDM's SMPLify-3D
fitter~\citep{bogo2016keep}, which supplies the joint orientations that positions alone do not (median joint error
\result{1.0\,cm}); ProtoMotions' keypoint extraction~\citep{protomotions} turns the body into retargeting keypoints and
foot contacts; PyRoki~\citep{kim2025pyroki} solves for the G1's 29 joint angles and root pose frame by frame; and the
result is packaged as a motion library that both trackers read (\Appendix~\ref{app:pipeline}). Both trackers are
pretrained, run in MuJoCo~\citep{todorov2012mujoco} and start from the reference's first frame: the ProtoMotions G1
deployment tracker~\citep{protomotions}, trained with reinforcement learning and an adversarial motion prior on
BONES-SEED~\citep{bones2026seed} retargeted to the G1, and GMT~\citep{chen2025gmt}, which controls a 23-joint G1 and
receives the same reference without the wrist joints it lacks (Table~\ref{tab:trackers} compares the two). They come
from different groups, so where they agree, the verdict says something about the motion rather than about one
controller. A stratified subset of motions also goes through a second retargeter, GMR~\citep{araujo2025gmr}.

\subsection{The verdict}
\label{sec:verdict}
A motion fails when the robot's torso height departs from the reference's by more than 0.25\,m at any control step,
which is the termination rule of ProtoMotions' evaluator; we apply the same rule to GMT. With $z_n$ the height of the
simulated torso at control step $n$ and $z^{\mathrm{ref}}_n$ that of the reference,
\begin{equation}
  \mathrm{fail} \iff \max_{n}\,\big|\,z_n - z^{\mathrm{ref}}_n\,\big| > 0.25\,\mathrm{m}.
  \label{eq:verdict}
\end{equation}
The rule looks only at height, so part of the link between flight and failure is built into it. A body in free flight
for $L$ seconds that lands at its take-off height rises
\begin{equation}
  h(L)=\frac{gL^2}{8},\qquad h(0.45\,\mathrm s)\approx 0.25\,\mathrm m,
  \label{eq:ballistic}
\end{equation}
where $g=9.81$\,m/s$^2$. The G1 reference rises less than the generated body: PyRoki scales the root's height by 0.85
and shortens the legs' keypoints, and for motions whose generated pelvis rises 0.1\,m or more the G1 reference pelvis
rises \result{\nb{rev-rise-ratio}} times as much (median; quartiles \result{\nb{rev-rise-ratio-iqr}}). A robot that stays
on the ground therefore misses a real jump of about \result{\nb{rev-margin-flight}}\,s by the whole margin. This is why we also score falls (Section~\ref{sec:falls}). For ProtoMotions we read the verdict from the evaluator's
own check, and on every shard of up to 64 motions our per-motion verdicts reproduce the success rate it reports; on the
58 test motions shipped with the ProtoMotions tracker, it executes 57 and GMT 53. The rule measures whether the robot
follows the reference, not whether it falls (Figure~\ref{fig:verdict}), so we say that a robot cannot follow a motion.

\subsection{Metrics and intensity}
\label{sec:setup-metrics}
We compute eight per-motion metrics from the generated joints, with the per-frame physics labels of
\citet{ghorbani2026probing}: foot skating, the mean horizontal speed of feet in contact (m/s); penetration, the mean
depth of the lowest foot joint below the floor; foot height, its mean height; the airborne fraction, the share of
frames with every foot joint above its contact height and no knee, wrist or pelvis near the floor; the floating
fraction, the share of frames in airborne stretches of at least 0.2\,s whose centre of mass accelerates downwards at less
than 2\,m/s$^2$, where a real jump accelerates at 9.81\,m/s$^2$; the longest flight, the longest airborne stretch (s); XCoM
outside support, our balance metric, the fraction of supported frames whose extrapolated centre of
mass~\citep{hof2005condition} lies outside the support area; and jerk, the mean magnitude of the joint positions' third
time derivative. We also report two posture features of S$^3$~\citep{memmesheimer2026s3}, the trunk's largest lean from
vertical and pelvis lowering. Skating, penetration, foot height, the floating fraction and jerk measure the artefact
families that text-to-motion papers report, and we call them the artefact metrics. They are our implementations on the
joints; PhysDiff measures penetration and floating on the body mesh, and we compute those versions too
(Section~\ref{sec:metrics}). The longest flight and the airborne fraction serve as controls.
\Appendix~\ref{app:definitions} gives every formula.

To separate what a motion asks for from how well it is generated, we describe its intensity with four descriptors:
the longest flight, the pelvis rise (peak pelvis height above its median, in metres), the root speed (mean horizontal
pelvis speed) and the joint speed (mean speed over all joints). A metric is useful beyond intensity only if it predicts
failure among motions that these descriptors make alike. We call a motion tamer than another when its descriptors are
lower; this describes what the motion does, not how well it answers its prompt (\Appendix~\ref{app:fidelity}).

\subsection{Controls and statistics}
\label{sec:stats}
Two further controls check the pipeline itself. Real motion capture shows whether real jumps of a given size fail as
often as generated ones: we use 194 clips of MoVi~\citep{ghorbani2021movi}, distributed in AMASS~\citep{mahmood2019amass}
as BMLmovi and prepared with HumanML3D's own processing, 130 of them with a flight of at least 0.2\,s. Injected artefacts
test whether the metrics and the robot respond together: to 100 motions that both trackers execute, stratified by
longest flight and generator, we add foot sliding (the body drifting at 0.10, 0.25 or 0.50\,m/s without stepping), a
lift (2, 5 or 10\,cm) or jitter (Gaussian noise of 1, 2 or 5\,mm on every joint), doses within the range the generators
themselves produce.

We score how well a metric $s$ predicts failure by the AUROC, the probability that a failed motion has a larger value
than an executed one, ties counted as half. For a partition of the motions into groups $b$, with $F_b$ the failed and
$E_b$ the executed motions of group $b$,
\begin{equation}
  A=\frac{\sum_b\sum_{i\in F_b}\sum_{j\in E_b}\big([\,s_i>s_j\,]+\tfrac12[\,s_i=s_j\,]\big)}{\sum_b |F_b|\,|E_b|}.
  \label{eq:auroc}
\end{equation}
One group gives the pooled AUROC, prompts as groups give it within prompts, and bands of longest flight (under 0.2\,s,
0.2 to 0.3\,s, 0.3 to 0.4\,s, and 0.4\,s or more) give it within flight bands. Flight bands are our primary adjustment
throughout: the within-band AUROC, the standardised success rates and the generator comparisons all use them, while
deciles of a failure risk from the four descriptors and the subset of flights that rise like real jumps
(\Appendix~\ref{app:ballistic}) serve as sensitivity checks. The gain beyond intensity of a metric $s$ adjusts for all
four descriptors $\mathbf d$ at once,
\begin{equation}
  \Delta_s=A_{\mathrm{cv}}(\mathbf d,s)-A_{\mathrm{cv}}(\mathbf d),
  \label{eq:gain}
\end{equation}
where $A_{\mathrm{cv}}$ is the AUROC of the out-of-fold predictions of a logistic regression, with whole prompts held out
(5 folds, 5 repeats). Generator $g$'s standardised success rate is $\tilde r_g=\sum_b w_b\,r_{g,b}$, where $r_{g,b}$ is its
success rate in flight band $b$ and $w_b$ the share of the prompt set's motions in that band. Tracker agreement is
Cohen's kappa. Samples of one prompt are not independent, so every 95\% interval resamples prompts, except for the
injected artefacts, where it resamples the 100 source motions.

\section{Results}
\label{sec:results}

\subsection{The two trackers agree}
\label{sec:agree}
The two trackers reach the same verdict on most motions. They were trained by different groups on different data, so
this suggests that a verdict depends mainly on the motion and on limits the two controllers share; both still follow
the same reference on the same robot under the same criterion. ProtoMotions and GMT agree on \result{\nb{agree-pct}} of
the \result{\nb{n-motions}} motions, with Cohen's kappa \result{\nb{kappa-all}} (\result{\nb{kappa-cells}} per generator
and prompt set; Figure~\ref{fig:trackers}), \result{\nb{kappa-bands}} within single bands of longest flight and
\result{\nb{rev-kappa-rise-range}} within quartiles of pelvis rise. Neither is systematically more lenient: each
generator's success rates under the two differ by at most \result{\nb{cell-tracker-diff-max}} percentage points
(hereafter points), and they order \result{\nb{pairs-same-order}} of the \result{\nb{n-pairs}} generator pairs the same
way. A second retargeter, GMR, changes few verdicts on a stratified subset (agreement \result{\nb{ret-agree-range}}),
mostly among long flights, which fail far more often after either retargeter (\Appendix~\ref{app:pipeline}).

\ifcgf\else\begin{figure}[t]
  \centering
  \includegraphics[width=\linewidth]{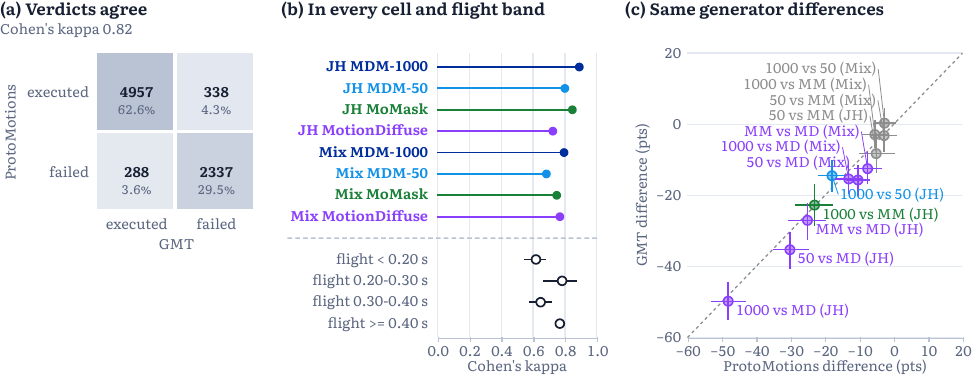}
  \caption{The two trackers agree. (a)~Verdicts of ProtoMotions and GMT on the same motions. (b)~Cohen's kappa per
  prompt set (JH: jump-heavy; Mix: mixed) and generator; below the dashed line, within bands of longest flight
  over all generated motions (95\% intervals resampling prompts), so the agreement is not only on flight. (c)~Difference in success rate for each pair of
  generators under the two trackers (first minus second, on the same prompts, 95\% intervals resampling prompts);
  dashed: equal difference. Colour indicates the generator with the higher success rate where the interval excludes zero; grey where
  it does not. Labels: 50 and 1000, MDM-50 and MDM-1000; MM, MoMask; MD, MotionDiffuse. \nb{n-motions} motions.}
  \label{fig:trackers}
\end{figure}
\fi

\subsection{Failure follows intensity}
\label{sec:intensity}
Whether a motion is executed depends mostly on how intense it is. The longest flight alone separates failed from
executed motions with an AUROC of \result{\nb{flight-pooled-pm}} under ProtoMotions and \result{\nb{flight-pooled-gmt}} under GMT.
Among motions that answer the same prompt it is still \result{\nb{flight-prompt-pm}} and \result{\nb{flight-prompt-gmt}}, so the
effect is not only that some prompts ask for harder motions than others. Pooled over the \result{\nb{n-generators}}
generators, the success rate under ProtoMotions and GMT is \result{\nb{gen-lt02-pm}} and \result{\nb{gen-lt02-gmt}} for motions whose
flights are shorter than 0.2\,s, \result{\nb{gen-02to03-pm}} and \result{\nb{gen-02to03-gmt}} for 0.2 to 0.3\,s, \result{\nb{gen-03to04-pm}} and
\result{\nb{gen-03to04-gmt}} for 0.3 to 0.4\,s, and \result{\nb{gen-ge04-pm}} and \result{\nb{gen-ge04-gmt}} for 0.4\,s or more
(Figure~\ref{fig:flight}). Mean foot height, which also grows with jumping, separates them as well
(\result{\nb{footheight-pooled-pm}} and \result{\nb{footheight-pooled-gmt}}). Part of this drop is in the verdict itself: a robot that
stays on the ground ends up 0.25\,m below a reference whose flight lasts about \result{\nb{rev-margin-flight}}\,s (Equation~\ref{eq:ballistic} and below it), so a
long flight fails the rule unless the robot jumps as high. These controllers do not reproduce flight: at the first
crossing of the rule the robot is below the reference in \result{\nb{rs-trip-below-gmt}} GMT failures, and at the end of
\result{\nb{rs-end-below-pm}} ProtoMotions failures, and among GMT's executed motions with flights of 0.4\,s or more the
simulated torso rises \result{\nb{rs-rise-exec-gmt-ge04}}\,cm (median) while the reference torso rises
\result{\nb{rs-refrise-exec-gmt-ge04}}\,cm (\Appendix~\ref{app:robotside}). For long flights the verdict therefore turns on
whether the reference torso rises, not on whether the robot can jump. A whole-body measure supports this reading
(\Appendix~\ref{app:robotside}). Scored under GMT over the whole motion, failures among flights under 0.2\,s miss their
joint targets by \result{\nb{wb-joint-fail-lt02}} degrees (median and quartiles), a breakdown of the whole motion, while
failures among flights of 0.4\,s or more miss them by \result{\nb{wb-joint-fail-ge04}}, closer to the
\result{\nb{wb-joint-exec-ge04}} of the band's executed motions. Figure~\ref{fig:rise} shows the drop on individual motions:
failures gather along the ballistic rise once flights exceed about 0.3\,s, while airborne stretches that barely rise
are mostly executed up to 0.7\,s, and the pelvis traces show both kinds of flight. Figure~\ref{fig:atlas}
(\Appendix~\ref{app:figures}) shows the same on the motions' poses.

How high a motion goes matters more than how long it flies. Pelvis rise alone separates failed from executed motions
with an AUROC of \result{\nb{rev-rise-pooled-pm}} under ProtoMotions and \result{\nb{rev-rise-pooled-gmt}} under GMT, and
still \result{\nb{rev-rise-band-pm}} and \result{\nb{rev-rise-band-gmt}} within flight bands. Root speed points the other
way within flight bands (\result{\nb{rev-rootspeed-band-pm}} and \result{\nb{rev-rootspeed-band-gmt}}): at a given flight,
motions that travel faster are executed more often. The intensity that drives failure is mostly vertical; we keep the
longest flight as the stratifier because it is what a generator's output shows most directly, and report pelvis rise
next to it.

\begin{widefigure}[t]
  \centering
  \includegraphics[width=\linewidth]{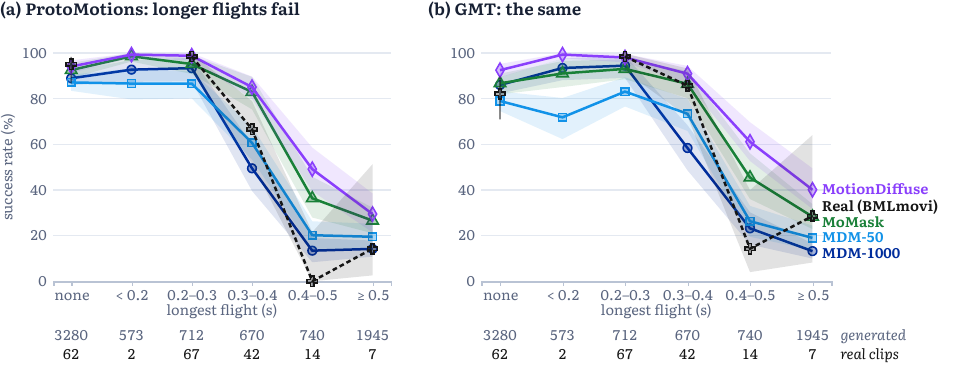}
  \caption{Success rate against the motion's longest flight, per generator and for real motion capture (black,
  dashed: 194 BMLmovi clips), under (a)~ProtoMotions and (b)~GMT (both prompt sets pooled; one marker per generator; shading: 95\% intervals,
  resampling prompts for generated motions and Wilson intervals for real clips; the real line breaks at the bin under
  0.2\,s, which holds 2 clips). Below: generated motions and real clips per flight bin; ``none'' is no airborne stretch,
  which the analyses' lowest band (under 0.2\,s) pools with the short flights. Motions without flight or with flights under 0.3\,s are
  mostly executed; from 0.3\,s on the rate falls for every generator and for real motion. \nb{n-motions} generated motions.}
  \label{fig:flight}
\end{widefigure}

Real human jumps of the same size fail too, which is consistent with a limit of the retargeting and control pipeline
rather than a defect of generated motion. In the real-motion control (\Appendix~\ref{app:real}), the BMLmovi clips follow the same curve as
generated motion (Figure~\ref{fig:flight}, black). Under ProtoMotions and GMT, \result{\nb{real-lt02-pm}} and \result{\nb{real-lt02-gmt}}
of the clips are executed when their flights are shorter than 0.2\,s and \result{\nb{real-02to03-range}} under both for flights
of 0.2 to 0.3\,s. For flights of 0.3 to 0.4\,s the figures are \result{\nb{real-03to04-pm}} and \result{\nb{real-03to04-gmt}}, against
\result{\nb{gen-03to04-pm}} and \result{\nb{gen-03to04-gmt}} for generated motion. For flights of 0.4\,s or more they are
\result{\nb{real-ge04-pm}} and \result{\nb{real-ge04-gmt}}, against \result{\nb{gen-ge04-pm}} and \result{\nb{gen-ge04-gmt}}. Only \result{\nb{real-n-ge04}} real
clips fly that long, so their intervals are wide (\result{\nb{real-ge04-ci-pm}} and \result{\nb{real-ge04-ci-gmt}}), but real jumps of
that length are executed no more often than generated ones, nor than generated flights that rise like real jumps
(\result{\nb{bal05-ge04-pm}} and \result{\nb{bal05-ge04-gmt}}; \Appendix~\ref{app:ballistic}). The longest flight also separates failed from executed
real clips, with an AUROC of \result{\nb{real-flight-auroc-pm}} under ProtoMotions and \result{\nb{real-flight-auroc-gmt}} under GMT. Since
the clips were chosen to over-represent jumps (130 of the 194 fly for at least 0.2\,s), we compare them band by band
rather than by their overall success rate. GMT was trained on AMASS, which includes BMLmovi, so some of these clips
may be in its training data; ProtoMotions was trained on BONES-SEED~\citep{bones2026seed} and shows the same drop.

\ifcgf\else\begin{figure}[t]
  \centering
  \includegraphics[width=\linewidth]{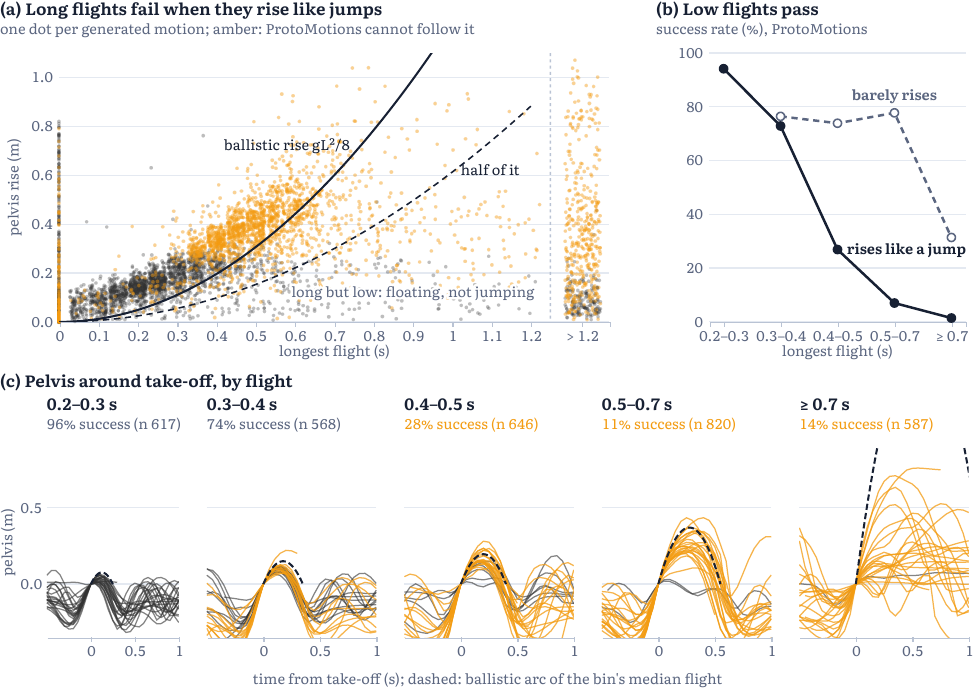}
  \caption{Long flights fail when they rise like jumps. (a)~Longest flight against pelvis rise (the peak pelvis height
  above its median) for every generated motion, amber where ProtoMotions cannot follow it; flights come in steps of
  0.05\,s and are spread within a step, and the 590 flights longer than 1.2\,s (up to 6\,s) are drawn in the column at the right. Solid: the ballistic rise $gL^2/8$ (Equation~\ref{eq:ballistic}); dashed: half of
  it, the cutoff of \Appendix~\ref{app:ballistic}. (b)~Success rate per bin of longest flight, for flights that rise at
  least half the ballistic rise (solid) and for those that rise less (dashed) (bins with at least 10 motions; 17 to 99 low flights per
  bin below 0.7\,s and 850 at 0.7\,s or more). (c)~Pelvis height around
  the take-off of the longest flight, relative to its height at take-off, for 24 jump-heavy motions drawn at random from
  each flight bin, with the ballistic arc of the bin's median flight (dashed); above each panel, the success rate over
  all of the bin's jump-heavy motions (amber below 50\%); traces and arcs that leave a panel are cut at its edge. \nb{n-motions} motions.}
  \label{fig:rise}
\end{figure}
\fi

\subsection{Artefact metrics add little beyond intensity}
\label{sec:metrics}

Once intensity is held fixed, most artefact metrics predict failure weakly or not at all (Figure~\ref{fig:gallery}\ifcgf\else{} in
\Appendix~\ref{app:figures}\fi{} shows three motions where the metrics and the robot disagree). Within bands of longest
flight (Figure~\ref{fig:metrics}), foot skating is close to chance (AUROC \result{\nb{skate-band}}), penetration is near
chance (\result{\nb{pen-band}}) and, pooled, points slightly the wrong way (\result{\nb{pen-pooled}}), and jerk is weak
(\result{\nb{jerk-band}}). Computed on the SMPL body mesh, as PhysDiff does~\citep{yuan2023physdiff}, penetration does
separate failures within flight bands (\result{\nb{mesh-pen-band-pm}} and \result{\nb{mesh-pen-band-gmt}}), but through
the fit: it measures how badly an SMPL body matches the generated joints, and with that fit error in the model it adds
nothing (\Appendix~\ref{app:pose}). The mesh version of floating behaves like foot height
(\result{\nb{mesh-float-band-pm}} and \result{\nb{mesh-float-band-gmt}}). Foot height keeps a within-band AUROC of \result{\nb{st-footheight-band-range}}, close to
balance's, but adds little to the intensity descriptors (below). The floating fraction points the wrong way (\result{\nb{floating-band}}, both intervals below 0.5): among motions with similar
flights, those that float more are executed slightly more often. This comes from airborne stretches that barely
rise, which a robot can follow without leaving the ground; among flights that rise like real jumps the floating
fraction is at chance (\Appendix~\ref{app:ballistic}). Skating shows how much the answer depends on what is matched: it separates failed from executed motions with an AUROC
of \result{\nb{skate-pooled}} pooled and \result{\nb{skate-prompt}} within prompts, \result{\nb{skate-band}} within flight
bands, and \result{\nb{st-skate-speed-range}} once root speed is held fixed as well, because faster motions skate more yet
fail less at a given flight. A published skating score gives the same answer: the foot skating ratio of GMD's
evaluation code~\citep{karunratanakul2023gmd}, with its thresholds, points the wrong way within flight bands (AUROC
\result{\nb{pp-gmd-band-pm}} and \result{\nb{pp-gmd-band-gmt}}) and gains at most \result{\nb{pp-gmd-gain-max}}. Within deciles of a risk score from all four descriptors it is
\result{\nb{st-skate-risk-range}}, and it adds nothing to the descriptors themselves (Figure~\ref{fig:metrics}b;
\Appendix~\ref{app:robust}). Figure~\ref{fig:confound} shows a weaker version of the flight effect for foot height: pooled,
it is higher for the motions that fail, but it rises with flight, and within one flight band the two verdicts overlap
more (AUROC \result{\nb{st-footheight-03to04-pm}} in that band against \result{\nb{footheight-pooled-pm}} pooled).

\begin{widefigure}[t]
  \centering
  \includegraphics[width=\linewidth]{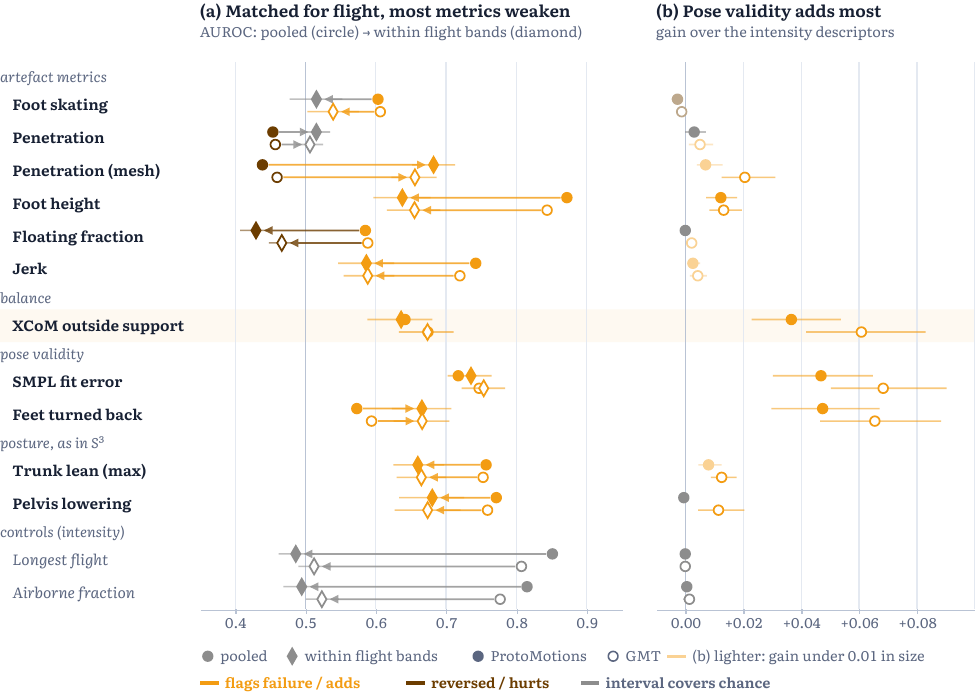}
  \caption{How well each metric predicts failure. Each row carries both trackers: ProtoMotions (filled) above GMT (open). (a)~AUROC pooled
  over all motions (circles), with an arrow to the AUROC within bands of longest flight (diamonds); 0.5 is chance.
  (b)~Gain in cross-validated AUROC when the metric is added to the four intensity descriptors. Thin lines: 95\% intervals
  resampling prompts (in (a), for the within-band AUROC). Amber where the metric flags failure or adds, brown where it points the other way, grey where the
  interval covers chance or zero. In (b), a lighter shade marks a gain whose interval excludes zero but whose size is below 0.01. Posture: two of the features of S$^3$. Pose validity: the SMPL fit error and the foot-direction score, negated so that larger means feet turned back (\Appendix~\ref{app:pose}). Penetration (mesh): PhysDiff's version, on the body mesh. Controls (grey): longest flight, one of the
  intensity descriptors, and the airborne fraction, which moves with it. \nb{n-motions} motions.}
  \label{fig:metrics}
\end{widefigure}

\begin{table}[t]
  \centering
  \caption{The artefact metrics and the balance metric at matched intensity. AUROC of each metric for the verdict
  within bands of longest flight (0.5 is chance), and gains over the four intensity descriptors: in cross-validated
  AUROC for the verdict (PM: ProtoMotions), and in rank correlation over gradient-boosted trees for GMT's whole-body
  measures among executed motions (root drift and joint error over the whole run). Intervals:
  Table~\ref{tab:metrics} and \Appendix~\ref{app:robotside}.}
  \label{tab:main}
  \footnotesize\setlength{\tabcolsep}{3pt}
  \resizebox{\columnwidth}{!}{
\begin{tabular}{lcccccc}
\toprule
 & \multicolumn{2}{c}{AUROC within band} & \multicolumn{2}{c}{Gain, verdict} & \multicolumn{2}{c}{Gain, GMT whole body} \\
\cmidrule(lr){2-3}\cmidrule(lr){4-5}\cmidrule(lr){6-7}
Metric & PM & GMT & PM & GMT & Drift & Joints \\
\midrule
Foot skating & $0.52$ & $0.54$ & $-0.003$ & $-0.001$ & $+0.011$ & $-0.001$ \\
Penetration & $0.52$ & $0.51$ & $+0.003$ & $+0.005$ & $+0.001$ & $+0.001$ \\
Foot height & $0.64$ & $0.66$ & $+0.012$ & $+0.013$ & $+0.001$ & $+0.011$ \\
Floating fraction & $0.43$ & $0.47$ & $+0.000$ & $+0.002$ & $-0.000$ & $-0.001$ \\
Jerk & $0.59$ & $0.59$ & $+0.003$ & $+0.004$ & $-0.001$ & $+0.032$ \\
XCoM outside support & $0.64$ & $0.67$ & $+0.037$ & $+0.061$ & -- & -- \\
\bottomrule
\end{tabular}
}
\end{table}

The cross-validated gain gives the same picture (Table~\ref{tab:main}). The four intensity descriptors alone reach an AUROC of
\result{\nb{intensity-auc-pm}} under ProtoMotions and \result{\nb{intensity-auc-gmt}} under GMT; adding any one of the
joint-based artefact metrics raises it by at most \result{\nb{art-gain-max}}, foot height's gain (the mesh version of
penetration gains \result{\nb{pose-meshpen-gain-gmt}} under GMT, all of it through the fit; \Appendix~\ref{app:pose}).
The balance metric, the fraction of supported
frames whose extrapolated centre of mass lies outside the support, adds the most. It gains \result{\nb{xcom-gain-pm}} and
\result{\nb{xcom-gain-gmt}}, the largest gain of the standard metrics in Figure~\ref{fig:metrics}, and reaches
\result{\nb{xcom-band}} within flight bands. Over gradient-boosted trees on the same descriptors, a more flexible
baseline, every gain about halves but the order stays: balance adds \result{\nb{st-xcom-gain-boost-pm}} and
\result{\nb{st-xcom-gain-boost-gmt}}, and no artefact metric more than \result{\nb{st-art-gain-max-boost}}
(\Appendix~\ref{app:robust}). Its signal for the verdict lies in short flights: it separates failed from executed motions
among flights under 0.3\,s (\result{\nb{st-xcom-lt02-range}} under 0.2\,s) but not among longer ones
(\result{\nb{st-xcom-ge04-range}} at 0.4\,s or more; Table~\ref{tab:bands}), where most failures lie and where it still
predicts falls (Section~\ref{sec:falls}). Two of the posture features of S$^3$, the
trunk's largest lean (its strongest predictor of falls) and pelvis lowering, predict about as well within flight bands
(\result{\nb{lean-band}} and \result{\nb{pelvis-band}}) and reach \result{\nb{lean-pooled}} and \result{\nb{pelvis-pooled}} pooled,
but each gains at most \result{\nb{posture-gain-max}} over the descriptors, so they add little beyond intensity.
Pelvis rise, one of the four descriptors, also rises when a body floats. Without it, foot height gains
\result{\nb{pp-nopelvis-foot-pm}} and \result{\nb{pp-nopelvis-foot-gmt}}, while skating, penetration, jerk and the
floating fraction gain at most \result{\nb{pp-nopelvis-other-max}} (\Appendix~\ref{app:robust}).

The height rule cannot see a robot that keeps its torso height but drifts away or loses the pose, the failures that
skating and jerk would be expected to cause. GMT's whole-body measures, root drift and joint error over the whole run
(\Appendix~\ref{app:robotside}), test this without a new threshold. Within flight bands, skating ranks with root drift
(Spearman \result{\nb{pp-wb-skate-drift-rho-all}} over all motions, \result{\nb{pp-wb-skate-drift-rho-exec}} among
those GMT executes), but most of this is intensity. A gradient-boosted model of the four descriptors reaches a rank
correlation of \result{\nb{pp-boost-drift-intensity-all}} with drift; adding skating raises it by
\result{\nb{pp-boost-skate-drift-gain-all}}, and by \result{\nb{pp-boost-skate-drift-gain-exec}} among executed
motions. For joint error among executed motions, jerk adds \result{\nb{pp-boost-jerk-joint-gain-exec}}, foot height
\result{\nb{pp-boost-foot-joint-gain-exec}}, and skating nothing (\result{\nb{pp-boost-skate-joint-gain-exec}}). A
linear model fits these outcomes poorly from the descriptors and credits the metrics with much larger gains
(\Appendix~\ref{app:robotside}). The artefact metrics thus carry a little information about how closely the robot
follows a motion, beyond intensity, and almost none about whether it fails.

Most of balance's gain, however, comes from motions whose joints do not form a valid human pose. In
\result{\nb{pose-n-back}} motions (\result{\nb{pose-back-pct}}) both feet point backwards relative to the trunk for more
than half the frames (Figure~\ref{fig:backfeet}); they fail \result{\nb{pose-back-fail-pm}} of the time under ProtoMotions and
\result{\nb{pose-back-fail-gmt}} under GMT, against \result{\nb{pose-other-fail-pm}} and \result{\nb{pose-other-fail-gmt}}
for the other motions. Two pose-validity scores capture this (\Appendix~\ref{app:pose}): a foot-direction score from the
generated joints alone, the cosine between each foot and the trunk's facing, and the error of the SMPL fit that the
pipeline makes from those joints. Each gains about as much as balance over the intensity descriptors (foot direction
\result{\nb{pose-foot-gain-pm}} and \result{\nb{pose-foot-gain-gmt}}, fit error \result{\nb{pose-fit-gain-pm}} and
\result{\nb{pose-fit-gain-gmt}}), the two largely overlap, and with both in the model balance adds only
\result{\nb{pose-xcom-over-pose-gain-pm}} and \result{\nb{pose-xcom-over-pose-gain-gmt}}. The foot-direction score needs
no fit, so the signal lies in the generated motion, and it marks a labelling defect rather than a hard move. Of the
\result{\nb{pose-n-back}} motions, \result{\nb{pp-swp-n}} are mirrored skeletons: the head, knees and toes all face against
the direction the hip labels give, so left and right are swapped, and for \result{\nb{pp-back-share-ge90}} of the
\result{\nb{pose-n-back}} both feet point backwards in at least 90\% of the frames. They occur with every generator and
prompt set (\result{\nb{pp-back-cell-range}} of motions). With left and right put back and the copies run through the
same pipeline, \result{\nb{pp-swp-rate-pm}} \result{\nb{pp-swp-rate-ci-pm}} execute under ProtoMotions and
\result{\nb{pp-swp-rate-gmt}} \result{\nb{pp-swp-rate-ci-gmt}} under GMT, against \result{\nb{pp-swp-orig-pm}} and
\result{\nb{pp-swp-orig-gmt}} before and \result{\nb{pp-swp-others-pm}} and \result{\nb{pp-swp-others-gmt}} for the other
motions with the same mix of flights; \result{\nb{pp-swp-f2e-pm}} and \result{\nb{pp-swp-f2e-gmt}} failures become
executions, and \result{\nb{pp-swp-e2f-pm}} and \result{\nb{pp-swp-e2f-gmt}} executions become failures
(\Appendix~\ref{app:pose}). The controllers can follow these motions; what they cannot follow is the twisted reference
that the pipeline builds from a mirrored skeleton.
\ifcgf\begin{widefigure}[t]
  \centering
  \includegraphics[width=\linewidth]{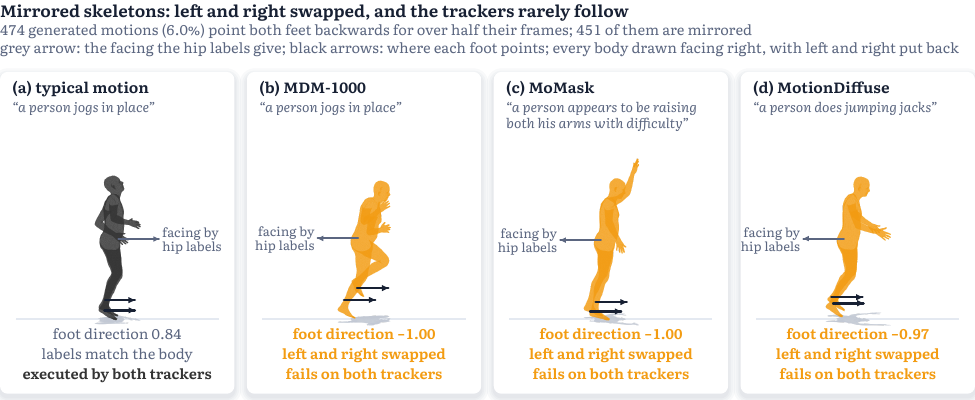}
  \caption{Generated motions whose feet point backwards relative to the trunk are mostly mirrored skeletons, with left
  and right swapped. Each body is seen side on, facing right. The grey arrow shows the facing the hip labels give.
  Each black arrow shows one foot's direction along the body's facing, with its length proportional to the cosine
  between the foot's horizontal ankle-to-toe direction and that facing. Mirrored bodies are drawn with left and right put back, since
  a body fitted to swapped labels twists to reach them. (a)~A typical executed motion; (b) to
  (d)~for three generators, the upright motion with the lowest foot-direction score among those both trackers fail
  (kneeling, crawling and sitting motions are left out, since their toes point back legitimately). Amber: the robot
  cannot follow the motion.}
  \label{fig:backfeet}
\end{widefigure}
\fi

Executability is nevertheless predictable at matched intensity, from features that text-to-motion papers do not
report. A predictor that adds 14 features to the descriptors, five of the metrics plus balance margins, posture,
landing speed, turning and contact statistics (\Appendix~\ref{app:definitions}; foot height and the airborne fraction are
not among them), raises the AUROC from \result{\nb{intensity-auc-pm}} to \result{\nb{all-auc-pm}} under
ProtoMotions and from \result{\nb{intensity-auc-gmt}} to \result{\nb{all-auc-gmt}} under GMT (gains \result{\nb{how-gain-pm}} and
\result{\nb{how-gain-gmt}}; \result{\nb{st-how-gain-boost-both}} over boosted trees). Over the descriptors and the balance
metric together (\result{\nb{intensity-xcom-auc-pm}} and \result{\nb{intensity-xcom-auc-gmt}}), the remaining features still
add \result{\nb{how-gain-xcom-pm}} and \result{\nb{how-gain-xcom-gmt}} (\result{\nb{st-how-xcom-gain-boost-both}} over boosted
trees). Beyond the two pose-validity scores they still add \result{\nb{pose-how-over-pose-gain-pm}} and
\result{\nb{pose-how-over-pose-gain-gmt}}, while the scores add \result{\nb{pose-pose-over-how-gain-pm}} and
\result{\nb{pose-pose-over-how-gain-gmt}} beyond them: these features already carry most of the pose signal, and some
beyond it.
Among motions with a flight of 0.2 to 0.4\,s, the strongest single feature is the trunk's mean lean
(\result{\nb{lean-mean-single-pm}} under ProtoMotions, \result{\nb{lean-mean-single-gmt}} under GMT), and under ProtoMotions
the landing speed ties it (\result{\nb{landing-single-pm}}; \result{\nb{landing-single-gmt}} under GMT). Lean describes how
the body moves rather than how far or how high it goes; landing speed, however, tracks pelvis rise (Spearman
\result{\nb{rev-landing-rise-rho}} among these \result{\nb{rev-landing-n}} motions), so it says little beyond vertical
intensity. These single-feature AUROCs ignore the feature's direction
(\Appendix~\ref{app:definitions}).

Injecting the artefacts into motions the robots execute tests the same question causally (Figure~\ref{fig:artefacts}
in \Appendix~\ref{app:survival}). To \result{\nb{art-n}} motions that both trackers execute we add foot sliding, a lift of
the body or joint noise, at three doses up to the \result{\nb{art-slide-pct}}th, \result{\nb{art-float-pct}}th and
\result{\nb{art-jitter-pct}}th percentiles of the generated motions' skating, foot height and jerk. Retargeting keeps
only \result{\nb{surv-jitter-robot}} of the added jerk, so the jitter barely reaches the controllers; the lift reaches
them mainly through the pipeline's height-based foot-contact labels; and sliding, \result{\nb{surv-slide-robot}} of which
reaches the G1 reference, changes GMT's success rate clearly only at the highest dose (\result{\nb{art-slide-gmt}} points),
where it also adds falls. Foot sliding, which the field works to remove, thus matters little to these controllers below
that dose.

\ifcgf\else\begin{figure}[t]
  \centering
  \includegraphics[width=\linewidth]{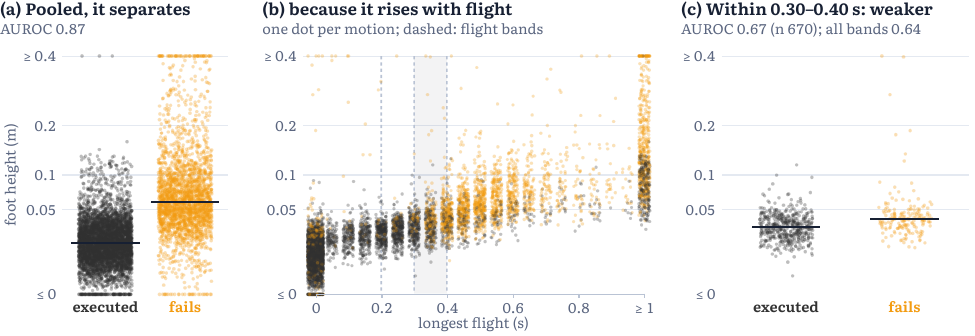}
  \caption{Foot height's association with failure weakens once flight is matched. (a)~Pooled over all generated motions, it is higher for
  the motions that fail (lines: medians). (b)~It rises with the longest flight, which drives failure (dashed: the flight
  bands of Figure~\ref{fig:metrics}). (c)~Within one band, 0.30 to 0.40\,s, the two verdicts overlap. One dot per
  motion, ProtoMotions verdicts; square-root scale, values above 0.4\,m drawn at 0.4\,m and values at or below 0\,m at 0\,m; in (b), flights of 1\,s or more drawn at 1\,s. \nb{n-motions} motions.}
  \label{fig:confound}
\end{figure}
\fi

\subsection{Falls, an outcome that does not require tracking the reference's height}
\label{sec:falls}
Because the verdict measures distance from the reference's torso height, part of the link between flight and failure
is built into it (Equation~\ref{eq:ballistic}). We therefore also ran GMT to the end of every motion and scored falls,
the torso below 0.45\,m while the reference torso stays above 0.55\,m. Run this way, the 0.25\,m rule reproduces GMT's
stored verdict on all \result{\nb{out-n}} motions. Falls occur in \result{\nb{out-fall-rate}} of motions and in
\result{\nb{out-fall-share}} of those that fail the rule, and a second criterion, a body part other than the feet touching
the ground for 0.1\,s or more, agrees with them on \result{\nb{out-contact-agree}} of motions. Falls are not independent
of the rule: timed by that first non-foot contact, only \result{\nb{rev-falls-contact-before-trip}} of the
\result{\nb{rs-falls-n}} falls begin at or before the rule's first crossing, so falls mostly record what the robot does
after it has lost the reference (\Appendix~\ref{app:robotside}). They depend on flight less than the rule does
(longest-flight AUROC \result{\nb{out-flight-fall}} against \result{\nb{out-flight-rule}}). Within flight bands the
balance metric predicts them (AUROC \result{\nb{out-xcom-fall-band}}, a gain of \result{\nb{out-xcom-fall-gain}} over the
four intensity descriptors) and still adds \result{\nb{pose-xcom-over-pose-gain-fall}} beyond pose validity, while the
artefact metrics stay at \result{\nb{out-others-fall-range}} and none gains more than \result{\nb{out-art-fall-gain-max}}
(\Appendix~\ref{app:metrics}). Other thresholds for the rule keep the order of these gains but not their sizes
(\Appendix~\ref{app:robotside}).

\subsection{Rankings and selection follow intensity}
\label{sec:taming}
\begin{widefigure}[t]
  \centering
  \includegraphics[width=\linewidth]{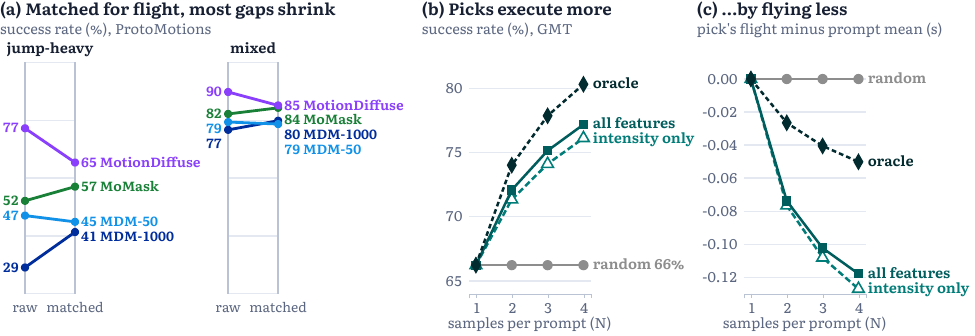}
  \caption{Rankings and selection follow intensity. (a)~Each generator's success rate under ProtoMotions, on the
  raw motions and standardised to the prompt set's mix of flight bands (intervals for the differences in the text).
  (b)~Best-of-$N$ under GMT against the number of samples per prompt: a random sample, the sample a predictor trained on
  ProtoMotions verdicts rates most executable (intensity descriptors only, or all features), and an oracle that picks
  an executed sample when there is one. (c)~The picked sample's longest flight minus the prompt's mean. Each point in
  (b) and (c) averages every subset of $N$ of the four samples of each prompt and generator; $N=4$ gives the numbers in
  the text. \nb{n-motions} motions.}
  \label{fig:taming}
\end{widefigure}

Because failure follows intensity, a generator can rank higher simply because it asks less of the robot. On the
jump-heavy prompts, MDM-1000 trails MDM-50: the difference is $-$\result{\nb{m1000-raw-pm}} points
\result{\nb{m1000-raw-ci-pm}} under ProtoMotions and $-$\result{\nb{m1000-raw-gmt}} \result{\nb{m1000-raw-ci-gmt}} under GMT. Its flights are longer: \result{\nb{m1000-long}} of its motions fly for 0.3\,s or more,
against \result{\nb{m50-long}} for MDM-50. Compared within flight bands and standardised to the prompt set's mix of flights, the
difference shrinks to \result{\nb{m1000-band-pm}} and \result{\nb{m1000-band-gmt}} points (Figure~\ref{fig:taming}a;
Table~\ref{tab:rates} in \Appendix~\ref{app:rates}). Flight length accounts for most of that gap under ProtoMotions and
all of it under GMT. If we drop the flights of 0.2\,s or more that do not rise like real jumps (\Appendix~\ref{app:ballistic}),
the remaining gap is \result{\nb{bal05-m1000-band-pm}} and \result{\nb{bal05-m1000-band-gmt}} points. Judged by falls
instead of the height rule, MDM-1000 does not trail MDM-50 even before matching (\result{\nb{rs-fall-gmt-m1000-raw}}
points under GMT) and leads it within flight bands (\result{\nb{rs-fall-gmt-m1000-band}}), so its deficit comes from
failures of the height rule that are not falls (\Appendix~\ref{app:robotside}).

Other differences partly survive matching. MotionDiffuse leads MDM-50 on the jump-heavy prompts by \result{\nb{md-vs50-raw-pm}}
points under ProtoMotions and \result{\nb{md-vs50-raw-gmt}} under GMT, and MDM-1000 by \result{\nb{md-vs1000-raw-pm}} and
\result{\nb{md-vs1000-raw-gmt}}. Within flight bands the leads shrink to \result{\nb{md-vs50-band-pm}} \result{\nb{md-vs50-band-ci-pm}} and \result{\nb{md-vs50-band-gmt}} \result{\nb{md-vs50-band-ci-gmt}}, and to
\result{\nb{md-vs1000-band-pm}} \result{\nb{md-vs1000-band-ci-pm}} and \result{\nb{md-vs1000-band-gmt}} \result{\nb{md-vs1000-band-ci-gmt}}, but stay clear of zero. So MotionDiffuse is more executable at
matched flight, and \result{\nb{md-explained-range}} of its lead comes from flying less (\result{\nb{md-long}} of its motions fly for
0.3\,s or more). MoMask's lead over MDM-50 does not come from flying less. Its flights are longer (\result{\nb{mm-long}} of its
motions fly for 0.3\,s or more, against \result{\nb{m50-long}}), yet it leads MDM-50 by \result{\nb{mm-vs50-raw-pm}} points under
ProtoMotions \result{\nb{mm-vs50-raw-ci-pm}} and \result{\nb{mm-vs50-raw-gmt}} under GMT \result{\nb{mm-vs50-raw-ci-gmt}}, and by
\result{\nb{mm-vs50-band-pm}} \result{\nb{mm-vs50-band-ci-pm}} and \result{\nb{mm-vs50-band-gmt}} \result{\nb{mm-vs50-band-ci-gmt}}
within flight bands. Many of MoMask's flights of 0.2\,s or more rise less than half as much as a jump would
(\result{\nb{bal05-dropped-MoMask}} of them; \Appendix~\ref{app:ballistic}); without these motions, its lead is \result{\nb{bal05-mm-vs50-raw-pm}} and
\result{\nb{bal05-mm-vs50-raw-gmt}} points, and \result{\nb{bal05-mm-vs50-band-pm}} and \result{\nb{bal05-mm-vs50-band-gmt}} within
flight bands. MoMask is more executable at matched flight. Whether it is more executable at matched intensity depends
on the adjustment. Within deciles of a cross-validated failure risk from all four descriptors, MotionDiffuse's leads
shrink to \result{\nb{st-md-lead-risk-range}} points and MoMask's over MDM-50 to \result{\nb{st-mm-vs50-risk-pm}} and
\result{\nb{st-mm-vs50-risk-gmt}}, both intervals covering zero; with a boosted-tree risk MoMask's lead is
\result{\nb{st-mm-vs50-riskb-pm}} and \result{\nb{st-mm-vs50-riskb-gmt}} (\Appendix~\ref{app:robust}). The order of
the four generators changes little: Kendall's tau between the raw and the standardised order is
\result{\nb{pp-tau-range}} across prompt sets and trackers, only the two MDM configurations swap, and MotionDiffuse and
MoMask lead in every case.

Ranking the generators by a metric's mean value orders most generator pairs as the trackers do
(\result{\nb{metric-order-range}} of the \result{\nb{n-pairs}} pairs, depending on the metric; penetration \result{\nb{pen-order-range}}). Given the within-band results above, this agreement says little: at the level of
generators, a metric that follows intensity orders them like the robot does.

Selecting samples shows the same effect. For each prompt and generator, we keep the sample that a predictor trained on
ProtoMotions verdicts (prompts held out) rates most executable. This raises the success rate from
\result{\nb{bon-random-pm}} for a random sample to \result{\nb{bon-pick-pm}} under ProtoMotions, and from \result{\nb{bon-random-gmt}} to
\result{\nb{bon-pick-gmt}} under GMT, whose verdicts the predictor never saw; picking any executed sample, when there is one,
would reach \result{\nb{bon-oracle-pm}} and \result{\nb{bon-oracle-gmt}}. A predictor given only the four intensity descriptors, which
in effect keeps the sample that asks least of the robot, gets nearly all of the gain: \result{\nb{bon-ipick-pm}} and \result{\nb{bon-ipick-gmt}}, or
\result{\nb{bon-share-pm}} and \result{\nb{bon-share-gmt}} points. Its picks fly \result{\nb{bon-ishift}}\,s shorter than the mean longest flight of the prompt's four samples,
and those of the full predictor \result{\nb{bon-ashift}}\,s shorter. Both gains grow with the number of samples
(Figure~\ref{fig:taming}b and~c), and so does the shortening: even the oracle's pick flies shorter than the prompt's mean,
and the predictors' picks shorter still. Judged by GMT's falls instead of the verdict, selection behaves the same way:
a selector trained on falls raises the no-fall rate from \result{\nb{bonfall-random}}\% to \result{\nb{bonfall-pick}}\% (an
oracle reaches \result{\nb{bonfall-oracle}}\%), and one given only the four descriptors reaches
\result{\nb{bonfall-ipick}}\%, a gain of \result{\nb{bonfall-igain}} points against the full selector's
\result{\nb{bonfall-gain}}.

The intensity-only picks do not answer their prompts measurably worse (\Appendix~\ref{app:fidelity}). Scored with the
HumanML3D text-motion evaluator on the mixed set's \result{\nb{fid-n}} test captions, they change R-precision at 3 by
\result{\nb{fid-inte-r3-50}}, \result{\nb{fid-inte-r3-1000}} and \result{\nb{fid-inte-r3-mm}} for MDM-50, MDM-1000 and
MoMask, and on the jump-heavy set every interval covers zero, although the motion-caption distance grows by
\result{\nb{fjh-int-mm-range}}. R-precision cannot tell a smaller jump from a larger one, though: on jump prompts the
intensity-only pick lowers the share of picks that still contain a real flight by \result{\nb{fjh-flight-inte-diff-50}}
and \result{\nb{fjh-flight-inte-diff-1000}} points for MDM-50 and MDM-1000. A ranking or a selection gain therefore says
as much about the mix of intensities as about the generator, which is why we report the success rate per intensity
band.

\section{Discussion}
\label{sec:discussion}

\paragraph{Recommendations.}
For work that sends generated motion to a robot, our results suggest four changes in how motion is evaluated.
First, report the success rate per intensity band, at least by longest flight, next to any overall rate: an overall rate
mixes how well a generator performs with how much it asks of the robot (Section~\ref{sec:taming}). Second, do not read
the artefact metrics as proxies for executability. Once intensity is accounted for they add little: within flight bands
skating and joint-based penetration are near chance and floating points the wrong way, foot height and jerk carry some
signal, and added to the intensity descriptors none of the joint-based metrics raises the AUROC by more than \result{\nb{art-gain-max}} under the 0.25\,m rule
(\result{\nb{st-art-gain-max-boost}} over boosted trees; Section~\ref{sec:metrics}) or by more than
\result{\nb{rs-fall-gmt-art-gain-max}} for falls (Section~\ref{sec:falls}). Lower artefact scores among existing samples therefore do not
tell which samples are easier to execute; we did not test whether a generator trained to lower them becomes easier to
execute. For how closely an executed motion is followed, skating and jerk carry a little signal beyond intensity
(Section~\ref{sec:metrics}). Third, where a kinematic proxy is needed, first check that the pose is valid. Motions
whose feet point backwards relative to the trunk fail far more often (\result{\nb{pose-back-fail-pm}} and
\result{\nb{pose-back-fail-gmt}} for the clearest cases); most are skeletons with left and right swapped, which a
foot-direction check finds and a relabelling repairs. A foot-direction score or the error of an SMPL fit carries
most of what balance adds to intensity (Section~\ref{sec:metrics}). Beyond that check, build the proxy on how the body
moves, such as trunk lean, and, for falls, on balance. Among motions with a flight of 0.2 to 0.4\,s,
mean trunk lean is the strongest single predictor under both trackers (\result{\nb{lean-mean-single-pm}} and
\result{\nb{lean-mean-single-gmt}}).
Together with balance and the other features of how the body moves, it adds \result{\nb{how-gain-both}} to the AUROC of
the intensity descriptors (ProtoMotions and GMT), and \result{\nb{pose-how-over-pose-gain-pm}} and
\result{\nb{pose-how-over-pose-gain-gmt}} beyond the pose-validity scores (Section~\ref{sec:metrics}); over boosted trees
the gains over the descriptors are about half as large (\result{\nb{st-how-gain-boost-both}}). Fourth, check a ranking of generators with a second tracker and a second outcome before trusting it. Our two trackers
agree on most motions and generator pairs (Section~\ref{sec:agree}), but that need not hold for other controllers, and
the outcome can reorder generators: judged by falls at matched flight, MDM-1000 is more robust than MDM-50
(\result{\nb{rs-fall-gmt-m1000-band}} points), although it trails under the height rule (Section~\ref{sec:taming}). A
second tracker costs little:
in our runs GMT took about a minute per batch of 64 motions, against about an hour for retargeting.

\paragraph{Training on the verdict.}
The first recommendation matters most when the verdict is used to train a generator. In a small experiment
(\Appendix~\ref{app:dpo}), we fine-tuned MDM-50 with Diffusion-DPO~\citep{wallace2024diffusiondpo} on pairs of its own
motions for the same prompt, preferring the motion that ProtoMotions executes over the one it does not. On
\result{\nb{dpo-n-prompts}} jump-heavy prompts that no pair came from, the overall success rate rises by
\result{\nb{dpo-raw-pm}} points under ProtoMotions and by \result{\nb{dpo-raw-gmt}} under GMT, whose verdicts played no
part in training. The fine-tuned model also flies less: \result{\nb{dpo-long-tuned}} of its motions fly for 0.4\,s or
more, against \result{\nb{dpo-long-base}} before fine-tuning. Standardised to the base model's mix of flight bands, both
gains turn negative, \result{\nb{dpo-band-pm}} and \result{\nb{dpo-band-gmt}} points. On these prompts the whole gain is
explained by motion that asks less of the robot: at matched flight the fine-tuned model executes no more often than
the model it started from, and under ProtoMotions less often.

\paragraph{Limitations.}
We use one robot, the Unitree G1, and two pretrained trackers in simulation; we did not
run motions on hardware, so the verdicts say what the controllers can follow in MuJoCo, not what a physical robot
survives. Every motion is retargeted with PyRoki, and only a subset also with GMR, so a retargeter that fails
differently could shift individual verdicts. The verdict is binary and measures torso-height tracking, with the threshold of one
tracker's evaluator; other thresholds keep the order of the gains but not their sizes (\Appendix~\ref{app:robotside}).
Falls and a whole-body measure (root drift and joint error over the whole motion) are scored for GMT alone. Falls
mostly follow a failure of the height rule, and the whole-body measure shows that many long-flight failures keep the
body's pose (\Appendix~\ref{app:robotside}). The whole-body measure is a second outcome for GMT only, and we did not
score it on the injected artefacts, so the sliding injection, a horizontal artefact, is judged only by its effect on
torso height. Neither
controller reproduces flight in our runs, so the long-flight failures show what these controllers do with these
references, not what a G1 can do; a third controller with different strengths, such as SONIC~\citep{luo2026sonic},
could move the point where long flights start to fail. The generators are four
configurations of three model families trained on HumanML3D, sampled
with one seed each, for English prompts in HumanML3D's style. The metrics come from one implementation of per-frame
physics labels, with its thresholds; one published skating score, GMD's, gives the same answer. The real-motion control uses one capture dataset, BMLmovi, whose clips AMASS's
licence does not let us redistribute. Finally, we describe intensity with four descriptors. Intensity they do not capture remains
in every comparison ``at matched intensity'', so a gain beyond intensity, including those of pose validity, balance and trunk
lean, may partly be intensity the descriptors miss.

\paragraph{Conclusion.}
We asked whether the metrics that judge text-to-motion generators predict whether a simulated humanoid can execute
their output. On a Unitree G1 with two tracking controllers that largely agree and do not follow long, high flights,
execution depends mostly on how intense a motion is, above all how high it rises. The standard artefact metrics add
little once intensity is held fixed, for the verdict, and only a little for how closely the robot follows a motion. What remains is mostly pose validity, which a foot-direction check or an SMPL fit
captures; most of it is left and right swapped in the generators' output, and putting them back restores execution.
Balance adds little beyond it except for falls. Rankings, selection and fine-tuning on the verdict
inherit the dependence on intensity. For work that sends generated motion to robots, this argues for reporting success
per intensity band, for checking pose validity first, and for not reading lower artefact scores as evidence that a motion
is easier to execute.

\bibliographystyle{eg-alpha-doi}
\bibliography{references}

\clearpage\onecolumn
\begin{center}{\Large\bfseries Supplementary material}\\[4pt]
{\large Plausible Is Not Executable: What Text-to-Motion Metrics Miss on a Simulated Humanoid Robot}\end{center}
\setcounter{section}{0}\setcounter{figure}{0}\setcounter{table}{0}\setcounter{equation}{0}
\renewcommand{\thesection}{S\arabic{section}}\renewcommand{\thefigure}{S\arabic{figure}}
\renewcommand{\thetable}{S\arabic{table}}\renewcommand{\theequation}{S\arabic{equation}}
\section{Figures moved from the main paper}
\label{app:moved}
\begin{figure}[t]
  \centering
  \includegraphics[width=\linewidth]{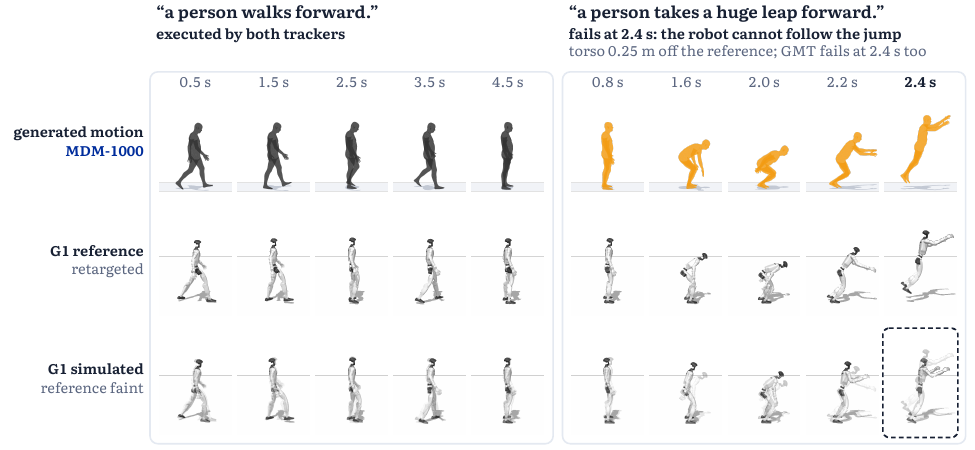}
  \caption{A generated motion can look plausible and still be one the robot cannot follow. Two motions of MDM-1000 (MDM with
  1000 sampling steps) on the Unitree G1; rows: the generated motion, its G1 reference after retargeting, and the G1 simulated by the
  ProtoMotions tracker with the reference drawn faintly. The walk is executed by both trackers; the leap, drawn in amber,
  is not. It is a single jump of real height (a flight of 0.75\,s, with the pelvis rising nearly as much as a ballistic
  flight of that length would). At take-off the simulated robot stays on the ground while the reference rises (dashed
  frame), and the episode ends at 2.4\,s: the robot cannot follow the motion.}
  \label{fig:teaser}
\end{figure}

\begin{figure}[t]
  \centering
  \includegraphics[width=\linewidth]{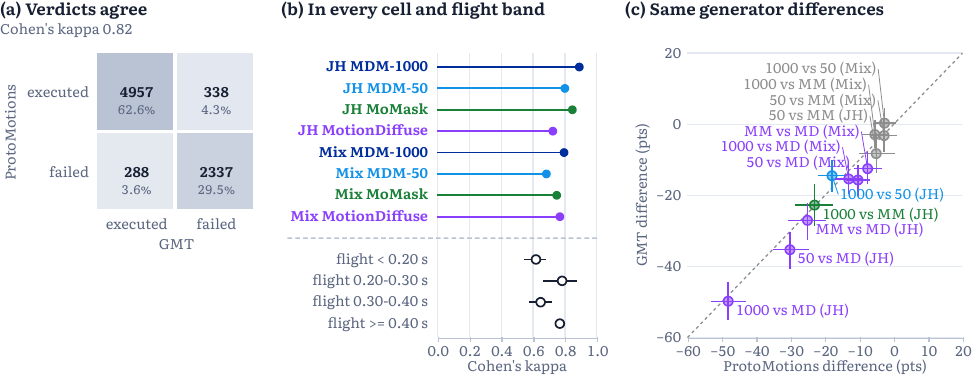}
  \caption{The two trackers agree. (a)~Verdicts of ProtoMotions and GMT on the same motions. (b)~Cohen's kappa per
  prompt set (JH: jump-heavy; Mix: mixed) and generator; below the dashed line, within bands of longest flight
  over all generated motions (95\% intervals resampling prompts), so the agreement is not only on flight. (c)~Difference in success rate for each pair of
  generators under the two trackers (first minus second, on the same prompts, 95\% intervals resampling prompts);
  dashed: equal difference. Colour indicates the generator with the higher success rate where the interval excludes zero; grey where
  it does not. Labels: 50 and 1000, MDM-50 and MDM-1000; MM, MoMask; MD, MotionDiffuse. \nb{n-motions} motions.}
  \label{fig:trackers}
\end{figure}

\begin{figure}[t]
  \centering
  \includegraphics[width=\linewidth]{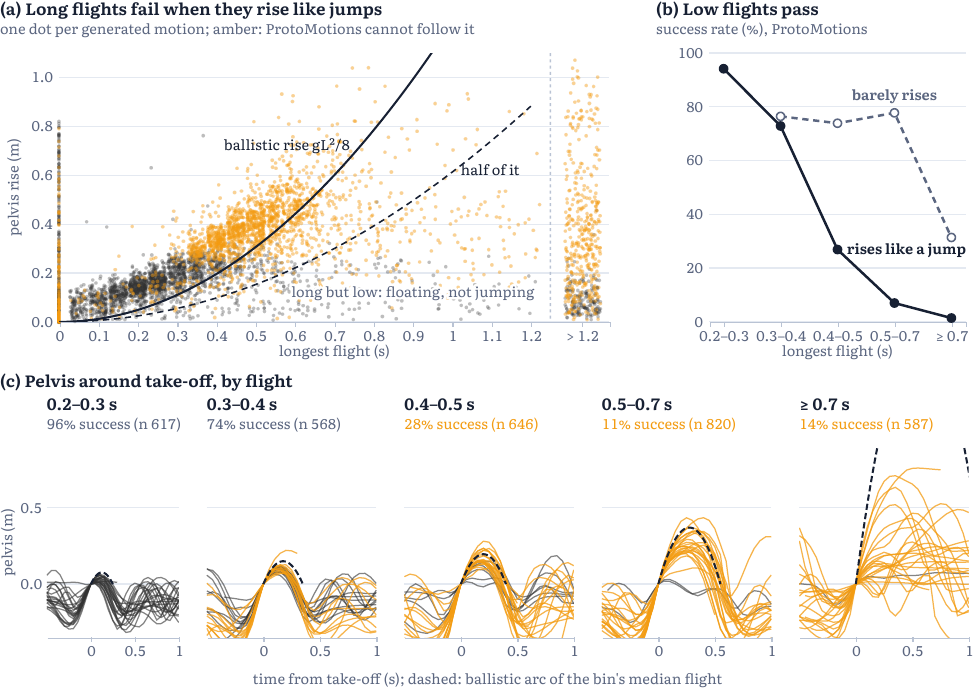}
  \caption{Long flights fail when they rise like jumps. (a)~Longest flight against pelvis rise (the peak pelvis height
  above its median) for every generated motion, amber where ProtoMotions cannot follow it; flights come in steps of
  0.05\,s and are spread within a step, and the 590 flights longer than 1.2\,s (up to 6\,s) are drawn in the column at the right. Solid: the ballistic rise $gL^2/8$ (Equation~\ref{eq:ballistic}); dashed: half of
  it, the cutoff of \Appendix~\ref{app:ballistic}. (b)~Success rate per bin of longest flight, for flights that rise at
  least half the ballistic rise (solid) and for those that rise less (dashed) (bins with at least 10 motions; 17 to 99 low flights per
  bin below 0.7\,s and 850 at 0.7\,s or more). (c)~Pelvis height around
  the take-off of the longest flight, relative to its height at take-off, for 24 jump-heavy motions drawn at random from
  each flight bin, with the ballistic arc of the bin's median flight (dashed); above each panel, the success rate over
  all of the bin's jump-heavy motions (amber below 50\%); traces and arcs that leave a panel are cut at its edge. \nb{n-motions} motions.}
  \label{fig:rise}
\end{figure}

\begin{figure}[t]
  \centering
  \includegraphics[width=\linewidth]{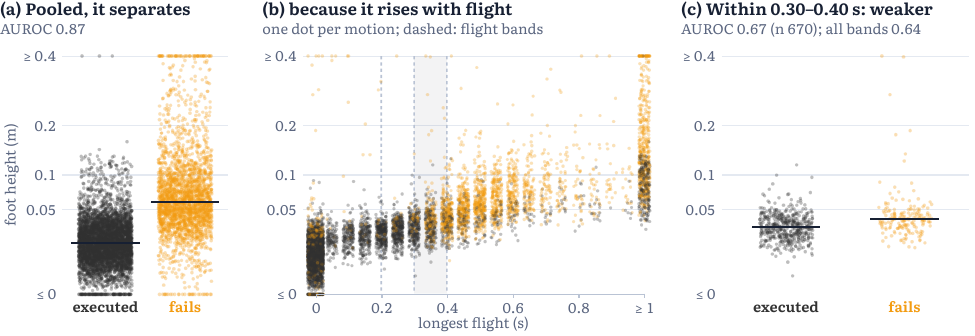}
  \caption{Foot height's association with failure weakens once flight is matched. (a)~Pooled over all generated motions, it is higher for
  the motions that fail (lines: medians). (b)~It rises with the longest flight, which drives failure (dashed: the flight
  bands of Figure~\ref{fig:metrics}). (c)~Within one band, 0.30 to 0.40\,s, the two verdicts overlap. One dot per
  motion, ProtoMotions verdicts; square-root scale, values above 0.4\,m drawn at 0.4\,m and values at or below 0\,m at 0\,m; in (b), flights of 1\,s or more drawn at 1\,s. \nb{n-motions} motions.}
  \label{fig:confound}
\end{figure}

\clearpage

\section{Pipeline details}
\label{app:pipeline}

\paragraph{SMPL fit.} 
The fit uses MDM's SMPLify-3D fitter on the 22 HumanML3D joints, with the neutral SMPL body and 150 iterations per
motion. We replaced the fitter's body model by a forward pass that computes the joints only; it gives the same fitted
parameters as the full model, bit for bit, at a fraction of the cost. We keep the global rotation of every body joint
in every frame, which is what the keypoint step needs.

\paragraph{Keypoints, contacts and retargeting.} 
HumanML3D's joints are y-up; the robot tools are z-up. We change axes with a proper rotation (no reflection) and apply
SMPL's frame convention for ProtoMotions' models, then call ProtoMotions' keypoint extraction for SMPL skeletons, which
flattens the feet and adds auxiliary points. Foot contacts come from the same keypoints. PyRoki then solves for the
G1's root pose and 29 joint angles at 20\,fps over the 120 frames; the solve is deterministic, so a motion always gets
the same reference. ProtoMotions' own scripts convert the result into its motion-library format.

\paragraph{Trackers.} 
The ProtoMotions tracker runs with its own evaluator in MuJoCo, one environment at a time, with the episode cap of its
configuration (600 control steps, 12\,s). GMT runs on the same motion library: its 23 joints take the G1 reference's
angles by name, the wrists are dropped, and the root keeps its pose. Both start from the reference's first frame. The
verdict rule (Section~\ref{sec:verdict}) is applied to both at every control step.

\paragraph{Checks.} 
For every shard of up to 64 motions, the share of motions that our per-motion export marks as executed must equal the
success rate printed by ProtoMotions' evaluator; a shard that does not match is flagged and rerun. Two corrections came
from this check while the pipeline was built: an episode that ends before the motion does is a failure even though it
is shorter than the 12\,s cap, and so
is one that ends only a few control steps before the motion does (an earlier tolerance of 0.1\,s missed such a case),
which is why the rule allows 1.5 control steps.

\paragraph{The second retargeter.} 
GMR~\citep{araujo2025gmr} takes the position and orientation of 14 body joints per frame (pelvis, spine, hips, knees,
feet, shoulders, elbows and wrists). All are SMPL joints, so we pass the generated joints' positions and the SMPL fit's
rotations, turned to z-up with the same rotation as above, and use GMR's settings for SMPL-X bodies, which name the
same joints. The human height passed to it is the skeleton's standing height. A fresh solver is used for each motion, since
GMR warm-starts from the previous frame. Its output replaces PyRoki's, and everything after it is unchanged. On a first
shard of 40 motions, GMR and PyRoki gave the same verdict for \result{38} motions under ProtoMotions and \result{37}
under GMT.


\section{Definitions}
\label{app:definitions}

This appendix defines every per-frame label, per-motion metric, feature and statistic in the paper as our code
computes it. The per-frame labels follow the definitions of \citet{ghorbani2026probing} (the code we use is included in \codeloc); they
are restated here in full, so that no definition depends on that paper. Table~\ref{tab:defs} lists the per-motion
metrics and compares the three that share a name with a metric of PhysDiff~\citep{yuan2023physdiff}.

\paragraph{Joints, frames and floor.}
A motion has $T=120$ frames at $f=20$\,fps of the 22 HumanML3D joints $\mathbf p_{t,j}\in\mathbb R^3$, in metres with
$y$ up; $y_{t,j}$ is the height of joint $j$ and $\mathbf p^{h}_{t,j}=(x_{t,j},z_{t,j})$ its horizontal position. The
labels below use the pelvis (joint 0), the left and right hips (1, 2), knees (4, 5), ankles (7, 8) and toes (10, 11,
SMPL's foot joints at the base of the toes), the neck (12) and the wrists (20, 21); the centre of mass also uses the
joints of its segments, listed with it. The foot joints are
$\mathcal F=\{7,10,8,11\}$, and each has a contact height $h_k$: 0.12\,m for an ankle, 0.06\,m for a toe. The floor is
the plane $y=0$ of HumanML3D's frame, in which HumanML3D places the lowest joint of every training clip at height 0.
Generated joints are used as the generator's features decode them, with no new floor; each real clip gets its floor
at its own lowest joint, as in HumanML3D's processing. Every label is computed from these joints, before the SMPL fit
and retargeting.

\paragraph{Foot contact.}
Foot joint $k$ is in contact at frame $t$ when it has moved little since the previous frame and is low:
\begin{equation}
  c_{t,k}=\big[\,\|\mathbf p_{t,k}-\mathbf p_{t-1,k}\|^2<0.002\,\mathrm m^2\,\big]\wedge\big[\,y_{t,k}<h_k\,\big],
  \label{eq:contact}
\end{equation}
with the displacement of frame 1 reused at frame 0. The displacement test is HumanML3D's own foot-contact rule (the
squared 3D displacement per frame, with no height test); the height test is added to it. A foot joint that moves more
than $\sqrt{0.002}$\,m in one frame, 0.89\,m/s at 20\,fps, is never in contact.

\paragraph{Centre of mass.}
The centre of mass is $\mathbf r_t=\sum_s w_s\,(\mathbf p_{t,a_s}+\mathbf p_{t,b_s})/2$, the weighted mean of the
midpoints of 15 segments $(a_s,b_s)$, with standard segment mass fractions $w_s$ (they sum to 1): head and neck (joints 12 and 15) 0.081; pelvis (0 and 3) 0.142; thorax and abdomen (3 and 9) 0.355;
each upper arm (shoulder and elbow) 0.028; each forearm (elbow and wrist) 0.016; each hand (a point at the wrist)
0.006; each thigh (hip and knee) 0.100; each shank (knee and ankle) 0.0465; each foot (ankle and toe) 0.0145.

\paragraph{Support area and balance margins.}
At frame $t$, the support area $S_t$ is the convex hull of the horizontal positions of the foot joints in contact,
dilated by 0.04\,m, so that one joint in contact gives a disc and two give a capsule. When no foot joint is in contact,
$S_t$ and both margins of that frame are undefined. The signed margin $d(\mathbf q,S_t)$ of a horizontal point
$\mathbf q$ is its distance to the boundary of $S_t$ when it lies inside and minus its distance to $S_t$ when it lies
outside. The static balance margin is $b_t=d(\mathbf r^h_t,S_t)$. The extrapolated centre of mass (XCoM) of
\citet{hof2005condition} adds the horizontal velocity of the centre of mass, scaled by the eigenfrequency of an
inverted pendulum:
\begin{equation}
  \boldsymbol\xi_t=\mathbf r^h_t+\frac{\dot{\mathbf r}^h_t}{\omega_0},\qquad
  \omega_0=\sqrt{\frac{9.81\,\mathrm{m/s^2}}{\ell}},\qquad
  \ell=\max\big(\operatorname{median}_t\,r_{t,y},\;0.3\,\mathrm m\big),
  \label{eq:xcom}
\end{equation}
where $\dot{\mathbf r}_t$ is the central-difference velocity of the centre of mass (one-sided at the first and last
frames) and the median runs over the frames of the motion. Hof takes the pendulum length $\ell$ to be the leg length;
we take the median height of the centre of mass over the motion, with a floor of 0.3\,m. The XCoM margin is
$x_t=d(\boldsymbol\xi_t,S_t)$, negative when the XCoM lies outside the support area.

\paragraph{Airborne frames and flights.}
A frame is airborne when every foot joint is above its contact height and no pelvis, knee or wrist joint is within
0.15\,m of the floor:
\begin{equation}
  a_t=\big[\,y_{t,k}>h_k\ \ \forall k\in\mathcal F\,\big]\wedge\big[\,y_{t,j}>0.15\,\mathrm m\ \ \forall j\in\{0,4,5,20,21\}\,\big].
  \label{eq:airborne}
\end{equation}
The test uses heights only, so a sliding foot cannot make a frame airborne, and a body carried by a knee, a hand or the
pelvis (crawling, a cartwheel) is not in flight. An airborne frame has no foot joint in contact, so its margins are
undefined; a frame can also be neither airborne nor in contact, when a low foot joint moves fast. A flight is a maximal
run of consecutive airborne frames, and the longest flight is the number of frames in the longest run divided by 20
(seconds).

\paragraph{Flight gravity and floating.}
Over every flight of at least 4 frames (0.2\,s) we fit $r_{t,y}\approx c_0+c_1\tau+c_2\tau^2$ by least squares, with
$\tau$ the time since the flight began, and give each frame of the flight the value $\hat g=-2c_2$. A body in free
flight gives $\hat g=9.81$\,m/s$^2$, and one that hovers gives a value near 0. Frames of shorter flights and frames
that are not airborne have no value. A frame is floating when it is airborne and $\hat g<2$\,m/s$^2$; this includes a
negative $\hat g$, a centre of mass that accelerates upwards. A flight shorter than 0.2\,s is never floating.

\begin{table}[p]
  \centering
  \caption{The per-motion metrics, computed from the generated joints. Contact $c_{t,k}$, support area $S_t$, XCoM
  margin $x_t$, airborne frames $a_t$ and flight gravity $\hat g$ are defined in \Appendix~\ref{app:definitions}. Every
  metric is oriented so that a larger value should predict failure; pelvis lowering is negated for this reason. The
  last column gives the published definition of the metric with the same name and how ours differs; PhysDiff's
  definitions are those of its Appendix~A.}
  \label{tab:defs}
  \scriptsize\setlength{\tabcolsep}{3pt}\renewcommand{\arraystretch}{1.15}
  \begin{tabular}{@{}>{\raggedright\arraybackslash}p{0.09\linewidth}
                     >{\raggedright\arraybackslash}p{0.215\linewidth}
                     >{\raggedright\arraybackslash}p{0.045\linewidth}
                     >{\raggedright\arraybackslash}p{0.165\linewidth}
                     >{\raggedright\arraybackslash}p{0.135\linewidth}
                     >{\raggedright\arraybackslash}p{0.27\linewidth}@{}}
    \toprule
    Metric & Per-frame quantity & Units & Contact or threshold rule & Aggregation over frames & Published definition and difference \\
    \midrule
    Foot skating
      & Horizontal speed $\|\mathbf p^h_{t,k}-\mathbf p^h_{t-1,k}\|\,f$ of each foot joint in contact, averaged over the
        foot joints in contact at frame $t$
      & m/s
      & Contact by Eq.~\ref{eq:contact}: squared displacement under 0.002\,m$^2$ per frame and height under $h_k$
        (0.12\,m ankle, 0.06\,m toe), so a counted speed is below 0.89\,m/s
      & Mean over frames with at least one foot joint in contact; 0 if there is none
      & PhysDiff, Skate: average horizontal displacement of foot joints that touch the ground in two adjacent frames,
        in mm; the paper gives no contact rule. Ours tests contact at one frame, by displacement and height, reports a
        speed (1\,mm per frame is 0.02\,m/s at 20\,fps), and cannot count a foot that slides faster than 0.89\,m/s.
        Kimodo~\citep{rempe2026kimodo}: mean speed of the foot joints over frames where the model itself predicts
        static contact, in cm/s; ours computes contact from the joints. \\
    \addlinespace
    Penetration
      & Depth of the lowest foot joint below the floor, $\max(0,-\min_{k\in\mathcal F}y_{t,k})$
      & m
      & Floor $y=0$; no tolerance
      & Mean over all $T$ frames (a frame above the floor counts 0)
      & PhysDiff, Penetrate: distance between the ground and the lowest body-mesh vertex below it, with a tolerance
        of 5\,mm, in mm. Ours uses the four foot joints, which lie inside the body above its surface, instead of the
        mesh of the whole body, and no tolerance. \\
    \addlinespace
    Foot height
      & Height of the lowest foot joint, $\min_{k\in\mathcal F}y_{t,k}$, signed
      & m
      & Floor $y=0$; no tolerance
      & Mean over all $T$ frames
      & PhysDiff, Float: distance between the ground and the lowest body-mesh vertex above it, with a tolerance of
        5\,mm, in mm. Ours uses the four foot joints, no tolerance, and is signed: a frame below the floor lowers it.
        Neither definition, as stated, leaves out the frames of a jump. \\
    \addlinespace
    Airborne fraction
      & $a_t$ (Eq.~\ref{eq:airborne})
      & 1
      & Foot joints above $h_k$; pelvis, knees and wrists above 0.15\,m
      & Mean over all $T$ frames
      & No PhysDiff counterpart. \\
    \addlinespace
    Floating fraction
      & Airborne, in a flight of at least 4 frames, with $\hat g<2$\,m/s$^2$
      & 1
      & As airborne; quadratic fit of the centre-of-mass height over each flight of at least 0.2\,s
      & Mean over all $T$ frames
      & No PhysDiff counterpart: PhysDiff's Float measures height above the ground, this measures whether an unsupported
        body falls. \\
    \addlinespace
    Longest flight
      & Length of the longest run of airborne frames
      & s
      & As airborne
      & Longest run, in frames, divided by 20
      & No PhysDiff counterpart. \\
    \addlinespace
    XCoM outside support
      & $[\,x_t<0\,]$: the XCoM (Eq.~\ref{eq:xcom}) lies outside the support area
      & 1
      & Support area: convex hull of the foot joints in contact, dilated by 0.04\,m;
        $\omega_0=\sqrt{9.81/\ell}$, $\ell$ the median centre-of-mass height, at least 0.3\,m
      & Mean over frames with at least one foot joint in contact (airborne frames are left out); 0 if there is none
      & No PhysDiff counterpart. \\
    \addlinespace
    Jerk
      & $\|\Delta^3\mathbf p_{t,j}\|\,f^3$, the third forward difference of each joint's position
      & m/s$^3$
      & None
      & Mean over the $T-3$ differences and all 22 joints
      & No PhysDiff counterpart. \\
    \addlinespace
    Trunk lean (max)
      & Angle from vertical of the pelvis-to-neck vector $\mathbf p_{t,12}-\mathbf p_{t,0}$
      & deg.
      & None
      & Maximum over frames
      & Posture feature of S$^3$~\citep{memmesheimer2026s3}, computed by our code. \\
    \addlinespace
    Pelvis lowering
      & Pelvis height $y_{t,0}$
      & m
      & None
      & Minimum over frames, negated
      & Posture feature of S$^3$, computed by our code. \\
    \bottomrule
  \end{tabular}
\end{table}

\paragraph{Comparison with the published definitions.}
PhysDiff defines Penetrate, Float and Skate on the SMPL body (its Appendix~A): Penetrate and Float are the distances
between the ground and the lowest mesh vertex below and above it, with a tolerance of 5\,mm, and Skate is the average
horizontal displacement of the foot joints that touch the ground in two adjacent frames; all three are in mm, and
their sum is Phys-Err. The paper gives neither the contact rule for Skate nor how Penetrate and Float are averaged over
frames. Our three metrics differ from these in the points they use (four foot joints, not the mesh), in the tolerance
(none), in the contact rule (Equation~\ref{eq:contact}, at one frame) and in units, so their values cannot be compared with
PhysDiff's tables. Our analysis uses only how a metric orders motions (the AUROC), which a change of units, or any other
increasing rescaling, leaves unchanged. The point set, the tolerance and the contact rule can change that order, so we
do not claim that PhysDiff's own implementations would give the same AUROCs. Our floating fraction has no counterpart in
PhysDiff: it does not measure height above the ground but whether an unsupported body falls as a body in flight must.

\paragraph{Intensity descriptors.}
The four descriptors are the longest flight (s, above); the pelvis rise, $\max_t y_{t,0}-\operatorname{median}_t
y_{t,0}$ (m), the peak pelvis height above its median over the whole motion; the root speed, the mean over the $T-1$
frame steps of the horizontal pelvis speed $\|\mathbf p^h_{t+1,0}-\mathbf p^h_{t,0}\|\,f$ (m/s); and the joint speed,
the mean over the $T-1$ frame steps and all 22 joints of $\|\mathbf p_{t+1,j}-\mathbf p_{t,j}\|\,f$ (m/s).

\paragraph{Features of the full predictor.}
The full predictor of Section~\ref{sec:metrics} takes the four descriptors and 14 further features, 18
inputs in all. Five of the 14 are metrics of Table~\ref{tab:defs}: foot skating, penetration, XCoM outside support,
floating fraction and jerk. Foot height and the airborne fraction are not inputs, and the longest flight enters as a
descriptor. The other nine are:
\begin{itemize}
  \item \emph{Trunk lean, maximum and mean:} the angle from vertical of the pelvis-to-neck vector,
        $\arccos\big((\mathbf p_{t,12}-\mathbf p_{t,0})_y/\|\mathbf p_{t,12}-\mathbf p_{t,0}\|\big)$ in degrees, its maximum
        and its mean over the frames.
  \item \emph{Pelvis minimum:} $\min_t y_{t,0}$ (m). Pelvis lowering in Table~\ref{tab:defs} is its negative; the sign
        makes no difference to either predictor.
  \item \emph{Yaw rate:} the heading $\psi_t$ of the left-hip-minus-right-hip vector in the horizontal plane, unwrapped
        over time; the mean of $|\psi_{t+1}-\psi_t|\,f$ (rad/s).
  \item \emph{Contact switches:} the number of changes of the four contact flags $c_{t,k}$ between consecutive frames,
        summed over the four foot joints and divided by the duration $T/f$ (per second).
  \item \emph{Single support:} the fraction of frames in which exactly one side is in contact, a side being in contact
        when its ankle or its toe is.
  \item \emph{Mean balance margin:} the mean of the static margin $b_t$ over the frames where it is defined (m); 0 if it
        is defined on no frame.
  \item \emph{Minimum XCoM margin:} the minimum of $x_t$ over the frames where it is defined (m); 0 if it is defined on
        no frame.
  \item \emph{Landing speed:} the peak downward pelvis speed, $\max\big(0,\,-\min_t\,(y_{t+1,0}-y_{t,0})\,f\big)$ (m/s),
        taken over the whole motion, not only at landings.
\end{itemize}
The single-feature AUROCs quoted for motions with a flight of 0.2 to 0.4\,s are computed over those motions pooled, and
are direction-free: the larger of $A$ and $1-A$.

\paragraph{AUROC, pooled, within flight bands and within prompt.}
For a score $s$ (larger should mean failure), the AUROC over a set $P$ of pairs of a failed motion $i$ and an executed
motion $j$ is
\begin{equation}
  A=\frac{1}{|P|}\sum_{(i,j)\in P}\Big([\,s_i>s_j\,]+\tfrac12[\,s_i=s_j\,]\Big).
\end{equation}
Pooled, $P$ holds every such pair. Within flight bands, it holds only the pairs whose two motions fall in the same band
of longest flight $L$: $L<0.2$, $0.2\le L<0.3$, $0.3\le L<0.4$ and $L\ge0.4$\,s, that is 0 to 3, 4 or 5, 6 or 7, and 8
or more airborne frames in the longest flight. Within prompt, it holds only the pairs of motions that answer the same
prompt (same prompt set and text), from any generator. The bands, or the prompts, are combined by pooling their pairs,
not by averaging their AUROCs: $A=\sum_b U_b/\sum_b n^{\mathrm f}_b n^{\mathrm e}_b$, where $U_b$ is the sum above over
the pairs of group $b$, and $n^{\mathrm f}_b$ and $n^{\mathrm e}_b$ are its numbers of failed and executed motions.
This equals the mean of the per-group AUROCs weighted by $n^{\mathrm f}_b n^{\mathrm e}_b$; a group in which every
motion has the same verdict contributes nothing. Each 95\% interval is the 2.5th and 97.5th percentile of the same
statistic over bootstrap samples that draw prompts with replacement and keep every motion of a drawn prompt (1,000
samples; 300 for the fall outcome).

\paragraph{Gain over intensity.}
The gain of a feature set is the cross-validated AUROC of a logistic regression on the four descriptors and the set,
minus that on the descriptors alone. The features are scaled to zero mean and unit variance, and the regression has an
L2 penalty with inverse strength 1. Predictions are out of fold: 5 folds that hold out whole prompts and keep the share
of failures alike across folds, repeated with 5 different shuffles. The AUROC is computed on each repeat's out-of-fold
predictions and averaged over the 5 repeats. The 95\% interval of a gain comes from 1,000 bootstrap samples of prompts,
each giving the difference between the two AUROCs computed on the out-of-fold predictions averaged over the repeats.
No AUROC is computed when either verdict has fewer than 10 motions. For best-of-$N$ selection the predictor is instead
gradient-boosted trees (depth 3, learning rate 0.05, 200 iterations) trained on ProtoMotions verdicts, with
out-of-fold predictions (whole prompts held out) averaged over 3 repeats; for each prompt and generator it keeps the sample with the lowest
predicted probability of failure.

\paragraph{Comparisons within flight bands and agreement.}
The difference in success rate between two generators, within flight bands, is the per-band difference averaged
over the bands in which both have motions, each band weighted by its share of the prompt set's motions (the mix of the
standardised rate, Section~\ref{sec:stats}), so it equals the difference of the two generators' standardised rates.
Tracker agreement is Cohen's kappa of the two verdicts, $(p_o-p_e)/(1-p_e)$, with $p_o$ the observed agreement and
$p_e$ the agreement expected from the two success rates.

\paragraph{The trackers.}
Table~\ref{tab:trackers} compares the two trackers. They differ in what they observe: GMT sees the reference's future
root height and velocity, ProtoMotions sees neither, so only GMT can act on the height the verdict measures before it
has fallen behind. \result{\nb{rev-airstart-n}} generated motions start in the air (the airborne label at the first
frame); GMT, placed at that first frame, trips the 0.25\,m rule within 0.5\,s on \result{\nb{rev-airstart-early-gmt}} of
them. Neither tracker adds noise in our runs, so the verdicts are reproducible: GMT's evaluation has no random step, and
rerunning ProtoMotions on \result{\nb{rev-retest-n}} motions (\result{\nb{rev-retest-batches}} batches) changed
\result{\nb{rev-retest-flips}} verdicts, with no motion's largest torso-height error moving by more than
\result{\nb{rev-retest-dz-mm}}\,mm. We did not test how the verdicts respond to perturbations such as friction, mass
or the starting offset.

\begin{table}[ht]
  \centering
  \caption{The two tracking controllers as we run them. Sources: ProtoMotions' model card and resolved configuration for
  the G1 BONES-SEED tracker; the GMT paper~\citep{chen2025gmt} and its released MuJoCo code.}
  \label{tab:trackers}
  \small\setlength{\tabcolsep}{4pt}
  \begin{tabular}{lll}
    \toprule
    & ProtoMotions & GMT \\
    \midrule
    Training simulator & IsaacLab & IsaacGym \\
    Training motion & BONES-SEED, retargeted to the G1 & subsets of AMASS and LAFAN1 \\
    Our simulator & MuJoCo & MuJoCo \\
    Observes root height & no & yes, future frames \\
    Observes root velocity & no & yes, future frames \\
    Start & reference's first frame, 5\,cm above it & reference's first frame \\
    Noise in our runs & none (clean sensors, no randomisation) & none (no random step) \\
    Episode & ends at the first 0.25\,m crossing & stops at it; we also run it to the end \\
    \bottomrule
  \end{tabular}
\end{table}

\paragraph{Skating and jerk.} With $\mathbf p_{t,j}$ the position of joint $j$ at frame $t$ ($\mathbf p^h$ its horizontal part), $T=120$ the number of frames, $f=20$\,fps, $C_t$ the foot joints in contact at frame $t$ and $\mathcal T_c$ the frames with at least one,
\begin{align}
  \mathrm{skate} &= \frac{1}{|\mathcal T_c|}\sum_{t\in\mathcal T_c}\frac{1}{|C_t|}\sum_{k\in C_t} f\,\big\|\mathbf p^h_{t,k}-\mathbf p^h_{t-1,k}\big\|,
  \label{eq:skate}\\
  \mathrm{jerk} &= \frac{1}{22\,(T-3)}\sum_{t=0}^{T-4}\sum_{j=1}^{22} f^3\,\big\|\Delta^3\mathbf p_{t,j}\big\|,
  \label{eq:jerk}
\end{align}
where $\Delta^3$ is the third forward difference.
GMD's foot skating ratio~\citep{karunratanakul2023gmd}, used for comparison in Section~\ref{sec:metrics}, follows
that paper's evaluation code: a foot (joint 10 or 11) is in contact when it is below 0.05\,m in two consecutive frames,
and skates when its horizontal speed exceeds 0.5\,m/s in that frame and in a 5-frame moving average; the ratio is the
share of frame pairs in which either foot skates.

\paragraph{The metrics in words.} We compute eight per-motion metrics from the per-frame physics labels of \citet{ghorbani2026probing}, all from the
generated joints. Foot skating is the mean horizontal speed of feet in contact (m/s). Penetration is the mean depth of
the lowest foot joint below the floor, and foot height its mean height. The airborne fraction is the share of frames
with every foot joint above its contact height and no knee, wrist or pelvis near the floor; the floating fraction is
the share of frames in airborne stretches of at least 0.2\,s whose centre of mass accelerates downwards at less than
2\,m/s$^2$, where a real jump accelerates at 9.81\,m/s$^2$. The longest flight is the longest airborne stretch (s).
XCoM outside support, our balance metric, is the fraction of supported frames whose extrapolated centre of mass (XCoM;
\citealp{hof2005condition}) lies outside the support area; frames without support are left out. Jerk is the mean
magnitude of the third time derivative of the joint positions (Equations~\ref{eq:skate} and~\ref{eq:jerk}). Next to these we report two of the posture features of S$^3$~\citep{memmesheimer2026s3}: the largest
lean of the trunk (pelvis to neck) from vertical, its strongest predictor of falls, and pelvis lowering, its third-ranked
feature, defined as the negative minimum pelvis height so that, like the other metrics, larger values should indicate failure.
Five of the eight metrics, foot skating, penetration, foot height, the floating fraction and jerk, measure the artefact
families that text-to-motion papers report; we call these the artefact metrics. They are our implementations, built on
the same per-frame labels, not the published ones: PhysDiff, for example, measures penetration and floating on the body
mesh and reports them and skating in millimetres. The longest flight and the airborne fraction serve as controls, and
XCoM outside support is a balance metric.

Two further controls check the pipeline itself. Real motion capture shows whether real jumps of a given size fail as
often as generated ones. We use 194 clips of MoVi~\citep{ghorbani2021movi}, distributed in AMASS~\citep{mahmood2019amass}
as BMLmovi and prepared with HumanML3D's own processing: the 130 clips with a flight of at least 0.2\,s and 64 others.
Injected artefacts test whether the metrics and the robot respond together. We take 100 motions that both trackers
execute, stratified by longest flight and generator, and add one artefact at three doses: foot sliding (the whole body
drifts at 0.10, 0.25 or 0.50\,m/s without stepping), a lift (the body raised by 2, 5 or 10\,cm) or jitter (Gaussian noise of 1, 2 or 5\,mm
on every joint). The doses span the values the generators themselves produce; for example, the jitter doses raise the
mean jerk to percentiles \result{\nb{art-jitter-pcts}} of generated motion.

\paragraph{The verdict.}
Both trackers apply one rule at every control step $n$: with $z_n$ the height of the G1's torso (the body
\texttt{torso\_link}, ProtoMotions' anchor body) in simulation and $z^{\mathrm{ref}}_n$ in the reference, a motion fails
at the first step where $|z_n-z^{\mathrm{ref}}_n|>0.25$\,m. Nothing else fails a motion. In ProtoMotions'
evaluator, configured as the released G1 tracker's checkpoint sets it, this height error is the only failure rule; the
environment's only termination rule is the same test at the same threshold; the other errors the evaluator logs (body
positions, body rotations, torso orientation) are measurements, not failure conditions; and pushes and reset noise are
switched off during evaluation. Each motion starts from the reference's first frame and is scored for
$\lfloor D/\Delta\rfloor$ control steps, where $D$ is the reference duration and $\Delta=0.02$\,s, capped at the
evaluator's limit of 600 steps (12\,s). Every reference lasts $D=(120-1)/20=5.95$\,s, so a motion is scored for 297
steps and the cap never applies; it would only shorten motions longer than 12\,s. Once a motion fails, the evaluator
stops scoring and recording it. The evaluator reports only the success rate, so we read each motion's verdict from the
simulated trajectory it saves: a motion fails if its trajectory ends more than 1.5 control steps before the reference
does, or if, on a complete trajectory, the torso height error against the reference interpolated one control step ahead
exceeds 0.25\,m at some step (the evaluator compares each step with the reference at the next control step, and can
flag the final step without shortening the trajectory). For every shard of motions, the share of executed motions must
match the evaluator's success rate. GMT, run by our script in MuJoCo, simulates the reference duration and compares each
of its control steps with the reference frame nearest in time; the first crossing of 0.25\,m ends the episode as a
failure, and there is no cap. Scored instead against the reference interpolated at each step, GMT's run-to-end traces
change \result{\nb{rs-interp-flips}} of the \result{\nb{rs-interp-n}} verdicts, each from failed to executed (success rate
\result{\nb{rs-nearest-rate}} becomes \result{\nb{rs-interp-rate}}), and against the reference one control step ahead, as
ProtoMotions compares, \result{\nb{rs-interp-lead-flips}}, as many each way (\result{\nb{rs-interp-lead-rate}}).

\paragraph{Falls.}
For the fall outcome, GMT is run to the end of every motion without stopping. A motion falls if at some
control step the simulated torso is below 0.45\,m while the reference torso is above 0.55\,m. The condition on the
reference keeps a robot that follows a motion down to the floor from counting as fallen, and it makes falls depend on the
reference. The cross-check counts
the control steps in which a link other than the two feet (the ankle pitch and roll links) touches the ground, and
flags a motion when they add up to 0.1\,s or more. The rule with a 0.15\,m or 0.40\,m threshold is the verdict rule
above with that threshold, on the same traces.

\paragraph{Ballistic flights.}
A motion whose longest flight $L$ lasts 0.2\,s or more is kept in \Appendix~\ref{app:ballistic} when its pelvis rise
(the intensity descriptor above: the peak pelvis height over the whole motion above its median) is at least
$0.5\cdot 9.81\,L^2/8$ (1.0 times for the stricter cutoff). Motions with shorter flights are always kept.

\paragraph{Generators and prompts.} 
We use four text-to-motion generators trained on HumanML3D~\citep{guo2022humanml3d}: MDM~\citep{tevet2023mdm} with
its 50-step and its original 1000-step checkpoints (MDM-50 and MDM-1000), MotionDiffuse~\citep{zhang2022motiondiffuse},
and MoMask~\citep{guo2024momask}, a masked token model and the generator S$^3$ uses~\citep{memmesheimer2026s3}. The MDM
and MotionDiffuse samples follow the sampling protocol described by \citet{ghorbani2026probing} (prompts, checkpoints and per-batch seeding
rule); MoMask is sampled with its released
HumanML3D checkpoints and its default sampling (18 steps, guidance 4 for the base tokens and 5 for the residual ones). Every motion is 6\,s long (120 frames at 20\,fps), in HumanML3D's joint format.

The prompts come in two sets. The first, the mixed set, has 250 prompts: 64 written to cover locomotion, jumps, balance and everyday
actions, and 186 captions drawn from the HumanML3D test split; some written prompts are also test captions, so
\result{\nb{fid-n}} of the 250 are. The second, the jump-heavy set, has 245 prompts: 14
written jump prompts plus one caption from every HumanML3D test motion whose captions mention a jump, hop, leap or
skip. We expected jumps to be the hardest case for the robot, so the second set covers the high-intensity end that
test captions rarely reach. Each generator draws four samples per prompt, which gives 1,000 motions per generator on
the mixed set and 980 on the jump-heavy set, and lets us compare motions that answer the same prompt. Over the four
generators this is 7,920 motions, all from one sampling seed per generator.

\paragraph{Pipeline and trackers.} 
The generators output joint positions, while a tracker needs a reference motion for the robot: a root pose and joint
angles for every frame. We bridge the two in four steps. First, an SMPL body~\citep{loper2015smpl} is fitted to the 22
joints of every frame with MDM's SMPLify-3D fitter~\citep{bogo2016keep}, run for 150 iterations with the neutral body, which supplies
the joint orientations that positions alone do not; over motions, the median of the mean joint error is \result{1.0\,cm}
(\result{1.9\,cm} at the 95th percentile).
Second, ProtoMotions' keypoint extraction~\citep{protomotions} turns the fitted body into retargeting keypoints and foot
contacts. Third, PyRoki~\citep{kim2025pyroki} solves for the G1's 29 joint angles and root pose frame by frame. Fourth,
the result is packaged as a ProtoMotions motion library, which both trackers read (details in
\Appendix~\ref{app:pipeline}).

We use two pretrained trackers, both run in MuJoCo~\citep{todorov2012mujoco} and both started from the reference's first frame. The ProtoMotions
G1 deployment tracker~\citep{protomotions} was trained with reinforcement learning and an adversarial motion prior on
the BONES-SEED motion data~\citep{bones2026seed} retargeted to the G1. GMT~\citep{chen2025gmt} controls a 23-joint G1; we give it the same reference,
mapped by joint name, without the wrist joints it does not have. The two come from different groups and were trained
separately, so where they agree, the verdict says something about the motion rather than about one controller.
Retargeting is a second possible source of failure, so a stratified subset of motions also goes through a second
retargeter, GMR~\citep{araujo2025gmr}, from the same SMPL fits.

\paragraph{Tracker agreement and the second retargeter.} 
The two trackers were trained by different groups on different data, so
this suggests that a verdict depends mainly on the motion and on limits the two controllers share; both still follow
the same reference on the same robot under the same criterion. On the \result{\nb{n-motions}} motions, ProtoMotions and GMT agree on
\result{\nb{agree-pct}}, with Cohen's kappa \result{\nb{kappa-all}} (\result{\nb{kappa-cells}} per generator and prompt set;
Figure~\ref{fig:trackers}). Neither tracker is systematically more lenient: \result{\nb{only-pm}} motions are executed only by ProtoMotions and
\result{\nb{only-gmt}} only by GMT, and the success rates of each generator differ between the trackers by at most
\result{\nb{cell-tracker-diff-max}} percentage points (hereafter points). Agreement is not only that both fail the big jumps: within single bands of longest
flight, kappa is \result{\nb{kappa-bands}}. Within quartiles of pelvis rise it is \result{\nb{rev-kappa-rise-range}}.

The trackers also rank the generators alike. Of the \result{\nb{n-pairs}} generator pairs (\result{\nb{n-generators}} generators on two
prompt sets), they order \result{\nb{pairs-same-order}} the same way. The other, \result{\nb{pair-differ-name}}, is a difference of
\result{\nb{pair-differ-pm}} points under ProtoMotions and \result{\nb{pair-differ-gmt}} under GMT, and \result{\nb{pair-differ-ci-zero}}. Every
difference between generators that one tracker resolves, with an interval excluding zero, has the same sign under the other.

Swapping the retargeter changes few verdicts, but it matters for long flights. On the \result{\nb{ret-n}} motions that also went through GMR
(\result{\nb{ret-prompts}} prompts, a stratified subset), the verdicts after the two retargeters agree on
\result{\nb{ret-agree-range}} of motions (kappa \result{\nb{ret-kappa-range}}), and the two retargeters order \result{\nb{ret-same-pm}} generator
pairs (three generators on two prompt sets; MoMask is not in the subset) the same way under ProtoMotions and \result{\nb{ret-same-gmt}} under GMT. After GMR, motions are executed more often under ProtoMotions (\result{\nb{ret-diff-pm}} points) and about as often
under GMT (\result{\nb{ret-diff-gmt}}). The difference sits mostly in long flights: of the motions that fly for 0.4\,s or
more, \result{\nb{ret-long-pyroki-pm}} are executed after PyRoki and \result{\nb{ret-long-gmr-pm}} after GMR under
ProtoMotions, against \result{\nb{ret-pyroki-pm}} and \result{\nb{ret-gmr-pm}} over all \result{\nb{ret-n}} motions of the
subset. Long flights fail far more often after either retargeter.

\section{The real-motion control}
\label{app:real}

\paragraph{Data.} 
The real motions are the BMLmovi clips~\citep{ghorbani2021movi} of AMASS~\citep{mahmood2019amass} that HumanML3D uses,
cut with HumanML3D's own index. Each goes through HumanML3D's processing: SMPL+H joints~\citep{romero2017mano} with the
clip's gender and first 10 shape coefficients, 20\,fps, HumanML3D's axis change, its uniform skeleton, and a floor at
the clip's lowest joint. We keep every clip with an airborne stretch of at least 0.2\,s (130 clips) and 64 others drawn
at random. Clips longer than 120 frames keep the window centred on their longest airborne stretch; shorter ones are
padded by holding the last pose.

\paragraph{The axis change.}
HumanML3D turns AMASS's z-up joints to y-up by swapping two axes, which on its own mirrors the body, and then negates
the first axis, which makes the change a rotation. A first version of our real-motion run, made with a converter that
missed the negation, was mirrored: the SMPL fit could only match a left-right swapped body by twisting both hips by
about 72\textdegree{}, and its joint error doubled (median 1.9\,cm against 1.0\,cm for generated motion). That run is excluded,
and the data were regenerated with the negation. The physics labels themselves do not depend on handedness, since a mirror image changes no height, speed or
support area.

\section{Ballistic flights only}
\label{app:ballistic}
\begin{figure}[t]
  \centering
  \includegraphics[width=\linewidth]{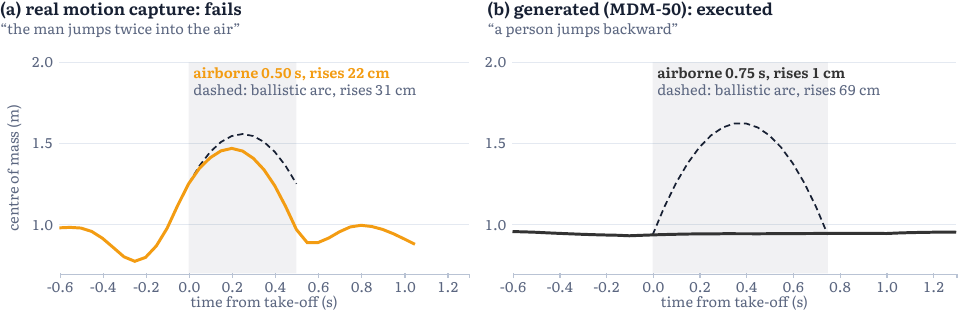}
  \caption{Centre-of-mass height around the longest airborne stretch (time 0: take-off), against the arc of a body that
  leaves at that height and is airborne as long (dashed). (a)~A real BMLmovi jump, airborne for 0.50\,s, stays close to
  the arc (it rises 22\,cm, the arc 31\,cm) and fails. (b)~A generated motion for the prompt ``a person jumps backward''
  walks backwards instead; its planted feet slide and float 1 to 4\,cm above the floor, so no foot counts as in contact and
  0.75\,s are labelled airborne. Its pelvis rises 1\,cm, against 69\,cm for a real flight that long, and it is executed. Amber: both trackers fail the motion; charcoal: both execute it.}
  \label{fig:ballistic}
\end{figure}

A long airborne stretch in generated motion is not always a jump (Figure~\ref{fig:ballistic}). A centre of mass in free flight for $L$ seconds
that lands at its take-off height rises $gL^2/8$ above it. Real jumps come close: \result{98\%} of the BMLmovi clips with a flight of
0.2\,s or more lift the pelvis by more than half of $gL^2/8$. Many generated flights do not. Some such stretches are not
flights at all: the feet slide and float slightly, so the contact label finds no foot on the floor
(\result{\nb{bal05-walk-flight05}} of walk-only prompts reach 0.5\,s). We drop every motion whose
longest flight lasts 0.2\,s or more but whose pelvis rise (its peak height above its median over the motion) is less
than half of $gL^2/8$: \result{\nb{bal05-dropped-MDM-1000}} of
MDM-1000's flights of that length, \result{\nb{bal05-dropped-MDM-50}} of MDM-50's, \result{\nb{bal05-dropped-MoMask}} of MoMask's and
\result{\nb{bal05-dropped-MotionDiffuse}} of MotionDiffuse's. We then repeat the analyses of Section~\ref{sec:results} on the remaining \result{\nb{bal05-kept}} motions.
The cutoff was set from the real clips before any verdict was examined.

The intensity result holds, and under ProtoMotions it gets stronger. The longest flight predicts failure with an AUROC of
\result{\nb{bal05-flight-pooled-pm}} under ProtoMotions and \result{\nb{bal05-flight-pooled-gmt}} under GMT, and ballistic flights of
0.4\,s or more are executed in \result{\nb{bal05-ge04-pm}} and \result{\nb{bal05-ge04-gmt}} of cases, against \result{\nb{gen-ge04-pm}} and
\result{\nb{gen-ge04-gmt}} for all flights of that length. Skating, penetration and jerk stay near chance within flight bands (\result{\nb{bal05-skate-band}},
\result{\nb{bal05-pen-band}} and \result{\nb{bal05-jerk-band}}); foot height keeps \result{\nb{bal05-footheight-band}}. No artefact metric gains
more than \result{\nb{bal05-art-gain-max}} over the intensity descriptors, while the balance metric gains
\result{\nb{bal05-xcom-gain-range}}.

Two details change. The floating fraction no longer points the wrong way (\result{\nb{bal05-floating-band}} within flight
bands). Its reversal in the full data came from airborne stretches that barely rise, which a robot can follow without
leaving the ground. On the jump-heavy prompts, MDM-1000's remaining gap to MDM-50 within flight bands shrinks from
\result{\nb{m1000-band-pm}} to \result{\nb{bal05-m1000-band-pm}} points under ProtoMotions (GMT: \result{\nb{bal05-m1000-band-gmt}}), so that
ranking is consistent with intensity alone. MotionDiffuse still leads every other generator within bands, by \result{\nb{bal05-md-band-range}} points (the smallest lead
against MoMask). The stricter
cutoff of the full $gL^2/8$ drops \result{\nb{bal10-dropped-range}} of the long flights and gives the same picture: floating
\result{\nb{bal10-floating-band}}, no artefact gain above \result{\nb{bal10-art-gain-max}}, and an MDM-1000 gap of
\result{\nb{bal10-m1000-band-pm}} points under ProtoMotions.

\section{What the robots do on long flights, and other outcomes}
\label{app:robotside}

\paragraph{Torso rise.} For each motion we take the simulated torso's highest point after the first 0.5\,s and subtract
its median height from 0.2 to 0.5\,s; the first 0.5\,s are left out because ProtoMotions' saved trajectory starts a few
centimetres above the reference and settles, and GMT starts at the reference's first frame, which for some motions is in
the air. The reference's rise is measured the same way. Table~\ref{tab:rise} gives both per flight band. The simulated
torso barely rises in any band: among executed motions its rise is \result{\nb{rs-rise-exec-gmt-med}}\,cm under GMT and
\result{\nb{rs-rise-exec-pm-med}}\,cm under ProtoMotions (medians; \result{\nb{rs-rise-exec-gmt-p99}} and
\result{\nb{rs-rise-exec-pm-p99}}\,cm at the 99th percentile), and only \result{\nb{rs-rise-exec-gmt-over15}} of GMT's
\result{\nb{rs-n-exec-gmt}} and \result{\nb{rs-rise-exec-pm-over15}} of ProtoMotions' \result{\nb{rs-n-exec-pm}} executed
motions rise more than 15\,cm. Executed long flights are those whose reference rises little: with flights of 0.4\,s or
more, the reference torso of GMT's executed motions rises \result{\nb{rs-refrise-exec-gmt-ge04}}\,cm, against
\result{\nb{rs-refrise-fail-gmt-ge04}}\,cm for those that fail. At GMT's first crossing of the 0.25\,m rule the robot is
below the reference in \result{\nb{rs-trip-below-gmt}} failures, and in \result{\nb{rs-trip-below-ge03-gmt}} with flights of
0.3\,s or more; at the last saved step of ProtoMotions' failures it is below in \result{\nb{rs-end-below-pm}}. After the first
0.5\,s, GMT's torso never goes higher than \result{\nb{rs-top-fail-gmt-max}}\,m, against a median start of
\result{\nb{rs-start-gmt}}\,m. These checks rest on torso height. We did not check foot contacts, so short hops that
barely lift the torso are not ruled out, but neither controller follows a long flight that rises like a jump.

\begin{table}[ht]
  \centering
  \caption{Torso rise of the simulated robot and of its reference per flight band, in cm (medians): the highest point
  after the first 0.5\,s minus the median height from 0.2 to 0.5\,s. GMT run to the end of every motion. Last row: number
  of motions in each group (GMT executed, GMT failed; ProtoMotions executed).}
  \label{tab:rise}
  \small\setlength{\tabcolsep}{4pt}
  \begin{tabular}{lcccc}
    \toprule
    Robot / reference & $<0.2$\,s & 0.2--0.3\,s & 0.3--0.4\,s & $\geq 0.4$\,s \\
    \midrule
    GMT, executed & \nb{rs-rise-exec-gmt-lt02} / \nb{rs-refrise-exec-gmt-lt02} & \nb{rs-rise-exec-gmt-02to03} / \nb{rs-refrise-exec-gmt-02to03} & \nb{rs-rise-exec-gmt-03to04} / \nb{rs-refrise-exec-gmt-03to04} & \nb{rs-rise-exec-gmt-ge04} / \nb{rs-refrise-exec-gmt-ge04} \\
    GMT, failed & \nb{rs-rise-fail-gmt-lt02} / \nb{rs-refrise-fail-gmt-lt02} & \nb{rs-rise-fail-gmt-02to03} / \nb{rs-refrise-fail-gmt-02to03} & \nb{rs-rise-fail-gmt-03to04} / \nb{rs-refrise-fail-gmt-03to04} & \nb{rs-rise-fail-gmt-ge04} / \nb{rs-refrise-fail-gmt-ge04} \\
    ProtoMotions, executed & \nb{rs-rise-exec-pm-lt02} / \nb{rs-refrise-exec-pm-lt02} & \nb{rs-rise-exec-pm-02to03} / \nb{rs-refrise-exec-pm-02to03} & \nb{rs-rise-exec-pm-03to04} / \nb{rs-refrise-exec-pm-03to04} & \nb{rs-rise-exec-pm-ge04} / \nb{rs-refrise-exec-pm-ge04} \\
    \addlinespace[2pt]
    Motions & \nb{rs-n-exec-gmt-lt02}, \nb{rs-n-fail-gmt-lt02}; \nb{rs-n-exec-pm-lt02} & \nb{rs-n-exec-gmt-02to03}, \nb{rs-n-fail-gmt-02to03}; \nb{rs-n-exec-pm-02to03} & \nb{rs-n-exec-gmt-03to04}, \nb{rs-n-fail-gmt-03to04}; \nb{rs-n-exec-pm-03to04} & \nb{rs-n-exec-gmt-ge04}, \nb{rs-n-fail-gmt-ge04}; \nb{rs-n-exec-pm-ge04} \\
    \bottomrule
  \end{tabular}
\end{table}

\paragraph{Falls and the height rule.} Of the \result{\nb{rs-falls-n}} falls, \result{\nb{rs-falls-before}}
(\result{\nb{rs-falls-before-pct}}) start at or before the motion's first crossing of the 0.25\,m rule and
\result{\nb{rs-falls-after}} after it, a median of \result{\nb{rs-falls-lag-med}}\,s later (\result{\nb{rs-falls-after-over05}}
more than 0.5\,s later). In \result{\nb{rs-falls-after-grounded}} of the later falls, the robot's torso was within 10\,cm of
its starting height and the reference's more than 15\,cm above its own when the rule tripped: the robot stayed on the
ground, lost the reference, and fell while GMT kept following it. The falls at or before the first crossing are few and
come mostly with short flights (the longest flight's AUROC is \result{\nb{rs-fallpre-gmt-flight}}, below chance). Balance
predicts them within flight bands (\result{\nb{rs-fallpre-gmt-xcom-band}}, a gain of \result{\nb{rs-fallpre-gmt-xcom-gain}}),
the artefact metrics stay at \result{\nb{rs-fallpre-gmt-art-band-range}}, and none gains more than
\result{\nb{rs-fallpre-gmt-art-gain-max}} (Table~\ref{tab:thresholds}).

\paragraph{Rankings under falls.} Judged by falls, MDM-1000 does not trail MDM-50 on the jump-heavy prompts
(\result{\nb{rs-fall-gmt-m1000-raw}} points) and leads it within flight bands (\result{\nb{rs-fall-gmt-m1000-band}}), so its
deficit under the height rule comes from failures that are not falls. At matched flight, falls order
\result{\nb{rs-fall-gmt-pairs-same}} of the \result{\nb{n-pairs}} generator pairs as GMT's verdict does; the exception,
MDM-1000 against MoMask on the jump-heavy prompts, has an interval that covers zero under falls.

\paragraph{Other thresholds.} The 0.25\,m of the verdict comes from ProtoMotions' evaluator. Table~\ref{tab:thresholds}
repeats the main analyses with GMT's rule at 0.15 to 0.40\,m on the run-to-end traces, and with ProtoMotions' at 0.15
and 0.20\,m on its saved trajectories, which end at 0.25\,m. As the threshold loosens, flight predicts the verdict less
and balance more: under GMT the longest flight's AUROC falls from \result{\nb{rs-thr015-gmt-flight}} to
\result{\nb{rs-thr040-gmt-flight}}, the balance gain grows from \result{\nb{rs-thr015-gmt-xcom-gain}} to
\result{\nb{rs-thr040-gmt-xcom-gain}}, and the largest artefact gain, foot height's at every threshold, from
\result{\nb{rs-thr015-gmt-art-gain-max}} to \result{\nb{rs-thr040-gmt-art-gain-max}}. Balance gains the most of the six
metrics at every threshold and for falls. MDM-1000's residual difference to MDM-50 at matched flight covers zero at every
GMT threshold up to 0.30\,m and becomes a lead at 0.40\,m (\result{\nb{rs-thr040-gmt-m1000-band}}), and the generator pairs
keep their 0.25\,m order in \result{\nb{rs-thr015-gmt-pairs-same}} to \result{\nb{rs-thr040-gmt-pairs-same}} of
\result{\nb{n-pairs}} cases.

\begin{table}[ht]
  \centering
  \caption{The verdict at other thresholds, and falls (GMT run to the end; ProtoMotions from its saved trajectories,
  which end at 0.25\,m, so higher thresholds cannot be scored). Events: failures, or falls. Flight: the longest
  flight's pooled AUROC. Balance and top artefact gain: gain in cross-validated AUROC over the four intensity
  descriptors; the top artefact gain is foot height's in every row. MDM-1000 $-$ MDM-50: difference in success (or
  no-fall) rate on the jump-heavy prompts within flight bands, standardised to the prompt set's mix (points). Same
  order: of the \nb{n-pairs} generator pairs, those whose within-band difference has the sign it has under the tracker's
  0.25\,m verdict. Falls before the trip: falls that start at or before the first crossing of the 0.25\,m rule. Brackets:
  95\% intervals resampling prompts. \nb{n-motions} motions.}
  \label{tab:thresholds}
  \footnotesize\setlength{\tabcolsep}{3pt}
  \begin{tabular}{lcccccc}
    \toprule
    Outcome & Events & Flight & Balance & Artefact (max) & MDM-1000 $-$ 50 & Order kept \\
    \midrule
    GMT, 0.15\,m & \nb{rs-thr015-gmt-events} & \nb{rs-thr015-gmt-flight} & \nb{rs-thr015-gmt-xcom-gain} & \nb{rs-thr015-gmt-art-gain-max} & \nb{rs-thr015-gmt-m1000-band} & \nb{rs-thr015-gmt-pairs-same} \\
    GMT, 0.20\,m & \nb{rs-thr020-gmt-events} & \nb{rs-thr020-gmt-flight} & \nb{rs-thr020-gmt-xcom-gain} & \nb{rs-thr020-gmt-art-gain-max} & \nb{rs-thr020-gmt-m1000-band} & \nb{rs-thr020-gmt-pairs-same} \\
    GMT, 0.25\,m (verdict) & \nb{rs-thr025-gmt-events} & \nb{rs-thr025-gmt-flight} & \nb{rs-thr025-gmt-xcom-gain} & \nb{rs-thr025-gmt-art-gain-max} & \nb{rs-thr025-gmt-m1000-band} & \nb{rs-thr025-gmt-pairs-same} \\
    GMT, 0.30\,m & \nb{rs-thr030-gmt-events} & \nb{rs-thr030-gmt-flight} & \nb{rs-thr030-gmt-xcom-gain} & \nb{rs-thr030-gmt-art-gain-max} & \nb{rs-thr030-gmt-m1000-band} & \nb{rs-thr030-gmt-pairs-same} \\
    GMT, 0.40\,m & \nb{rs-thr040-gmt-events} & \nb{rs-thr040-gmt-flight} & \nb{rs-thr040-gmt-xcom-gain} & \nb{rs-thr040-gmt-art-gain-max} & \nb{rs-thr040-gmt-m1000-band} & \nb{rs-thr040-gmt-pairs-same} \\
    GMT, falls & \nb{rs-fall-gmt-events} & \nb{rs-fall-gmt-flight} & \nb{rs-fall-gmt-xcom-gain} & \nb{rs-fall-gmt-art-gain-max} & \nb{rs-fall-gmt-m1000-band} & \nb{rs-fall-gmt-pairs-same} \\
    GMT, falls before trip & \nb{rs-fallpre-gmt-events} & \nb{rs-fallpre-gmt-flight} & \nb{rs-fallpre-gmt-xcom-gain} & \nb{rs-fallpre-gmt-art-gain-max} & \nb{rs-fallpre-gmt-m1000-band} & \nb{rs-fallpre-gmt-pairs-same} \\
    \addlinespace[2pt]
    ProtoMotions, 0.15\,m & \nb{rs-thr015-pm-events} & \nb{rs-thr015-pm-flight} & \nb{rs-thr015-pm-xcom-gain} & \nb{rs-thr015-pm-art-gain-max} & \nb{rs-thr015-pm-m1000-band} & \nb{rs-thr015-pm-pairs-same} \\
    ProtoMotions, 0.20\,m & \nb{rs-thr020-pm-events} & \nb{rs-thr020-pm-flight} & \nb{rs-thr020-pm-xcom-gain} & \nb{rs-thr020-pm-art-gain-max} & \nb{rs-thr020-pm-m1000-band} & \nb{rs-thr020-pm-pairs-same} \\
    ProtoMotions, 0.25\,m (verdict) & \nb{rs-thr025-pm-events} & \nb{rs-thr025-pm-flight} & \nb{rs-thr025-pm-xcom-gain} & \nb{rs-thr025-pm-art-gain-max} & \nb{rs-thr025-pm-m1000-band} & \nb{rs-thr025-pm-pairs-same} \\
    \bottomrule
  \end{tabular}
\end{table}

\paragraph{Falls.} 
We ran GMT to the end of every motion and scored outcomes
that do not require the robot to follow that height. Applied to these traces with the stored verdicts' tolerance at the
end of the motion, the 0.25\,m rule reproduces GMT's stored verdict on all \result{\nb{out-n}} motions. A fall, the torso
below 0.45\,m while the reference torso stays above 0.55\,m, occurs in \result{\nb{out-fall-rate}} of motions and in
\result{\nb{out-fall-share}} of those that fail the rule; a second criterion, a body part other than the feet touching the
ground for 0.1\,s or more in total, agrees with falls on \result{\nb{out-contact-agree}} of motions. Falls still depend on
the reference: the reference must stay upright, and \result{\nb{rs-falls-after}} of the \result{\nb{rs-falls-n}} falls start
after the rule's first crossing (a median of \result{\nb{rs-falls-lag-med}}\,s later), \result{\nb{rs-falls-after-grounded}}
of them in a robot whose torso was still near its starting height while the reference's had risen. Timed by a criterion that ignores height, the first touch of the ground by a body part
other than the feet, only \result{\nb{rev-falls-contact-before-trip}} of the \result{\nb{rs-falls-n}} falls begin at or
before the first crossing (a median of \result{\nb{rev-falls-contact-lag-med}}\,s after it), and the
\result{\nb{rev-falls-pre-n}} falls that the height criteria place at or before it occur with the reference crouched (its
torso at \result{\nb{rev-falls-pre-ref-med}}\,m, median; together the two criteria allow at most 0.70\,m). Falls therefore
mostly record what the robot does after it has lost the reference, not an independent second outcome. Falls depend on flight less than the rule does (longest-flight AUROC
\result{\nb{out-flight-fall}} against \result{\nb{out-flight-rule}}), as in S$^3$, which judges falls under another
controller and finds the flight fraction weak (AUROC 0.60;~\citealp{memmesheimer2026s3}). Within flight bands the balance
metric predicts them (AUROC \result{\nb{out-xcom-fall-band}}, a gain of \result{\nb{out-xcom-fall-gain}} over the four
intensity descriptors), in every band (Table~\ref{tab:bands}) and among the \result{\nb{rs-falls-before}} falls that start
at or before the rule's first crossing (\result{\nb{rs-fallpre-gmt-xcom-band}}), while the artefact metrics stay at
\result{\nb{out-others-fall-range}} and none gains more than \result{\nb{out-art-fall-gain-max}}
(\result{\nb{out-art-fall-gain-metric}}; Table~\ref{tab:metrics} in \Appendix~\ref{app:metrics}, rows ``GMT, falls'').
For falls balance keeps part of its gain beyond pose validity: \result{\nb{pose-xcom-over-pose-gain-fall}} with both
pose-validity scores in the model, against \result{\nb{out-xcom-fall-gain}} without them (\Appendix~\ref{app:pose}). Other
thresholds for the rule keep the order of the gains but not their sizes (Table~\ref{tab:thresholds}): from 0.15 to 0.40\,m, the balance gain grows from \result{\nb{rs-thr015-gmt-xcom-gain}} to
\result{\nb{rs-thr040-gmt-xcom-gain}} and the largest artefact gain, foot height's, from
\result{\nb{rs-thr015-gmt-art-gain-max}} to \result{\nb{rs-thr040-gmt-art-gain-max}}. The ceiling of
\result{\nb{art-gain-max}} on artefact gains therefore belongs to the 0.25\,m rule.

\paragraph{Whole-body tracking.} GMT's run to the end of every motion also saves the robot's full pose at every
control step. We score two outcomes over the whole motion, each step against the nearest reference frame: root drift,
the mean horizontal distance between the robot's pelvis and the reference root, and joint error, the mean absolute
joint-angle difference over GMT's 23 joints. The joint error is the one of the per-motion tracking metrics, which stop at
the first trip; here it covers the whole motion. Table~\ref{tab:wholebody} gives both per flight band and verdict.
Executed motions miss their joint targets by \result{\nb{wb-joint-exec-all}} degrees, about as much as the real motion
capture (\result{\nb{wb-real-joint}} over its \result{\nb{wb-real-n}} clips), and drift \result{\nb{wb-drift-exec-all}}\,m,
against \result{\nb{wb-real-drift}}\,m for real motion. Failures among flights under 0.3\,s are breakdowns of the whole
motion: their joint errors are \result{\nb{wb-joint-fail-lt02}} and \result{\nb{wb-joint-fail-02to03}} degrees, and they
drift \result{\nb{wb-drift-fail-lt02}} and \result{\nb{wb-drift-fail-02to03}}\,m. Failures among flights of 0.4\,s or more
miss their joints by \result{\nb{wb-joint-fail-ge04}} degrees, so for many of them the verdict marks a torso that stays
low rather than a pose that comes apart. Drift is in metres, so it also grows with how far a motion travels; executed
long flights drift more than other executed motions (\result{\nb{wb-drift-exec-ge04}}\,m).

\paragraph{Whole-body tracking as an outcome.} 
Section~\ref{sec:metrics} uses both measures as continuous outcomes, with no threshold. Within flight bands, each metric
and each outcome are turned into ranks within the band, and the Spearman correlation is taken over all motions (95\%
intervals resample prompts). The gain is the rise in Spearman correlation between the logarithm of the outcome and its
out-of-fold prediction (prompts held out, 5 folds, 5 repeats) when a metric is added to the four intensity descriptors,
with intervals from resampling prompts on the fixed predictions. With gradient-boosted trees (the settings of the
predictor analysis), the descriptors alone reach a rank correlation of \result{\nb{pp-boost-drift-intensity-all}} with
drift over all motions. With a ridge regression they fit the joint error much worse, and the artefact metrics together
then appear to add \result{\nb{pp-ridge-allart-joint-gain-exec}} for joint error among executed motions, against
\result{\nb{pp-boost-allart-joint-gain-exec}} over boosted trees; we report the boosted-tree gains, since the linear
model leaves intensity in the residual that the metrics then pick up.

\begin{table}[ht]
  \centering
  \caption{Whole-body tracking under GMT, run to the end of every motion: root drift (mean horizontal distance between
  the robot's pelvis and the reference root, m) and joint error (mean over GMT's 23 joints, degrees), each control step
  against the nearest reference frame. Medians with quartiles in brackets, per band of longest flight and GMT verdict.
  Real motion capture (\nb{wb-real-n} clips, all verdicts): drift \nb{wb-real-drift}\,m, joint error
  \nb{wb-real-joint} degrees.}
  \label{tab:wholebody}
  \footnotesize\setlength{\tabcolsep}{3pt}
  \begin{tabular}{lccccc}
    \toprule
    Longest flight & Executed / failed & Drift, executed & Drift, failed & Joint, executed & Joint, failed \\
    \midrule
    All & \nb{wb-n-exec-all} / \nb{wb-n-fail-all} & \nb{wb-drift-exec-all} & \nb{wb-drift-fail-all} & \nb{wb-joint-exec-all} & \nb{wb-joint-fail-all} \\
    $<0.2$\,s & \nb{wb-n-exec-lt02} / \nb{wb-n-fail-lt02} & \nb{wb-drift-exec-lt02} & \nb{wb-drift-fail-lt02} & \nb{wb-joint-exec-lt02} & \nb{wb-joint-fail-lt02} \\
    0.2--0.3\,s & \nb{wb-n-exec-02to03} / \nb{wb-n-fail-02to03} & \nb{wb-drift-exec-02to03} & \nb{wb-drift-fail-02to03} & \nb{wb-joint-exec-02to03} & \nb{wb-joint-fail-02to03} \\
    0.3--0.4\,s & \nb{wb-n-exec-03to04} / \nb{wb-n-fail-03to04} & \nb{wb-drift-exec-03to04} & \nb{wb-drift-fail-03to04} & \nb{wb-joint-exec-03to04} & \nb{wb-joint-fail-03to04} \\
    $\geq 0.4$\,s & \nb{wb-n-exec-ge04} / \nb{wb-n-fail-ge04} & \nb{wb-drift-exec-ge04} & \nb{wb-drift-fail-ge04} & \nb{wb-joint-exec-ge04} & \nb{wb-joint-fail-ge04} \\
    \bottomrule
  \end{tabular}
\end{table}

\section{What reaches the robot}
\begin{figure}[ht]
  \centering
  \includegraphics[width=\linewidth]{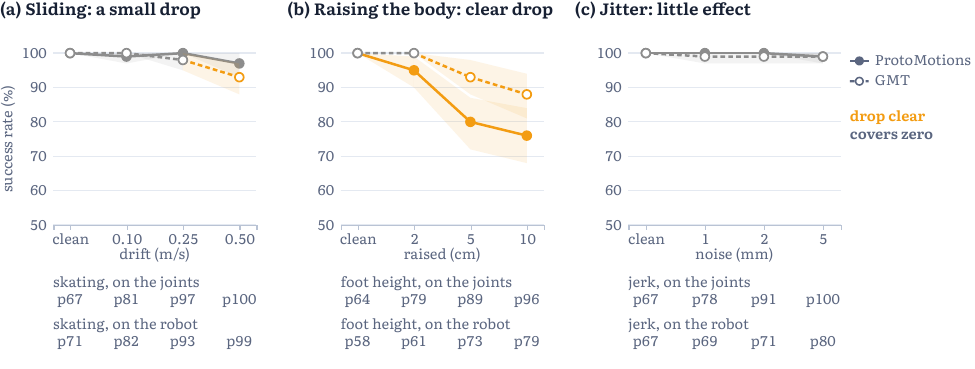}
  \caption{Artefacts injected into \result{\nb{art-n}} generated motions that both trackers execute: success rate against
  dose for (a)~a horizontal drift that makes planted feet slide, (b)~a lift of the whole body and (c)~noise on every joint,
  under ProtoMotions (filled, solid) and GMT (open, dashed). Amber where the drop from the clean copies is clear (its 95\%
  interval over motions lies below zero), grey where the interval covers zero. Below each dose: the percentile of its mean skating,
  foot height or jerk among the generated motions, measured on the joints and on the G1 reference the trackers follow; the y-axis starts at 50\%.}
  \label{fig:artefacts}
\end{figure}

\paragraph{The injections in brief.} 
Injecting the artefacts into motions the robots execute tests the same question causally (Figure~\ref{fig:artefacts}). To the \result{\nb{art-n}} generated motions that both trackers execute
(Section~\ref{sec:stats}) we add, at three doses each, a horizontal drift that makes planted feet slide, a lift of the
whole body, or noise on every joint, up to the \result{\nb{art-slide-pct}}th, \result{\nb{art-float-pct}}th and
\result{\nb{art-jitter-pct}}th percentiles of the generated motions' skating, foot height and jerk.
At the highest dose, sliding changes the success rate by \result{\nb{art-slide-pm}} points under ProtoMotions and
\result{\nb{art-slide-gmt}} under GMT, and jitter by \result{\nb{art-jitter-pm}} and \result{\nb{art-jitter-gmt}}. The lift
changes it by \result{\nb{art-float-pm}} and \result{\nb{art-float-gmt}} points. These effects depend on what reaches the trackers
and on what the verdict measures. Retargeting keeps \result{\nb{surv-slide-robot}} of the added foot speed in the G1 reference
but only \result{\nb{surv-jitter-robot}} of the added jerk, so the jitter doses barely reach the controllers; of the lift it
keeps \result{\nb{surv-float-robot}}, or \result{\nb{surv-float-robot-cm}}\,cm. With GMT run
to the end, the highest sliding dose adds falls (\result{\nb{fallart-slide-fall}} points), while the highest lift trips the
height rule (\result{\nb{fallart-float-rule}}) far more often than it causes falls (\result{\nb{fallart-float-fall}}).
Most of the lift's cost comes from the contact labels. The keypoint stage labels a foot in contact by its height, so
lifted feet lose their labels (from \result{\nb{lift-contact-clean}} of frames on the clean copies to
\result{\nb{lift-contact-lifted}\%} over the three doses), and these labels weight PyRoki's costs that hold planted feet in
place. Rerun with their clean sources' contact labels, the lifted copies give a G1 reference that hovers only
\result{\nb{lift-hover-cm}}\,cm above the clean one, and the highest lift changes the success rate by \result{\nb{lift-pm}}
points under ProtoMotions and \result{\nb{lift-gmt}} under GMT. So foot
sliding, which the field works to remove, has no clear effect on whether these controllers follow the reference torso's
height below the highest dose, at the \result{\nb{art-slide-pct}}th percentile of generated skating, where GMT's success rate
changes by \result{\nb{art-slide-gmt}} points and falls rise; added white-noise jitter is mostly removed before the
controllers see it; and the lift reaches the controllers mainly through the contact labels, where it matters to a verdict built on torso
height. The verdict does not see horizontal
or whole-body tracking, so these results do not show that the robot follows a sliding motion's path.

\label{app:survival}

The injected artefacts pass through the same steps as generated motion before a tracker sees them: the SMPL fit,
ProtoMotions' keypoint extraction, which flattens the feet, and PyRoki's retargeting followed by ProtoMotions' height
corrections. We measured each artefact's own metric after each step: on the fitted joints; on the keypoints the
retargeter reads (the ankles and flat-foot toe points for skating and foot height, the body keypoints for jerk); and on
the G1 reference that both trackers follow (the ankle links for skating and foot height, with the contact height scaled
by PyRoki's vertical factor of 0.85, and the 13 links that PyRoki matches to body keypoints for jerk). For each dose we
report the share of the increase over the clean copy that is still present, paired by source motion.

The fit keeps the slide and the lift whole (\result{\nb{surv-slide-fit}} and \result{\nb{surv-float-fit}}) and about half of
the jitter (\result{\nb{surv-jitter-fit}}). The keypoints are built from the generated joints rather than the fit, so they keep
\result{\nb{surv-slide-keypoints}} of the slide, \result{\nb{surv-float-keypoints}} of the lift and \result{\nb{surv-jitter-keypoints}}
of the jitter. Most of the loss happens in retargeting: the G1 reference keeps \result{\nb{surv-slide-robot}} of the slide,
\result{\nb{surv-float-robot}} of the lift and \result{\nb{surv-jitter-robot}} of the jitter. PyRoki scales its source by 0.9
horizontally and 0.85 vertically, so even a perfect transfer would keep about 90\% of the slide. Measured the same way
on the G1 references of the generated motions, the three doses sit at percentiles \result{\nb{surv-slide-robot-pcts}} for
sliding, \result{\nb{surv-float-robot-pcts}} for the lift and \result{\nb{surv-jitter-robot-pcts}} for jitter.

With GMT run to the end of every injected motion, the highest doses change the fall rate by
\result{\nb{fallart-slide-fall}} points (sliding), \result{\nb{fallart-float-fall}} (lift) and \result{\nb{fallart-jitter-fall}}
(jitter), and the 0.25\,m rule by \result{\nb{fallart-slide-rule}}, \result{\nb{fallart-float-rule}} and \result{\nb{fallart-jitter-rule}}.

\paragraph{The lift and the contact labels.} The keypoint stage labels foot contacts from absolute heights, so the lifted
copies have fewer contact frames: \result{\nb{lift-contact-clean}} on the clean copies and \result{\nb{lift-contact-lifted}\%}
at the three doses (ankle and toe averaged). The labels weight PyRoki's foot-lock and foot-tilt costs. We rerun the
\result{\nb{lift-n}} lifted copies of each dose with their clean sources' contact labels and change nothing else. The G1
reference then hovers \result{\nb{lift-hover-cm}}\,cm above the clean copy's, against \result{\nb{surv-float-robot-cm}}\,cm
with the copies' own labels, and the success rate changes from the clean copies by \result{\nb{lift-pm-doses}} points
under ProtoMotions and \result{\nb{lift-gmt-doses}} under GMT. At the highest dose that is \result{\nb{lift-pm}} and
\result{\nb{lift-gmt}}, against \result{\nb{art-float-pm}} and \result{\nb{art-float-gmt}} with the copies' own labels, a
recovery of \result{\nb{lift-pm-recovered}} and \result{\nb{lift-gmt-recovered}} points. With the clean labels the lift no
longer reaches the G1 reference, so this rerun does not test how the controllers respond to a raised reference. It
shows that the drop with the copies' own labels measures the pipeline's contact labelling.

\section{Robustness of the predictor analysis}
\label{app:robust}
\paragraph{Per band.} The within-band AUROC pools (failed, executed) pairs over the bands, so each band counts in
proportion to its pairs: flights under 0.2\,s and of 0.4\,s or more carry \result{\nb{st-pairshare-lt02-pm}} and
\result{\nb{st-pairshare-ge04-pm}} of them under ProtoMotions (\result{\nb{st-pairshare-lt02-gmt}} and
\result{\nb{st-pairshare-ge04-gmt}} under GMT), the two middle bands the rest. Table~\ref{tab:bands} gives each band
separately. Balance separates failed from executed motions among flights under 0.3\,s (\result{\nb{st-xcom-lt02-range}} and
\result{\nb{st-xcom-02to03-range}}) but not among longer ones (\result{\nb{st-xcom-ge04-range}} at 0.4\,s or more, where
\result{\nb{st-failshare-ge04-pm}} and \result{\nb{st-failshare-ge04-gmt}} of the failures lie), while it predicts falls in
every band (\result{\nb{st-xcom-ge04-fall}} at 0.4\,s or more). Jerk does the reverse (\result{\nb{st-jerk-lt02-range}} under
0.2\,s, \result{\nb{st-jerk-ge04-range}} at 0.4\,s or more). Foot height is above chance in every band, and its band mean,
the plain mean of the four per-band AUROCs, is \result{\nb{st-footheight-bandmean-range}}, as high as balance's
(\result{\nb{st-xcom-bandmean-range}}). The band mean moves no other conclusion: skating's is
\result{\nb{st-skate-bandmean-range}}, a little above its pooled value, and penetration's \result{\nb{st-pen-bandmean-range}}.

\begin{table}[ht]
  \centering
  \caption{AUROC within each flight band, per metric and outcome, with each band's failures (for falls, the falls) and
  its share of the (failed, executed) pairs. Pair-weighted: pairs pooled over the bands, the within-band AUROC of
  Figure~\ref{fig:metrics} and Table~\ref{tab:metrics}, which weighs each band by its number of pairs. Band mean: the
  plain mean of the four per-band AUROCs. The floating fraction is 0.50 under 0.2\,s because it is zero there for every
  motion. Posture: two of the features of S$^3$. Brackets: 95\% intervals resampling prompts (1,000 bootstrap samples).
  $^\dagger$Controls, as in Table~\ref{tab:metrics}. \nb{n-motions} motions.}
  \label{tab:bands}
  \footnotesize\setlength{\tabcolsep}{3pt}
\begin{tabular}{lcccccc}
\toprule
 & \multicolumn{4}{c}{Within one flight band} & \multicolumn{2}{c}{Over the four bands} \\
\cmidrule(lr){2-5}\cmidrule(lr){6-7}
Metric & $<0.2$\,s & 0.2--0.3\,s & 0.3--0.4\,s & $\geq 0.4$\,s & Pair-weighted & Band mean \\
\midrule
\multicolumn{7}{l}{\emph{ProtoMotions verdict}} \\
Failures (pair share) & 334 (46\%) & 41 (1\%) & 181 (3\%) & 2,069 (50\%) & 2,625 & \\
\addlinespace[2pt]
Foot skating & $0.48$ {\scriptsize$[0.42, 0.55]$} & $0.65$ {\scriptsize$[0.57, 0.73]$} & $0.52$ {\scriptsize$[0.47, 0.57]$} & $0.55$ {\scriptsize$[0.51, 0.58]$} & $0.52$ {\scriptsize$[0.48, 0.55]$} & $0.55$ {\scriptsize$[0.52, 0.58]$} \\
Penetration & $0.50$ {\scriptsize$[0.46, 0.54]$} & $0.48$ {\scriptsize$[0.41, 0.56]$} & $0.52$ {\scriptsize$[0.48, 0.57]$} & $0.53$ {\scriptsize$[0.51, 0.55]$} & $0.52$ {\scriptsize$[0.49, 0.53]$} & $0.51$ {\scriptsize$[0.49, 0.53]$} \\
Foot height & $0.58$ {\scriptsize$[0.51, 0.65]$} & $0.74$ {\scriptsize$[0.66, 0.81]$} & $0.67$ {\scriptsize$[0.62, 0.72]$} & $0.69$ {\scriptsize$[0.65, 0.72]$} & $0.64$ {\scriptsize$[0.60, 0.68]$} & $0.67$ {\scriptsize$[0.64, 0.70]$} \\
Floating fraction & $0.50$ {\scriptsize$[0.50, 0.50]$} & $0.61$ {\scriptsize$[0.54, 0.68]$} & $0.52$ {\scriptsize$[0.49, 0.54]$} & $0.35$ {\scriptsize$[0.32, 0.39]$} & $0.43$ {\scriptsize$[0.41, 0.45]$} & $0.49$ {\scriptsize$[0.48, 0.51]$} \\
Jerk & $0.46$ {\scriptsize$[0.40, 0.51]$} & $0.59$ {\scriptsize$[0.49, 0.68]$} & $0.60$ {\scriptsize$[0.55, 0.65]$} & $0.71$ {\scriptsize$[0.67, 0.74]$} & $0.59$ {\scriptsize$[0.55, 0.63]$} & $0.59$ {\scriptsize$[0.55, 0.62]$} \\
XCoM outside support & $0.85$ {\scriptsize$[0.80, 0.88]$} & $0.89$ {\scriptsize$[0.82, 0.95]$} & $0.49$ {\scriptsize$[0.43, 0.55]$} & $0.45$ {\scriptsize$[0.41, 0.49]$} & $0.64$ {\scriptsize$[0.59, 0.68]$} & $0.67$ {\scriptsize$[0.64, 0.70]$} \\
Trunk lean (max) & $0.63$ {\scriptsize$[0.57, 0.70]$} & $0.78$ {\scriptsize$[0.71, 0.85]$} & $0.65$ {\scriptsize$[0.60, 0.70]$} & $0.68$ {\scriptsize$[0.64, 0.72]$} & $0.66$ {\scriptsize$[0.62, 0.70]$} & $0.69$ {\scriptsize$[0.66, 0.72]$} \\
Pelvis lowering & $0.62$ {\scriptsize$[0.52, 0.71]$} & $0.56$ {\scriptsize$[0.43, 0.69]$} & $0.67$ {\scriptsize$[0.62, 0.72]$} & $0.74$ {\scriptsize$[0.70, 0.77]$} & $0.68$ {\scriptsize$[0.63, 0.73]$} & $0.65$ {\scriptsize$[0.60, 0.69]$} \\
Longest flight$^\dagger$ & $0.47$ {\scriptsize$[0.45, 0.49]$} & $0.58$ {\scriptsize$[0.49, 0.65]$} & $0.67$ {\scriptsize$[0.63, 0.71]$} & $0.49$ {\scriptsize$[0.44, 0.53]$} & $0.49$ {\scriptsize$[0.46, 0.51]$} & $0.55$ {\scriptsize$[0.53, 0.58]$} \\
Airborne fraction$^\dagger$ & $0.47$ {\scriptsize$[0.45, 0.49]$} & $0.49$ {\scriptsize$[0.39, 0.59]$} & $0.60$ {\scriptsize$[0.55, 0.66]$} & $0.51$ {\scriptsize$[0.47, 0.55]$} & $0.49$ {\scriptsize$[0.47, 0.52]$} & $0.52$ {\scriptsize$[0.49, 0.55]$} \\
\midrule
\multicolumn{7}{l}{\emph{GMT verdict}} \\
Failures (pair share) & 514 (53\%) & 52 (1\%) & 130 (2\%) & 1,979 (43\%) & 2,675 & \\
\addlinespace[2pt]
Foot skating & $0.50$ {\scriptsize$[0.45, 0.56]$} & $0.65$ {\scriptsize$[0.58, 0.73]$} & $0.59$ {\scriptsize$[0.53, 0.65]$} & $0.58$ {\scriptsize$[0.55, 0.62]$} & $0.54$ {\scriptsize$[0.50, 0.58]$} & $0.58$ {\scriptsize$[0.55, 0.61]$} \\
Penetration & $0.49$ {\scriptsize$[0.45, 0.52]$} & $0.45$ {\scriptsize$[0.40, 0.52]$} & $0.54$ {\scriptsize$[0.50, 0.59]$} & $0.53$ {\scriptsize$[0.51, 0.54]$} & $0.51$ {\scriptsize$[0.49, 0.53]$} & $0.50$ {\scriptsize$[0.48, 0.52]$} \\
Foot height & $0.59$ {\scriptsize$[0.53, 0.65]$} & $0.72$ {\scriptsize$[0.64, 0.80]$} & $0.72$ {\scriptsize$[0.66, 0.77]$} & $0.73$ {\scriptsize$[0.69, 0.76]$} & $0.66$ {\scriptsize$[0.62, 0.69]$} & $0.69$ {\scriptsize$[0.66, 0.72]$} \\
Floating fraction & $0.50$ {\scriptsize$[0.50, 0.50]$} & $0.60$ {\scriptsize$[0.54, 0.66]$} & $0.54$ {\scriptsize$[0.51, 0.57]$} & $0.42$ {\scriptsize$[0.38, 0.45]$} & $0.47$ {\scriptsize$[0.45, 0.48]$} & $0.51$ {\scriptsize$[0.50, 0.53]$} \\
Jerk & $0.48$ {\scriptsize$[0.44, 0.53]$} & $0.56$ {\scriptsize$[0.47, 0.65]$} & $0.65$ {\scriptsize$[0.59, 0.71]$} & $0.72$ {\scriptsize$[0.69, 0.75]$} & $0.59$ {\scriptsize$[0.55, 0.63]$} & $0.60$ {\scriptsize$[0.57, 0.63]$} \\
XCoM outside support & $0.80$ {\scriptsize$[0.76, 0.84]$} & $0.91$ {\scriptsize$[0.85, 0.95]$} & $0.58$ {\scriptsize$[0.51, 0.65]$} & $0.51$ {\scriptsize$[0.48, 0.55]$} & $0.67$ {\scriptsize$[0.63, 0.71]$} & $0.70$ {\scriptsize$[0.67, 0.73]$} \\
Trunk lean (max) & $0.66$ {\scriptsize$[0.60, 0.71]$} & $0.81$ {\scriptsize$[0.74, 0.86]$} & $0.65$ {\scriptsize$[0.59, 0.71]$} & $0.67$ {\scriptsize$[0.63, 0.71]$} & $0.66$ {\scriptsize$[0.63, 0.70]$} & $0.70$ {\scriptsize$[0.66, 0.73]$} \\
Pelvis lowering & $0.64$ {\scriptsize$[0.56, 0.72]$} & $0.55$ {\scriptsize$[0.43, 0.67]$} & $0.65$ {\scriptsize$[0.59, 0.71]$} & $0.72$ {\scriptsize$[0.68, 0.75]$} & $0.67$ {\scriptsize$[0.63, 0.72]$} & $0.64$ {\scriptsize$[0.60, 0.69]$} \\
Longest flight$^\dagger$ & $0.48$ {\scriptsize$[0.46, 0.50]$} & $0.55$ {\scriptsize$[0.48, 0.62]$} & $0.62$ {\scriptsize$[0.57, 0.66]$} & $0.55$ {\scriptsize$[0.50, 0.59]$} & $0.51$ {\scriptsize$[0.49, 0.54]$} & $0.55$ {\scriptsize$[0.52, 0.57]$} \\
Airborne fraction$^\dagger$ & $0.48$ {\scriptsize$[0.46, 0.50]$} & $0.43$ {\scriptsize$[0.34, 0.52]$} & $0.64$ {\scriptsize$[0.57, 0.69]$} & $0.57$ {\scriptsize$[0.53, 0.62]$} & $0.52$ {\scriptsize$[0.50, 0.55]$} & $0.53$ {\scriptsize$[0.50, 0.56]$} \\
\midrule
\multicolumn{7}{l}{\emph{Falls (GMT run to the end)}} \\
Failures (pair share) & 472 (48\%) & 52 (1\%) & 55 (1\%) & 973 (50\%) & 1,552 & \\
\addlinespace[2pt]
Foot skating & $0.50$ {\scriptsize$[0.45, 0.56]$} & $0.65$ {\scriptsize$[0.58, 0.73]$} & $0.75$ {\scriptsize$[0.67, 0.81]$} & $0.64$ {\scriptsize$[0.60, 0.68]$} & $0.58$ {\scriptsize$[0.54, 0.61]$} & $0.64$ {\scriptsize$[0.60, 0.67]$} \\
Penetration & $0.49$ {\scriptsize$[0.45, 0.52]$} & $0.45$ {\scriptsize$[0.40, 0.52]$} & $0.49$ {\scriptsize$[0.42, 0.57]$} & $0.47$ {\scriptsize$[0.45, 0.48]$} & $0.48$ {\scriptsize$[0.46, 0.50]$} & $0.47$ {\scriptsize$[0.45, 0.50]$} \\
Foot height & $0.58$ {\scriptsize$[0.53, 0.64]$} & $0.72$ {\scriptsize$[0.64, 0.80]$} & $0.72$ {\scriptsize$[0.64, 0.80]$} & $0.74$ {\scriptsize$[0.71, 0.77]$} & $0.66$ {\scriptsize$[0.63, 0.70]$} & $0.69$ {\scriptsize$[0.66, 0.72]$} \\
Floating fraction & $0.50$ {\scriptsize$[0.50, 0.50]$} & $0.60$ {\scriptsize$[0.54, 0.66]$} & $0.61$ {\scriptsize$[0.54, 0.68]$} & $0.63$ {\scriptsize$[0.60, 0.67]$} & $0.57$ {\scriptsize$[0.55, 0.59]$} & $0.59$ {\scriptsize$[0.56, 0.61]$} \\
Jerk & $0.50$ {\scriptsize$[0.45, 0.55]$} & $0.56$ {\scriptsize$[0.47, 0.65]$} & $0.66$ {\scriptsize$[0.57, 0.75]$} & $0.61$ {\scriptsize$[0.57, 0.66]$} & $0.56$ {\scriptsize$[0.52, 0.59]$} & $0.58$ {\scriptsize$[0.54, 0.62]$} \\
XCoM outside support & $0.80$ {\scriptsize$[0.75, 0.84]$} & $0.91$ {\scriptsize$[0.85, 0.95]$} & $0.87$ {\scriptsize$[0.81, 0.92]$} & $0.72$ {\scriptsize$[0.69, 0.75]$} & $0.76$ {\scriptsize$[0.73, 0.79]$} & $0.82$ {\scriptsize$[0.80, 0.85]$} \\
Trunk lean (max) & $0.63$ {\scriptsize$[0.58, 0.69]$} & $0.81$ {\scriptsize$[0.74, 0.86]$} & $0.67$ {\scriptsize$[0.56, 0.76]$} & $0.58$ {\scriptsize$[0.54, 0.62]$} & $0.61$ {\scriptsize$[0.57, 0.64]$} & $0.67$ {\scriptsize$[0.63, 0.71]$} \\
Pelvis lowering & $0.61$ {\scriptsize$[0.52, 0.69]$} & $0.55$ {\scriptsize$[0.43, 0.67]$} & $0.52$ {\scriptsize$[0.40, 0.64]$} & $0.52$ {\scriptsize$[0.48, 0.57]$} & $0.56$ {\scriptsize$[0.52, 0.61]$} & $0.55$ {\scriptsize$[0.49, 0.61]$} \\
Longest flight$^\dagger$ & $0.48$ {\scriptsize$[0.46, 0.51]$} & $0.55$ {\scriptsize$[0.48, 0.62]$} & $0.49$ {\scriptsize$[0.42, 0.56]$} & $0.72$ {\scriptsize$[0.69, 0.75]$} & $0.60$ {\scriptsize$[0.57, 0.63]$} & $0.56$ {\scriptsize$[0.53, 0.59]$} \\
Airborne fraction$^\dagger$ & $0.48$ {\scriptsize$[0.46, 0.51]$} & $0.43$ {\scriptsize$[0.34, 0.52]$} & $0.56$ {\scriptsize$[0.47, 0.66]$} & $0.67$ {\scriptsize$[0.64, 0.70]$} & $0.58$ {\scriptsize$[0.55, 0.61]$} & $0.53$ {\scriptsize$[0.50, 0.57]$} \\
\bottomrule
\end{tabular}

\end{table}

\paragraph{A flexible baseline.} A linear model on four skewed descriptors may leave intensity that a metric then
appears to add. Gradient-boosted trees (depth 3, learning rate 0.05, 200 iterations) on the four descriptors alone reach
a cross-validated AUROC of \result{\nb{st-int-auc-boost-pm}} under ProtoMotions and \result{\nb{st-int-auc-boost-gmt}} under
GMT, against \result{\nb{intensity-auc-pm}} and \result{\nb{intensity-auc-gmt}} for the logistic model. With boosted trees
for both the baseline and the baseline plus features, every gain about halves and the order stays. No artefact metric
gains more than \result{\nb{rob-art-boost-max}}, and balance gains \result{\nb{rob-xcom-boost}}, still the largest gain;
pelvis lowering gains \result{\nb{rob-pelvis-boost}} and the trunk's largest lean \result{\nb{rob-lean-boost}}. The 14
features of the full predictor add \result{\nb{st-how-gain-boost-pm}} and \result{\nb{st-how-gain-boost-gmt}} (logistic:
\result{\nb{how-gain-pm}} and \result{\nb{how-gain-gmt}}), and \result{\nb{st-how-xcom-gain-boost-pm}} and
\result{\nb{st-how-xcom-gain-boost-gmt}} beyond balance (logistic: \result{\nb{how-gain-xcom-pm}} and
\result{\nb{how-gain-xcom-gmt}}). For falls, balance adds \result{\nb{st-xcom-gain-boost-fall}} over boosted trees
(logistic: \result{\nb{out-xcom-fall-gain}}). Cross-validated log-loss and Brier score, which change more than the AUROC
near a strong baseline, rank the metrics the same way: balance first, then foot height and trunk lean.

\paragraph{A finer top band.} The band of flights of 0.4\,s or more holds most failures. When this band is split into
0.4 to 0.5, 0.5 to 0.7 and 0.7\,s or more, the pooled within-band AUROC of balance rises to \result{\nb{rob-xcom-six}} and
that of jerk falls to \result{\nb{rob-jerk-six}}. This is a change of weights, not a cleaner estimate: splitting the top
band removes the pairs across its sub-bands, so the band under 0.2\,s carries more of the pooled value, and balance and
jerk behave oppositely there (Table~\ref{tab:bands}). The band mean does not depend on these weights; it is
\result{\nb{st-xcom-bandmean-range}} for balance and \result{\nb{st-jerk-bandmean-range}} for jerk. The other metrics move by
less than 0.03.

\paragraph{Other ways to match intensity.} Flight bands are one way to match intensity. Crossing them with terciles of
root speed raises skating's within-stratum AUROC to \result{\nb{st-skate-speed-pm}} under ProtoMotions and
\result{\nb{st-skate-speed-gmt}} under GMT, since faster motions skate more yet fail less at a given flight; within deciles
of an out-of-fold failure risk from all four descriptors it is \result{\nb{st-skate-risk-range}}. Penetration stays at
\result{\nb{st-pen-allstrata-range}} under every choice and balance at \result{\nb{st-xcom-allstrata-range}}, highest under
the risk score (\result{\nb{st-xcom-risk-range}}, against \result{\nb{st-footheight-risk-range}} for foot height).
Standardised over risk deciles instead of flight bands, MotionDiffuse's leads on the jump-heavy prompts fall from
\result{\nb{st-md-lead-band-range}} to \result{\nb{st-md-lead-risk-range}} points, so \result{\nb{st-md-explained-risk-range}}
of them reflect intensity, against \result{\nb{st-md-explained-band-range}} for flight alone (for MDM-1000's deficit,
\result{\nb{st-m1000-explained-band-pm}} and \result{\nb{st-m1000-explained-band-gmt}} from flight alone); MoMask's lead over
MDM-50 becomes \result{\nb{st-mm-vs50-risk-pm}} and \result{\nb{st-mm-vs50-risk-gmt}}, and MDM-1000 leads MDM-50 by
\result{\nb{st-m1000-risk-pm}} and \result{\nb{st-m1000-risk-gmt}}. With boosted trees for the risk, MotionDiffuse's leads are
\result{\nb{st-md-lead-riskb-range}} points. Adding root speed to the flight bands moves no generator difference by more
than \result{\nb{st-speed-shift-max}} points. These are sensitivity checks: the risk includes pelvis rise, which a lifted
body also raises, so it may over-adjust, and we read its differences as the smallest plausible ones rather than as
replacements for matching on flight. All intervals here use 1,000 bootstrap samples of prompts.

\paragraph{Without pelvis rise.} Pelvis rise, one of the four intensity descriptors, also rises when a whole body floats,
so it may absorb some of what foot height measures. With the three other descriptors only, foot height gains
\result{\nb{pp-nopelvis-foot-pm}} under ProtoMotions and \result{\nb{pp-nopelvis-foot-gmt}} under GMT, and the other
artefact metrics at most \result{\nb{pp-nopelvis-other-max}}.

\paragraph{Single features over all bands.} The single-feature AUROCs of Section~\ref{sec:metrics} are for motions with a
flight of 0.2 to 0.4\,s. Within flight bands over all motions, mean trunk lean still leads under both trackers
(\result{\nb{rob-leanmean-all}}), and landing speed reaches \result{\nb{rob-landing-all}}. On the ballistic subset of
\Appendix~\ref{app:ballistic}, landing speed falls to \result{\nb{rob-landing-bal-all}} over all bands, so outside 0.2 to
0.4\,s it partly separated real jumps from floating ones. Within 0.2 to 0.4\,s it keeps \result{\nb{rob-landing-bal-0204}}
under ProtoMotions, and mean trunk lean stays at \result{\nb{rob-leanmean-bal-all}} over all bands.

\section{Prompt fidelity of the best-of-\texorpdfstring{$N$}{N} picks}
\label{app:fidelity}
\paragraph{The check.} 
We scored the picks with the HumanML3D text-motion
evaluator, which needs HumanML3D's own captions, on the \result{\nb{fid-n}} prompts of the mixed set that are test captions,
for MDM-50, MDM-1000 and MoMask. Against a random sample, the intensity-only pick changes
R-precision at 3 (R@3, the share of captions whose own motion is among the three nearest motions) by
\result{\nb{fid-inte-r3-50}}, \result{\nb{fid-inte-r3-1000}} and \result{\nb{fid-inte-r3-mm}} for the three generators, so a
loss beyond the lower ends of these intervals is unlikely. The full predictor's pick is slightly lower for MDM-50
(\result{\nb{fid-full-r3-50}}) and higher at R@1 for MDM-1000 (\result{\nb{fid-full-r1-1000}}), so it has no consistent cost,
close to what S$^3$ finds. On the jump-heavy set (\result{\nb{fjh-n}} of its \result{\nb{fjh-n-all}} prompts), R@3 changes by
\result{\nb{fjh-int-r3-range}} for the intensity-only pick and \result{\nb{fjh-full-r3-range}} for the full predictor, every
interval covering zero, but the motion-caption distance grows by \result{\nb{fjh-int-mm-range}} and \result{\nb{fjh-full-mm-range}}.
R-precision, which compares a caption's own motion with the other motions of its batch, cannot tell a smaller
jump from a larger one, so this check rules out picking a different action, not picking less of the same one.
Counting picks that still contain a real flight (\Appendix~\ref{app:ballistic}'s rule), the intensity-only pick lowers
this share by \result{\nb{fjh-flight-inte-diff-50}} and \result{\nb{fjh-flight-inte-diff-1000}} points for MDM-50 and
MDM-1000 and changes it by \result{\nb{fjh-flight-inte-diff-mm}} for MoMask. A ranking
or a selection gain therefore says as much about the mix of intensities as about the generator, which is why we report
the success rate per intensity band.

We embed motions and captions with the HumanML3D text-motion evaluator~\citep{guo2022humanml3d} and follow MDM's
protocol: within batches of 32 motions with distinct captions, R@$k$ is the share of captions whose own motion is among
the $k$ nearest motions. The evaluator needs HumanML3D's part-of-speech tokens, which exist for prompts that are HumanML3D test captions:
\result{\nb{fid-n}} of the mixed set's 250 prompts, some of the written ones included. We score both sets: \result{\nb{fid-n}} prompts of the mixed set and \result{\nb{fjh-n}} of the jump-heavy set's
\result{\nb{fjh-n-all}}. MDM-50 and MDM-1000 samples were regenerated with the stored seeds
(bitwise equal to the stored motions), and MoMask's evaluator features were saved at sampling; MotionDiffuse's run kept
too few frames of its features to be scored. The picks are those of Section~\ref{sec:taming} at $N=4$, each of 100
random draws of evaluation batches is used for every pick type (random, intensity-only, full), and intervals resample prompts (1,000 bootstrap samples). Against a random sample (the
mean over the four samples), the changes in R@3 and R@1 are:
MDM-50, intensity-only \result{\nb{fid-inte-r3-50}} and \result{\nb{fid-inte-r1-50}}, full \result{\nb{fid-full-r3-50}} and
\result{\nb{fid-full-r1-50}}; MDM-1000, intensity-only \result{\nb{fid-inte-r3-1000}} and \result{\nb{fid-inte-r1-1000}}, full
\result{\nb{fid-full-r3-1000}} and \result{\nb{fid-full-r1-1000}}; MoMask, intensity-only \result{\nb{fid-inte-r3-mm}} and
\result{\nb{fid-inte-r1-mm}}, full \result{\nb{fid-full-r3-mm}} and \result{\nb{fid-full-r1-mm}}. R-precision asks whether a
caption's own motion is nearer than the other motions of its batch, so it detects a pick of a different action but not a
smaller version of the same one; the intensity-only picks fly shorter by design (Section~\ref{sec:taming}).

\section{Fine-tuning on the verdict}
\label{app:dpo}
The preference pairs come from MDM-50's motions in the main run: two motions of the same prompt, of which ProtoMotions
executes one and fails the other, \result{\nb{dpo-pairs}} pairs in all. A fixed fifth of the prompts, chosen by a hash
of the prompt's text, never enters a pair; the evaluation uses the \result{\nb{dpo-n-prompts}} jump-heavy prompts among
them. We fine-tune with Diffusion-DPO~\citep{wallace2024diffusiondpo} in MDM's $x_0$ parameterisation (one shared
timestep and noise per pair, 10\% text dropout), with $\beta=1000$, learning rate $10^{-5}$, batch 16 and 1,000 steps,
and no KL or rehearsal term. The base and fine-tuned models each sample 4 motions per held-out prompt from the same
noise, 200 motions per model, which go through the pipeline and both trackers of Section~\ref{sec:setup}. Differences
are paired by noise, and intervals resample prompts. The standardised rate weights each model's success rate per flight
band by the base model's band counts on these prompts (\result{\nb{dpo-mix}}, from the shortest flights up).

\section{Success rates per generator}
\label{app:rates}
Table~\ref{tab:rates} gives each generator's raw success rate per prompt set and tracker, and the rate standardised to
the prompt set's mix of flight bands that Figure~\ref{fig:taming}a compares.

\begin{table}[ht]
  \centering
  \caption{Success rate per generator, prompt set and tracker: raw (95\% intervals resampling prompts) and standardised
  to the prompt set's mix of the four flight bands.}
  \label{tab:rates}
  \small\setlength{\tabcolsep}{4pt}
\begin{tabular}{@{}llrcccc@{}}
\toprule
 & & & \multicolumn{2}{c}{ProtoMotions} & \multicolumn{2}{c}{GMT} \\
\cmidrule(lr){4-5}\cmidrule(lr){6-7}
Prompt set & Generator & Motions & Raw (\%) & Standardised (\%) & Raw (\%) & Standardised (\%) \\
\midrule
Mixed & MDM-1000 & 1000 & $76.7$ {\scriptsize$[72.4, 80.8]$} & $79.9$ & $73.6$ {\scriptsize$[69.0, 77.7]$} & $76.8$ \\
 & MDM-50 & 1000 & $79.4$ {\scriptsize$[75.6, 83.2]$} & $78.7$ & $73.3$ {\scriptsize$[68.9, 77.3]$} & $72.8$ \\
 & MoMask & 1000 & $82.2$ {\scriptsize$[77.9, 86.1]$} & $84.3$ & $76.5$ {\scriptsize$[71.8, 81.0]$} & $78.4$ \\
 & MotionDiffuse & 1000 & $89.8$ {\scriptsize$[86.3, 93.0]$} & $85.1$ & $89.0$ {\scriptsize$[85.4, 92.5]$} & $84.8$ \\
\addlinespace[2pt]
Jump-heavy & MDM-1000 & 980 & $29.1$ {\scriptsize$[24.8, 33.6]$} & $41.3$ & $32.3$ {\scriptsize$[27.9, 37.0]$} & $45.0$ \\
 & MDM-50 & 980 & $47.0$ {\scriptsize$[42.4, 51.7]$} & $44.9$ & $46.8$ {\scriptsize$[41.9, 51.7]$} & $44.9$ \\
 & MoMask & 980 & $52.1$ {\scriptsize$[46.5, 57.6]$} & $57.0$ & $55.1$ {\scriptsize$[49.3, 60.4]$} & $59.7$ \\
 & MotionDiffuse & 980 & $77.2$ {\scriptsize$[72.7, 81.4]$} & $65.4$ & $82.1$ {\scriptsize$[78.3, 86.1]$} & $72.6$ \\
\bottomrule
\end{tabular}

\end{table}

\section{All metrics}
\label{app:metrics}
Table~\ref{tab:metrics} lists every metric of Figure~\ref{fig:metrics} under both trackers: pooled, within prompt, within
flight bands, and as a gain over the intensity descriptors.

\begin{table}[ht]
  \centering
  \caption{AUROC for predicting failure, per metric and tracker: pooled over all motions, within prompt (pairs of
  motions that answer the same prompt), and within flight band, and the gain in cross-validated AUROC when the metric
  is added to the four intensity descriptors. Rows ``GMT, falls'' predict a fall (Section~\ref{sec:falls}; GMT run to the end)
  instead of the verdict. Brackets: 95\% intervals resampling prompts. $^\dagger$Controls, not
  tests: the longest flight is one of the four descriptors, so within flight bands and over the descriptors it is near
  0.5 and 0 by construction, and the airborne fraction moves with it. Mesh penetration and the two pose-validity scores have no falls row; Table~\ref{tab:pose} gives their falls results. \nb{n-motions} motions.}
  \label{tab:metrics}
  \small\setlength{\tabcolsep}{3pt}
\begin{tabular}{llcccc}
\toprule
Metric & Tracker & Pooled & Within prompt & Within flight band & Gain over intensity \\
\midrule
Foot skating & ProtoMotions & $0.60$ {\scriptsize$[0.57, 0.63]$} & $0.61$ {\scriptsize$[0.57, 0.65]$} & $0.52$ {\scriptsize$[0.48, 0.55]$} & $-0.003$ {\scriptsize$[-0.005, -0.001]$} \\
 & GMT & $0.61$ {\scriptsize$[0.58, 0.63]$} & $0.62$ {\scriptsize$[0.58, 0.66]$} & $0.54$ {\scriptsize$[0.50, 0.58]$} & $-0.001$ {\scriptsize$[-0.002, -0.001]$} \\
 & GMT, falls & $0.61$ {\scriptsize$[0.58, 0.65]$} & $0.64$ {\scriptsize$[0.60, 0.68]$} & $0.58$ {\scriptsize$[0.54, 0.61]$} & $+0.011$ {\scriptsize$[+0.006, +0.018]$} \\
\addlinespace[2pt]
Penetration & ProtoMotions & $0.45$ {\scriptsize$[0.44, 0.47]$} & $0.46$ {\scriptsize$[0.43, 0.49]$} & $0.52$ {\scriptsize$[0.49, 0.53]$} & $+0.003$ {\scriptsize$[-0.000, +0.007]$} \\
 & GMT & $0.46$ {\scriptsize$[0.44, 0.47]$} & $0.46$ {\scriptsize$[0.44, 0.49]$} & $0.51$ {\scriptsize$[0.49, 0.53]$} & $+0.005$ {\scriptsize$[+0.001, +0.010]$} \\
 & GMT, falls & $0.45$ {\scriptsize$[0.44, 0.47]$} & $0.44$ {\scriptsize$[0.42, 0.47]$} & $0.48$ {\scriptsize$[0.46, 0.50]$} & $+0.010$ {\scriptsize$[+0.003, +0.018]$} \\
\addlinespace[2pt]
Penetration (mesh) & ProtoMotions & $0.44$ {\scriptsize$[0.42, 0.46]$} & $0.53$ {\scriptsize$[0.49, 0.57]$} & $0.68$ {\scriptsize$[0.65, 0.71]$} & $+0.007$ {\scriptsize$[+0.004, +0.013]$} \\
 & GMT & $0.46$ {\scriptsize$[0.44, 0.48]$} & $0.53$ {\scriptsize$[0.49, 0.57]$} & $0.66$ {\scriptsize$[0.62, 0.69]$} & $+0.021$ {\scriptsize$[+0.013, +0.031]$} \\
\addlinespace[2pt]
Foot height & ProtoMotions & $0.87$ {\scriptsize$[0.85, 0.89]$} & $0.85$ {\scriptsize$[0.81, 0.88]$} & $0.64$ {\scriptsize$[0.60, 0.68]$} & $+0.012$ {\scriptsize$[+0.007, +0.018]$} \\
 & GMT & $0.84$ {\scriptsize$[0.82, 0.87]$} & $0.83$ {\scriptsize$[0.79, 0.86]$} & $0.66$ {\scriptsize$[0.62, 0.69]$} & $+0.013$ {\scriptsize$[+0.008, +0.020]$} \\
 & GMT, falls & $0.74$ {\scriptsize$[0.71, 0.78]$} & $0.75$ {\scriptsize$[0.70, 0.79]$} & $0.66$ {\scriptsize$[0.63, 0.69]$} & $+0.034$ {\scriptsize$[+0.025, +0.044]$} \\
\addlinespace[2pt]
Floating fraction & ProtoMotions & $0.59$ {\scriptsize$[0.57, 0.60]$} & $0.59$ {\scriptsize$[0.57, 0.61]$} & $0.43$ {\scriptsize$[0.41, 0.45]$} & $+0.000$ {\scriptsize$[-0.000, +0.000]$} \\
 & GMT & $0.59$ {\scriptsize$[0.57, 0.60]$} & $0.59$ {\scriptsize$[0.57, 0.62]$} & $0.47$ {\scriptsize$[0.45, 0.48]$} & $+0.002$ {\scriptsize$[+0.001, +0.004]$} \\
 & GMT, falls & $0.63$ {\scriptsize$[0.61, 0.66]$} & $0.62$ {\scriptsize$[0.59, 0.65]$} & $0.57$ {\scriptsize$[0.55, 0.59]$} & $+0.007$ {\scriptsize$[+0.003, +0.011]$} \\
\addlinespace[2pt]
Jerk & ProtoMotions & $0.74$ {\scriptsize$[0.72, 0.77]$} & $0.71$ {\scriptsize$[0.67, 0.75]$} & $0.59$ {\scriptsize$[0.55, 0.63]$} & $+0.003$ {\scriptsize$[+0.001, +0.005]$} \\
 & GMT & $0.72$ {\scriptsize$[0.69, 0.75]$} & $0.71$ {\scriptsize$[0.67, 0.74]$} & $0.59$ {\scriptsize$[0.55, 0.63]$} & $+0.004$ {\scriptsize$[+0.002, +0.007]$} \\
 & GMT, falls & $0.63$ {\scriptsize$[0.60, 0.67]$} & $0.65$ {\scriptsize$[0.60, 0.70]$} & $0.56$ {\scriptsize$[0.52, 0.59]$} & $+0.012$ {\scriptsize$[+0.001, +0.024]$} \\
\addlinespace[2pt]
XCoM outside support & ProtoMotions & $0.64$ {\scriptsize$[0.61, 0.67]$} & $0.65$ {\scriptsize$[0.60, 0.68]$} & $0.64$ {\scriptsize$[0.59, 0.68]$} & $+0.037$ {\scriptsize$[+0.023, +0.054]$} \\
 & GMT & $0.67$ {\scriptsize$[0.64, 0.70]$} & $0.67$ {\scriptsize$[0.62, 0.71]$} & $0.67$ {\scriptsize$[0.63, 0.71]$} & $+0.061$ {\scriptsize$[+0.042, +0.083]$} \\
 & GMT, falls & $0.78$ {\scriptsize$[0.75, 0.80]$} & $0.70$ {\scriptsize$[0.65, 0.75]$} & $0.76$ {\scriptsize$[0.73, 0.79]$} & $+0.142$ {\scriptsize$[+0.102, +0.183]$} \\
\addlinespace[2pt]
SMPL fit error & ProtoMotions & $0.72$ {\scriptsize$[0.70, 0.74]$} & $0.77$ {\scriptsize$[0.74, 0.80]$} & $0.74$ {\scriptsize$[0.70, 0.76]$} & $+0.047$ {\scriptsize$[+0.030, +0.065]$} \\
 & GMT & $0.75$ {\scriptsize$[0.73, 0.77]$} & $0.78$ {\scriptsize$[0.74, 0.81]$} & $0.75$ {\scriptsize$[0.72, 0.78]$} & $+0.068$ {\scriptsize$[+0.050, +0.090]$} \\
\addlinespace[2pt]
Feet turned back & ProtoMotions & $0.57$ {\scriptsize$[0.55, 0.60]$} & $0.55$ {\scriptsize$[0.51, 0.60]$} & $0.67$ {\scriptsize$[0.62, 0.71]$} & $+0.047$ {\scriptsize$[+0.030, +0.067]$} \\
 & GMT & $0.59$ {\scriptsize$[0.57, 0.62]$} & $0.55$ {\scriptsize$[0.51, 0.60]$} & $0.67$ {\scriptsize$[0.63, 0.70]$} & $+0.065$ {\scriptsize$[+0.047, +0.088]$} \\
\addlinespace[2pt]
Trunk lean (max) & ProtoMotions & $0.76$ {\scriptsize$[0.73, 0.78]$} & $0.73$ {\scriptsize$[0.69, 0.77]$} & $0.66$ {\scriptsize$[0.62, 0.70]$} & $+0.008$ {\scriptsize$[+0.005, +0.013]$} \\
 & GMT & $0.75$ {\scriptsize$[0.73, 0.78]$} & $0.73$ {\scriptsize$[0.69, 0.77]$} & $0.66$ {\scriptsize$[0.63, 0.70]$} & $+0.013$ {\scriptsize$[+0.009, +0.018]$} \\
 & GMT, falls & $0.67$ {\scriptsize$[0.65, 0.71]$} & $0.67$ {\scriptsize$[0.63, 0.71]$} & $0.61$ {\scriptsize$[0.58, 0.64]$} & $+0.037$ {\scriptsize$[+0.026, +0.049]$} \\
\addlinespace[2pt]
Pelvis lowering & ProtoMotions & $0.77$ {\scriptsize$[0.75, 0.80]$} & $0.65$ {\scriptsize$[0.60, 0.69]$} & $0.68$ {\scriptsize$[0.63, 0.73]$} & $-0.000$ {\scriptsize$[-0.001, +0.000]$} \\
 & GMT & $0.76$ {\scriptsize$[0.73, 0.79]$} & $0.64$ {\scriptsize$[0.60, 0.69]$} & $0.67$ {\scriptsize$[0.63, 0.72]$} & $+0.011$ {\scriptsize$[+0.004, +0.020]$} \\
 & GMT, falls & $0.64$ {\scriptsize$[0.60, 0.68]$} & $0.54$ {\scriptsize$[0.49, 0.58]$} & $0.56$ {\scriptsize$[0.51, 0.61]$} & $+0.038$ {\scriptsize$[+0.020, +0.057]$} \\
\addlinespace[2pt]
Longest flight$^\dagger$ & ProtoMotions & $0.85$ {\scriptsize$[0.83, 0.87]$} & $0.83$ {\scriptsize$[0.79, 0.86]$} & $0.49$ {\scriptsize$[0.46, 0.51]$} & $0$ {\scriptsize(by construction)} \\
 & GMT & $0.81$ {\scriptsize$[0.78, 0.83]$} & $0.80$ {\scriptsize$[0.76, 0.83]$} & $0.51$ {\scriptsize$[0.49, 0.54]$} & $0$ {\scriptsize(by construction)} \\
 & GMT, falls & $0.70$ {\scriptsize$[0.67, 0.73]$} & $0.71$ {\scriptsize$[0.68, 0.75]$} & $0.60$ {\scriptsize$[0.57, 0.63]$} & $0$ {\scriptsize(by construction)} \\
\addlinespace[2pt]
Airborne fraction$^\dagger$ & ProtoMotions & $0.82$ {\scriptsize$[0.79, 0.83]$} & $0.78$ {\scriptsize$[0.75, 0.82]$} & $0.49$ {\scriptsize$[0.47, 0.52]$} & $+0.001$ {\scriptsize$[-0.001, +0.002]$} \\
 & GMT & $0.78$ {\scriptsize$[0.75, 0.80]$} & $0.76$ {\scriptsize$[0.73, 0.80]$} & $0.52$ {\scriptsize$[0.50, 0.55]$} & $+0.001$ {\scriptsize$[-0.001, +0.003]$} \\
 & GMT, falls & $0.68$ {\scriptsize$[0.64, 0.71]$} & $0.70$ {\scriptsize$[0.66, 0.73]$} & $0.58$ {\scriptsize$[0.55, 0.60]$} & $-0.002$ {\scriptsize$[-0.011, +0.004]$} \\
\bottomrule
\end{tabular}

\end{table}

\section{Pose validity and mesh-based metrics}
\label{app:pose}
\paragraph{Scores.} The fit error is the mean distance, over frames and the 22 joints, between the SMPL fit of
\Appendix~\ref{app:pipeline} and the generated joints (median \result{\nb{pose-fit-med-mm}}\,mm). The foot-direction
score is the median over frames of the smaller of the two cosines between a foot's horizontal ankle-to-toe direction
and the trunk's facing, the hip vector turned by 90 degrees; typical motions score 0.8 to 0.9, and a motion counts as
having both feet backwards when both cosines are negative in more than half its frames. Bone stretch, a check that needs
no fit, is the mean over the 21 bones of the coefficient of variation of the bone's length over frames. The mesh-based
metrics follow PhysDiff~\citep{yuan2023physdiff}: per frame, with $h$ the height of the lowest of the fit's 6,890
vertices after translating the fit onto the generated joints, penetration is $\max(0,-h-5\,\mathrm{mm})$ and floating
$\max(0,h-5\,\mathrm{mm})$, each averaged over frames. PhysDiff's skating uses foot joints, as ours does. Of the
\result{\nb{pose-n-back}} motions with both feet backwards, \result{\nb{pose-back-upright-n}} stand upright (both knees and
the pelvis clear of the floor, at least 0.15\,m and 0.6\,m, in three quarters of the frames); the others kneel, crawl, sit
or crouch, and fail about as often (\result{\nb{pose-back-low-fail-pm}} and \result{\nb{pose-back-low-fail-gmt}}).

\paragraph{Swapped back.} 
To test whether the motions with both feet backwards fail because of the move or because of the skeleton, we took the
\result{\nb{pp-swp-n}} that are mirrored skeletons, put left and right back with HumanML3D's joint permutation,
recomputed the per-frame labels, and ran the copies through the same pipeline and both trackers. Every copy passes a
check that it is no longer mirrored and no longer has both feet backwards. The motions with both feet backwards that are
not mirrored stay out.

\ifcgf\else\begin{widefigure}[t]
  \centering
  \includegraphics[width=\linewidth]{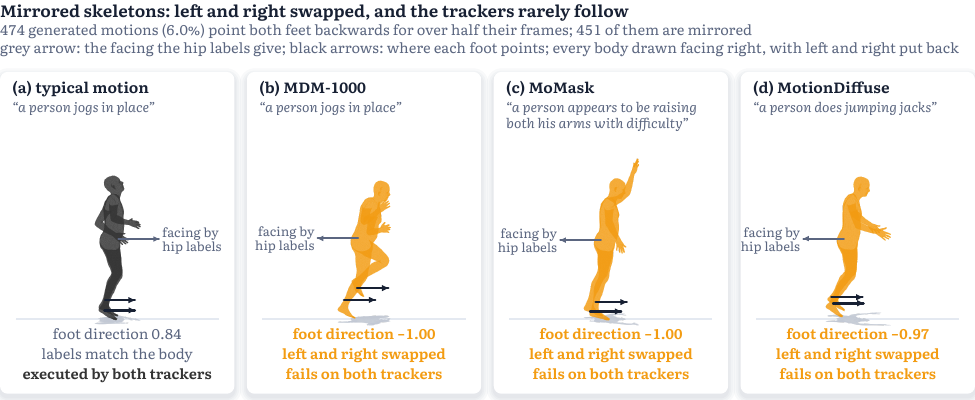}
  \caption{Generated motions whose feet point backwards relative to the trunk are mostly mirrored skeletons, with left
  and right swapped. Each body is seen side on, facing right. The grey arrow shows the facing the hip labels give.
  Each black arrow shows one foot's direction along the body's facing, with its length proportional to the cosine
  between the foot's horizontal ankle-to-toe direction and that facing. Mirrored bodies are drawn with left and right put back, since
  a body fitted to swapped labels twists to reach them. (a)~A typical executed motion; (b) to
  (d)~for three generators, the upright motion with the lowest foot-direction score among those both trackers fail
  (kneeling, crawling and sitting motions are left out, since their toes point back legitimately). Amber: the robot
  cannot follow the motion.}
  \label{fig:backfeet}
\end{widefigure}
\fi

\paragraph{Results.} Table~\ref{tab:pose} gives each score's AUROC within flight bands and its gain over the four
intensity descriptors, for both verdicts and for GMT's falls, and the gains of one feature set beyond another. Bone
stretch adds \result{\nb{pose-bone-gain-pm}} and \result{\nb{pose-bone-gain-gmt}} on its own and nothing beyond the fit
error (\result{\nb{pose-bone-over-fit-gain-gmt}} under GMT), so the fit error contains it. Mesh penetration's gain
(\result{\nb{pose-meshpen-gain-pm}} and \result{\nb{pose-meshpen-gain-gmt}}) disappears once the fit error is in the
model (\result{\nb{pose-meshpen-over-fit-gain-pm}} and \result{\nb{pose-meshpen-over-fit-gain-gmt}}); in
\result{\nb{mesh-pen-foot-share}} of the frames where the mesh penetrates, the lowest vertex is on a foot. Mesh floating
gains \result{\nb{mesh-float-gain-pm}} and \result{\nb{mesh-float-gain-gmt}}.

\begin{table}[ht]
  \centering
  \caption{Pose validity against balance. Top: AUROC within bands of longest flight (higher: more failure; for foot
  direction, lower scores) and gain in cross-validated AUROC over the four intensity descriptors. Bottom: gain of the
  second feature set over the descriptors plus the first. Pose: fit error and foot direction together; how-features:
  the 14 features of Section~\ref{sec:metrics}, which include XCoM. Brackets: 95\% intervals resampling prompts.
  \nb{n-motions} motions.}
  \label{tab:pose}
  \scriptsize\setlength{\tabcolsep}{2pt}
  \resizebox{\linewidth}{!}{%
  \begin{tabular}{lcccccc}
    \toprule
    & \multicolumn{3}{c}{Within-band AUROC} & \multicolumn{3}{c}{Gain over intensity} \\
    \cmidrule(lr){2-4}\cmidrule(lr){5-7}
    Score & ProtoMotions & GMT & Falls & ProtoMotions & GMT & Falls \\
    \midrule
    Fit error & \nb{pose-fit-band-pm} & \nb{pose-fit-band-gmt} & \nb{pose-fit-band-fall} & \nb{pose-fit-gain-pm} & \nb{pose-fit-gain-gmt} & \nb{pose-fit-gain-fall} \\
    Foot direction & \nb{pose-foot-band-pm} & \nb{pose-foot-band-gmt} & \nb{pose-foot-band-fall} & \nb{pose-foot-gain-pm} & \nb{pose-foot-gain-gmt} & \nb{pose-foot-gain-fall} \\
    Bone stretch & \nb{pose-bone-band-pm} & \nb{pose-bone-band-gmt} & \nb{pose-bone-band-fall} & \nb{pose-bone-gain-pm} & \nb{pose-bone-gain-gmt} & \nb{pose-bone-gain-fall} \\
    XCoM outside support & \nb{pose-xcom-band-pm} & \nb{pose-xcom-band-gmt} & \nb{pose-xcom-band-fall} & \nb{pose-xcom-gain-pm} & \nb{pose-xcom-gain-gmt} & \nb{pose-xcom-gain-fall} \\
    Mesh penetration & \nb{pose-meshpen-band-pm} & \nb{pose-meshpen-band-gmt} & \nb{pose-meshpen-band-fall} & \nb{pose-meshpen-gain-pm} & \nb{pose-meshpen-gain-gmt} & \nb{pose-meshpen-gain-fall} \\
    \midrule
    Fit error, then XCoM & & & & \nb{pose-xcom-over-fit-gain-pm} & \nb{pose-xcom-over-fit-gain-gmt} & \nb{pose-xcom-over-fit-gain-fall} \\
    Pose, then XCoM & & & & \nb{pose-xcom-over-pose-gain-pm} & \nb{pose-xcom-over-pose-gain-gmt} & \nb{pose-xcom-over-pose-gain-fall} \\
    Fit error, then foot direction & & & & \nb{pose-foot-over-fit-gain-pm} & \nb{pose-foot-over-fit-gain-gmt} & \nb{pose-foot-over-fit-gain-fall} \\
    Foot direction, then fit error & & & & \nb{pose-fit-over-foot-gain-pm} & \nb{pose-fit-over-foot-gain-gmt} & \nb{pose-fit-over-foot-gain-fall} \\
    Pose, then how-features & & & & \nb{pose-how-over-pose-gain-pm} & \nb{pose-how-over-pose-gain-gmt} & \nb{pose-how-over-pose-gain-fall} \\
    How-features, then pose & & & & \nb{pose-pose-over-how-gain-pm} & \nb{pose-pose-over-how-gain-gmt} & \nb{pose-pose-over-how-gain-fall} \\
    Fit error, then mesh penetration & & & & \nb{pose-meshpen-over-fit-gain-pm} & \nb{pose-meshpen-over-fit-gain-gmt} & \nb{pose-meshpen-over-fit-gain-fall} \\
    \bottomrule
  \end{tabular}}
\end{table}

\section{Additional figures}
\label{app:figures}
\begin{figure}[t]
  \centering
  \includegraphics[width=\linewidth]{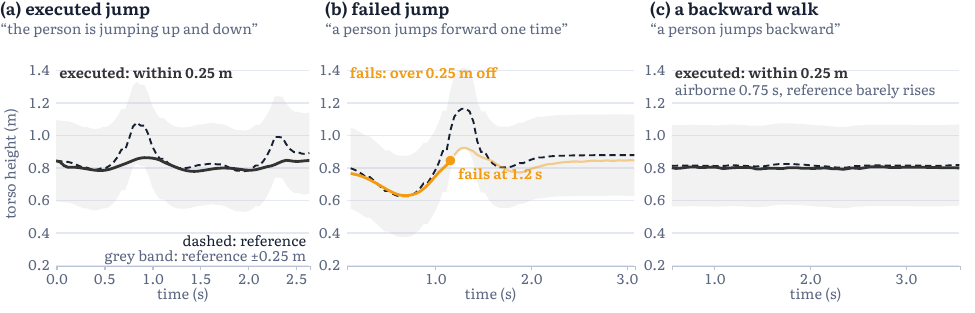}
  \caption{How the verdict works: the torso height of the reference (dashed) and of the G1 as GMT simulates it (solid)
  for three generated motions; a motion fails when the two differ by more than 0.25\,m (grey band). GMT is run here to the
  end of the motion, and after the rule trips the line is drawn lighter. (a)~A small jump is executed although the
  simulated robot barely rises: the reference rises little enough to stay within the band. (b)~A jump forward fails at
  1.2\,s. (c)~A generated motion asked to jump backward walks backwards with its feet sliding, so 0.75\,s are labelled
  airborne; its reference barely rises and it passes the rule without the robot leaving the ground; \Appendix~\ref{app:ballistic} repeats the analyses without such flights.}
  \label{fig:verdict}
\end{figure}

\begin{figure}[t]
  \centering
  \includegraphics[width=\linewidth]{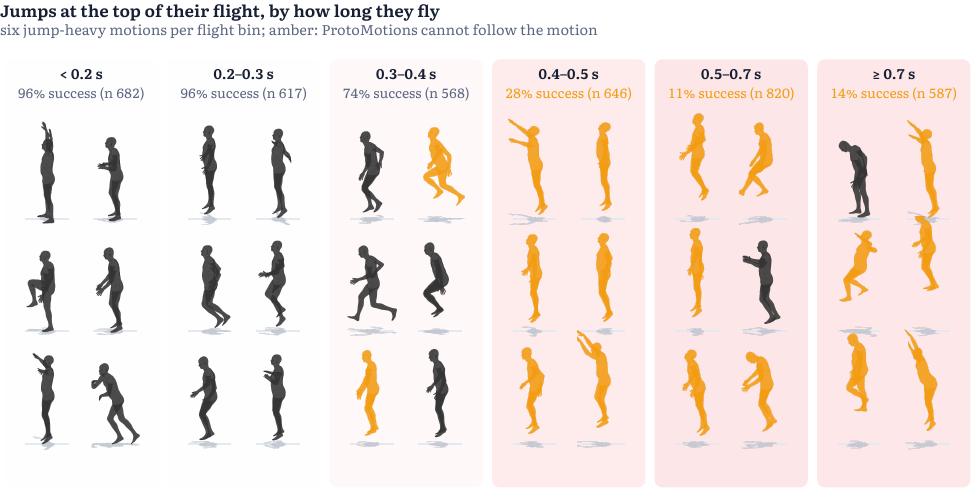}
  \caption{Jump-heavy motions at the top of their longest flight, six drawn at random per flight bin; amber: ProtoMotions
  cannot follow the motion. Above each column, the bin's success rate over all of its jump-heavy motions; the column's
  tint deepens as the rate drops. Mirrored skeletons (Figure~\ref{fig:backfeet}) are drawn with left and right put back.}
  \label{fig:atlas}
\end{figure}

Figure~\ref{fig:verdict} shows how the verdict works on three motions, Figure~\ref{fig:atlas} the poses of jump-heavy
motions across flight bins, and Figure~\ref{fig:gallery} three motions where the metrics and the robot disagree.

\ifcgf\else\begin{figure}[t]
\input{sections/figures/fig_gallery_body}
\end{figure}\fi

\end{document}